\documentclass{article}

\PassOptionsToPackage{numbers, compress}{natbib}

\usepackage[main, final]{pce_draft/neurips_2026}

\usepackage[utf8]{inputenc} 
\usepackage[T1]{fontenc}    
\usepackage{hyperref}       
\usepackage{url}            
\usepackage{booktabs}       
\usepackage{amsfonts}       
\usepackage{nicefrac}       
\usepackage{microtype}      
\usepackage[table]{xcolor}  

\usepackage{graphicx}
\usepackage{booktabs}

\usepackage[accsupp]{axessibility}  
\usepackage{float}

\usepackage[linesnumbered,ruled,vlined]{algorithm2e}
\usepackage{amsmath,amssymb}

\newcommand{\scratch}{}
\newcommand{\pretrain}{}
\newcommand{\bestcell}[1]{\cellcolor{red!20}\textbf{#1}}
\newcommand{\secondcell}[1]{\cellcolor{yellow!35}\textbf{#1}}

\SetCommentSty{algcmt}

\usepackage{hyperref}

\usepackage{multirow}   
\usepackage{array}      
\usepackage{caption}
\usepackage{subcaption}

\usepackage{amsthm}
\newtheorem{theorem}{Theorem}
\newtheorem{lemma}[theorem]{Lemma}

\newcommand{\eg}{\emph{e.g.}\xspace}

\newcommand{\wrt}{\emph{w.r.t.}\xspace}

\title{Point Clustering Encoders}

\author{%
  Evangelos Chatzipantazis\textsuperscript{1,2} \And
  Guillem Brasó\textsuperscript{1} \And
  Cristiano Saltori\textsuperscript{1} \And
  Sérgio Agostinho\textsuperscript{1} \And
  Kostas Daniilidis\textsuperscript{2,3} \And
  Aljoša Ošep\textsuperscript{1,\textdagger} \And
  Laura Leal-Taixé\textsuperscript{1} \And
  \textnormal{\textsuperscript{1}NVIDIA \quad
  \textsuperscript{2}University of Pennsylvania \quad
  \textsuperscript{3}Athena Research Center}
}

\begin{document}

\maketitle

{\renewcommand{\thefootnote}{\fnsymbol{footnote}}%
 \footnotetext[2]{Project lead.}}

\begin{abstract}
Learning expressive and transferable representations from unstructured 3D data remains a fundamental challenge. Existing backbones rely on symmetric U-Net architectures with large parametric decoders and feature skip connections. While successful in 2D, these designs need rethinking for the 3D domain, where point coordinates, that define the underlying geometric manifold on which feature representations are learned, are sensitive to sensor-specific sampling patterns. In such architectures, skip connections allow low-level coordinate cues to bypass the semantic bottleneck, leading the model to overfit to local spatial patterns rather than learning robust, transferable semantic abstractions. We re-think this design and introduce Point Clustering Encoders (PCE), a minimal, decoder-free network that treats point cloud processing as a hierarchy of end-to-end learned spatial supertokens. At the core of PCE is our Reversible Attention Pooling (RAP) layer, which models hierarchical downsampling as a (time-)reversible Markov chain. By coupling upsampling to the reverse chain, we eliminate the need for traditional decoders; the task of representation learning is fully delegated to the encoder. PCE achieves competitive or improved segmentation accuracy with fewer parameters in fully supervised and self-supervised outdoor LiDAR settings and indoor open-vocabulary segmentation with mask--text supervision. Refining RAP groupings and an affine head with fixed encoder blocks naturally enables parameter-efficient fine-tuning: $4.7$M trainable parameters ($12\%$ of full PCE) achieve mIoU comparable to fully fine-tuning Sonata ($124.8$M). PCE also supports adaptive inference-time pruning and generalizes to scenes of up to $6.5$M points.
\end{abstract}

\section{Introduction}



Spatial perception of geometric data remains a cornerstone of 3D vision, with applications ranging from robotics \cite{gu2023maniskill2unifiedbenchmarkgeneralizable} and AR/VR \cite{baruch2021arkitscenes} to autonomous driving \cite{sun2020waymo}, medical imaging \cite{Zhang_2025}, and environmental monitoring \cite{LU2025114591}. While image and video understanding have rapidly moved towards reusable foundation representations \cite{oquab2023dinov2}, geometric learning still lacks models that transfer reliably across downstream tasks, datasets and sensors, and supervision regimes. 
%
This gap is driven by both data availability and the nature of 3D perception.  Dense 3D annotation is costly, while existing datasets are highly heterogeneous, ranging from indoor RGB-D scans \cite{dai2017scannet}, outdoor Lidar \cite{caesar2020nuscenes} to accumulated scenes \cite{chang2017matterport3d}, differing in input modalities, density, scale and label taxonomy.
Therefore, we need efficient architectures that can scale to massive point clouds, provide fine-grained, point-level semantic interpretation, and are trainable under limited or weak supervision.

%

%
As observed in \cite{wu2025sonata}, in geometric self-supervised learning (SSL), contemporary models often rely on low-level spatial cues such as normals or height rather than learning transferable semantic representations, and show that high-resolution decoder paths, such as skip connections in U-Nets, can facilitate this shortcut.
This issue can be remedied by removing the decoder during SSL. 
This finding suggests a broader architectural question. If removing the decoder improves representation learning, can we design a dense point-cloud backbone that does not need a decoder in the first place? More precisely, can the encoder itself learn the semantic correspondence between fine points and coarse primitives, so that dense prediction, open-vocabulary alignment, and large-scene processing all follow from the same hierarchy? 

To address this, we propose \textit{Point Clustering Encoders (PCE)}, a decoder-free framework that represents point clouds as a hierarchy of learned \textit{spatial supertokens} aka spatially-grounded semantic primitives, directly learned by the encoder network.  
Each supertoken carries a feature embedding, a location, a mass, and a soft assignment of tokens of the previous level. 
These learned supertoken memberships are the primary mechanism for forward top-down information pooling, progressively reducing the input size, as well as bottom-up upsampling, as needed for fine-grained dense prediction. 
This is achieved by our core contribution, our \textit{Reversible Attention Pooling (RAP)} layer, which learns token-to-supertoken assignments end-to-end using content- and location-aware attention. By coupling upsampling to the reverse process, RAP provides a parameter-free mechanism for mapping latent supertoken signals back to the original resolution. This enables dense prediction without traditional decoder blocks or feature skip connections. 
%

%
%
%

While inspired by data-driven pooling in 2D \cite{braso2025native,ke2024learning}, the unstructured nature of 3D space requires a substantially different approach compared to methods operating on a uniform 2D grid lattice. As 3D points shift across downsampling layers, we introduce dynamic token-supertoken cross-neighborhoods and constrain the supertokens on the convex hull of their assigned tokens to avoid them collapsing or drifting in continuous space. Differently than prior art \cite{braso2025native, locatello2020slotattention, liang2023clusterformer,ke2024learning} we design our RAP layers on the principles of time-reversible Markov chains, which is enabled by tracking explicit \textit{token mass} and unlocks a self-consistent way to upsample latent signals and provides a native mechanism for inference-time model pruning to reduce the memory footprint. Moreover, in contrast to models based on Perceiver-IO \cite{jaegle2022perceiverio}, Slot Attention \cite{locatello2020slotattention} or Mask3D \cite{schult2023mask3dmasktransformer3d}, the number of supertokens in our design is not fixed but varies with the input. This further unlocks the potential of large scene processing by utilizing the learned hierarchy more efficiently than cropping the scene and stitching the predictions. Lastly, our supertoken hierarchy is not initialized from random noise but refined from an initial rigid assignment to a context-dependent one. Thus, our layers can additionally substitute the pooling and unpooling mechanism of current architectures.

This design is especially well-suited to open-vocabulary 3D segmentation, where language-level supervision is noisy and often region-level. In that case the semantic bottleneck approach by PCE leads to semantically coherent supertokens that align the language and propagate probabilities or features back to the original point cloud.

%



We summarize our key contributions as follows:
\textbf{(i)} We introduce PCE and its core RAP layer, coupling learned hierarchical grouping with assignment-based upsampling for decoder-free dense prediction.
%
%
%
\textbf{(ii)} We evaluate PCE across fully supervised and self-supervised outdoor LiDAR segmentation and indoor open-vocabulary segmentation with mask--text supervision, achieving competitive or improved performance with fewer parameters: $16.0$M versus $46.2$M in supervised outdoor segmentation, $31.1$M versus $43.7$M in open-vocabulary segmentation, and $39.5$M versus $124.8$M for full fine-tuning after SSL.
%
%
\textbf{(iii)} We evaluate RAP grouping refinement with fixed encoder blocks as parameter-efficient fine-tuning: $4.7$M trainable parameters ($12\%$ of full PCE) achieve performance within $0.5$ mIoU points of full fine-tuning, alongside generalization to scenes of up to $6.5$M points and adaptive inference-time pruning.

\vspace{-0.2cm}

\begin{figure}[t]
    \centering
    \includegraphics[width=\textwidth]{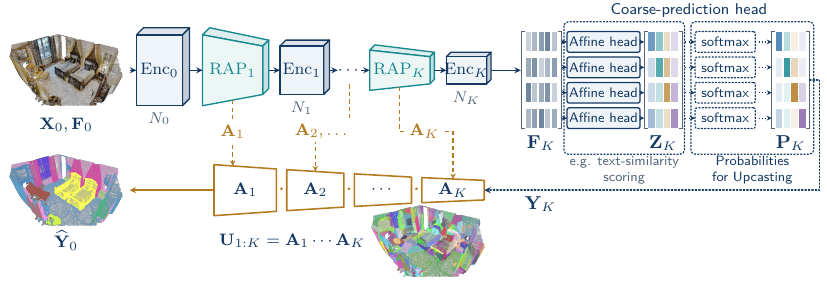}
    \caption{\textbf{Point Clustering Encoders (PCE).} PCE learns a hierarchy of spatial supertokens from point clouds by alternating feature encoding with semantic grouping through reversible attention pooling (RAP). Composing the learned soft assignments, $\mathbf{U}_{1:K}=\mathbf{A}_1\cdots\mathbf{A}_K$, provides decoder-free upcasting through successive sparse matrix multiplications. We visualize semantic grouping by coloring each point with the color of its dominant latent supertoken. The optional dotted coarse-prediction head converts features to probabilities before upcasting (PCE-PU, $\mathbf{Y}_K=\mathbf{P}_K$); otherwise, features are upcast ($\mathbf{Y}_K=\mathbf{F}_K$ or equivalently $\mathbf{Z}_K$ for a shared affine head) and a corresponding finer-prediction head is applied afterwards. (PCE-FU, at finest-level). Shaded blocks contain trainable parameters; outlined upcasting blocks introduce no additional parameters.}
    \label{fig:pce_overview}
\end{figure}
\section{Related Work}
\label{sec:related}
\paragraph{Geometric representation learning.} The pioneering work of PointNet~\cite{qi2017pointnet} paved the road for representation learning from unordered point sets via shared point-wise MLPs plus a symmetric pooling operator, thereby avoiding discretization. Successors~\cite{qi2017pointnetplusplus,qian2022pointnext} introduced a hierarchical architecture that recursively applies PointNet on nested partitions of the input point set using farthest point sampling and ball query grouping, enabling multi-scale local feature learning. 
Subsequent works extended hierarchical feature processing through diverse local aggregation strategies using convolutions~\cite{wang2019dynamic, li2018pointcnn,wu2019pointconv,thomas2019kpconv,thomas2024kpconvx}. 
Recent shift goes towards leveraging attention mechanisms to ViT-style \cite{dosovitskiy2021imageworth16x16words} point cloud processing~\cite{guo2021pct, zhou2024point} and hierarchical variants \cite{zhao2021point, wu2022ptv2,lai2022stratified} that mirror the design of hierarchical vision transformers \cite{liu2021swintransformerhierarchicalvision}. 
In pursuit of training models with large datasets, Point Transformer V3 \cite{wu2024ptv3} prioritizes simplicity and scalability by replacing computationally-demanding neighbor search operation with serialized point organization. 
%
%
A parallel line of work~\cite{riegler2017octnet, wang2017ocnn, choy2019minkowski} includes hierarchical, (semi-)regular spatial data structures for scalable 3D processing with (sparse~\cite{graham2018sscn}) 3D convolutional operators. They propagate coarse features back to fine resolution via nearest-neighbor propagation \cite{riegler2017octnet}, k-NN inverse distance weighting \cite{qi2017pointnetplusplus,thomas2019kpconv}, grid-based unpooling \cite{wu2022ptv2} or location-independent transpose convolutions \cite{Graham20173DSS}. As observed in \cite{wu2025sonata}, such designs where operators are constructed using the point locations can facilitate a ``geometric shortcut,'' where the network overfits to low-level spatial cues rather than learning robust semantic abstractions. 
Differently, we substitute rigid pooling with our context-aware downsampling operators and design an architecture that does not require the UNet-style skip connections nor a parametric decoder like previous methods. 


Alternative family of methods for 3D scene understanding build upon a notion of ``superpoints`` (also termed as supervoxels~\cite{papon2013voxel}), that represent local clusters of points. Superpoint Graphs \cite{landrieu2018superpoint} partition scenes into geometrically homogeneous superpoints and reason over their adjacency graph, dramatically reducing the number of primitives and making long-range contextual reasoning more tractable. 
Superpoint Transformer \cite{robert2023spt} and more efficient variants \cite{Geist2025EZSPFA} operate on a one-stage superpoint graph for scalable processing. 
These approaches, however, require heuristic-based point grouping construction with hard-assignments to reduce the input point cloud to a set of superpoints that is compact enough to be processed by attention-based networks.
Our method shares conceptual similarity with the aforementioned; however, by contrast, we learn soft assignment operators end-to-end and hierarchically and develop an architecture that eliminates the need for both, optimization-based techniques for input size reduction, as well as parametric decoders with skip connections. 

\textbf{Zero-shot / open-vocabulary point cloud segmentation.}
%
%
In terms of zero-shot recognition of geometric data, several methods learn to align object-level point cloud (or depth) representation with corresponding textual descriptions \cite{Xue2022ULIPLA, Xue2023ULIP2TS,gao2023mixcon3d,zhou2023uni3d}. For zero-shot interpretation of raw sensory data, methods~\cite{Peng2023OpenScene,xiao20243d,takmaz2023openmask3d} lift CLIP~\cite{radford2021learning} features, extracted from images, to 3D for zero-shot semantic \cite{Peng2023OpenScene} and panoptic \cite{xiao20243d} segmentation. Such methods require a multi-modal sensory setup, and can only recognize points that are co-visible in cameras.
%
These methods rely on standard U-Net-style backbones and are shown to work reliably when cross-sensory coverage is sufficient~\cite{sal2024eccv}, and to not transfer well across datasets, captured with different sensory characteristics. 
Towards the pursuit of building generalizable backbones for geometric data, datasets are of crucial importance~\cite{scannet200, dai2017scannet, behley2019semantickitti}. In context of RGB-D scene-level understanding: Mosaic3D~\cite{lee2025mosaic3d} provides a large-scale labeled dataset for open-vocabulary RGB-D scene understanding; our work is complementary, focusing on backbone design. 

\textbf{Perceptual grouping.} 
The concept of grouping is rooted in Gestalt psychology~\cite{max1923untersuchungen}, based on fundamental principles such as proximity and similarity that govern how humans perceive parts as a coherent whole. In classical computer vision, these principles inspired region-based segmentation methods like normalized cuts~\cite{shi2000normalized} and the use of ``superpixels''—compact, semantically homogeneous groups of pixels typically formed via K-means clustering~\cite{slic} or Mean Shift~\cite{Comaniciu02TPAMI}. 
Kong and Fowlkes~\cite{kong2018recurrent} integrate differentiable recurrent mean-shift grouping with learned pixel embeddings.
%
%
Spatial proximity remains a particularly strong grouping cue in 3D data, where points are inherently structured by the geometric manifold. Consequently, early LiDAR-based perception relied heavily on clustering methods to partition scenes, before performing region-level semantic recognition~\cite{Teichman11ICRA, Moosmann13ICRA}.
Grouping via soft clustering also connects to expectation maximization (EM)~\cite{dempster1977em}, Neural EM~\cite{greff2017neuralem}, and DiffPool's hierarchical soft graph assignments~\cite{ying2018diffpool}. RAP learns analogous assignments and mass-weighted refinement for the task objective without a mixture likelihood; mass propagation couples pooling to parameter-free upcasting across levels.
%
Closer to our work are recent trends~\cite{groupvit,braso2025native,liang2023clusterformer} in the 2D domain that rethink native grouping within the transformer architecture by replacing uniform grid downsampling in hierarchical image backbones with learned, content-aware grouping layers. PCE follows this trajectory by treating 3D points as a hierarchy of end-to-end learned spatial supertokens, and additionally formalizes these grouping principles within a differentiable, decoder-free framework. Beyond this probabilistic formulation, PCE deals with non-uniform 3D point clouds by carefully constructing efficient dynamic token-supertoken neighborhoods that avoid collisions and drifts while dealing with varying sparsity patterns.

\section{Point Clustering Encoders}
\label{sec:method}

PCE is a decoder-free architecture for dense point prediction. It learns a hierarchy of spatial supertokens and reuses their assignments to map coarse representations back to the input points.

\subsection{Hierarchy and Encoder Order}
\label{sec:pce_hierarchy}

\textbf{Token state.} Starting from the input point cloud $(\mathbf{X}_0,\mathbf{F}_0)$, PCE constructs a hierarchy of levels $k=0,\ldots,K$ of \emph{spatial supertokens}; learned, spatially-grounded semantic primitives analogous to superpoints. At each coarse level $k\ge1$, the state is $(\mathbf{X}_k,\mathbf{F}_k,\mathbf{A}_k,\mathbf{m}_k)$, with $N_k<N_{k-1}$ supertokens. Here $\mathbf{X}_k\in\mathbb{R}^{N_k\times3}$ records locations, and $\mathbf{F}_k\in\mathbb{R}^{N_k\times d_k}$ stores the feature embeddings. The assignment matrix $\mathbf{A}_k\in\mathbb{R}^{N_{k-1}\times N_k}$ records fine-to-coarse memberships: $\mathbf{A}_k[t,s]$ is the probability that fine token $t$ belongs to supertoken $s$, and each row sums to one. Finally, $\mathbf{m}_k\in\mathbb{R}_{\ge0}^{N_k}$ collects the token masses, which provide the prior for the next grouping step; $\mathbf{m}_0$ is the initial prior.

\textbf{Encoding within levels, grouping between levels.} An intra-level encoder $\mathrm{Enc}_k$ updates features while preserving the token set. A RAP transition $\mathrm{RAP}_k$ forms level $k$ supertokens from the encoded tokens at level $k-1$. The forward order is therefore
\[
\mathrm{Enc}_0\;\longrightarrow\;\mathrm{RAP}_1\;\longrightarrow\;
\mathrm{Enc}_1\;\longrightarrow\;\cdots\;\longrightarrow\;
\mathrm{RAP}_K\;\longrightarrow\;\mathrm{Enc}_K.
\]
In early encoder stages we use sparse convolutional blocks~\cite{Graham20173DSS} with local receptive fields; in later stages we opt for serialized self-attention blocks~\cite{wu2024ptv3} to increase long-range interaction among learned supertokens. The RAP grouping topology is a separate architectural choice connecting fine tokens to candidate supertokens across adjacent levels. We align it with these encoder choices by using \textit{spatial} RAP for local grouping and \textit{serialized} RAP for longer-range grouping. 

\subsection{Reversible Attention Pooling}
\label{sec:rap}

For one transition, let $\mathcal{T}=\{1,\ldots,N_{k-1}\}$ and $\mathcal{S}=\{1,\ldots,N_k\}$ index the fine tokens and candidate supertokens. Here $\mathbf{F}_{k-1}$ denotes the features produced by the preceding encoder. The transition $\mathrm{RAP}_k(\mathbf{X}_{k-1},\mathbf{F}_{k-1},\mathbf{m}_{k-1})$ alternates assignment estimation and supertoken refinement for $L$ iterations, producing refined supertokens and final assignments $\mathbf{A}_k$. Appendix Algorithm~\ref{app:alg:spatial_supertoken_formation} gives the full procedure; Appendix Fig.~\ref{fig:rap} details the update.

\textbf{Initialization.} Geometric pooling supplies initial parent locations $\mathbf{X}_k^{(0)}$, features $\mathbf{F}_k^{(0)}$, and an initial (surjective) parent map $p:\mathcal{T}\to\mathcal{S}$. For example, initial features can be obtained by projecting and pooling child features within each occupied coarse cell \cite{wu2024ptv3}, or by strided sparse convolution with kernel size equal to stride \cite{lee2025mosaic3d}. Both use non-overlapping initial groups. Parent locations can be initialized from child-coordinate means or the coarse grid. Then RAP organizes these parents into candidate neighborhoods.

\phantomsection
\textbf{Cross Topology in Unstructured 3D.}
\label{par:cross_topology}
A bipartite edge set $\mathcal{E}\subseteq\mathcal{T}\times\mathcal{S}$ defines the candidate parents
$\mathcal{N}_{\mathcal{T}\rightarrow\mathcal{S}}(t)=\{s:(t,s)\in\mathcal{E}\}$.
Assignments outside this set are zero. We use two constructions, each applied separately within a point cloud. 

\emph{Spatial RAP.} With grid radius $r$, voxel size $v$, grid map $\mathbf{c}(\mathbf{x})=\lfloor\mathbf{x}/v\rfloor\in\mathbb{Z}^3$ in a common coordinate frame, and a chosen norm $\|\cdot\|$, define $\mathcal{N}^{\mathrm{spatial}}_{\mathcal{T}\rightarrow\mathcal{S}}(t)=\{s\in\mathcal{S}:\|\mathbf{c}(\mathbf{X}_k[s])-\mathbf{c}(\mathbf{X}_{k-1}[t])\|\le r\}$. This construction provides local candidate support for content-dependent aggregation.

\emph{Serialized RAP.} Let $\sigma:\mathcal{S}\to\{1,\ldots,N_k\}$ rank the initialized parents in a spatial serialization, e.g. Z-order~\cite{wu2024ptv3}, with deterministic tie-breaking. For an integer window size $w\ge1$, partition the ordered parents into $W_j=\{s\in\mathcal{S}:(j-1)w<\sigma(s)\le\min(jw,N_k)\}$, for $j=1,\ldots,\lceil N_k/w\rceil$. Each fine token attends to all parents in the window containing its initial parent: $j(t)=1+\lfloor(\sigma(p(t))-1)/w\rfloor$ and $\mathcal{N}^{\mathrm{serialized}}_{\mathcal{T}\rightarrow\mathcal{S}}(t)=W_{j(t)}$.
Appendix~\ref{app:sec:cross_neighborhoods} gives the coverage conditions and implementation details.

\textbf{Assignment estimation.} At each iteration, RAP computes a distribution over the candidate parents of each fine token:
\[
\mathbf{A}_k[t,s]
=\mathrm{softmax}_{s\in\mathcal{N}_{\mathcal{T}\rightarrow\mathcal{S}}(t)}
\left(\frac{\langle K_t,Q_s\rangle}{\sqrt{d_h}\,\tau}\right).
\]
Keys $K_t$ and queries $Q_s$ are learned projections of the layer-normalized fine and current supertoken features, followed by per-coordinate rotary positional encoding (RoPE)~\cite{rope}. Here $d_h$ is the key/query dimension per head and $\tau>0$ is the temperature.

\textbf{Mass-weighted aggregation and refinement.} For a parent with positive incoming mass, the Bayes reverse of the assignment is
\[
\mathbf{A}_{\downarrow,k}[s,t]
=\frac{\mathbf{m}_{k-1}(t)\mathbf{A}_k[t,s]}
{\sum_{t'}\mathbf{m}_{k-1}(t')\mathbf{A}_k[t',s]}.
\]
Its rows sum to one, so it aggregates fine-level signals into supertokens. Together, $\mathbf{A}_k$ and $\mathbf{A}_{\downarrow,k}$ model transport between adjacent hierarchy levels as a (time-)reversible Markov chain (Appendix Lemma~\ref{app:lemma:markov}). Writing $\mathbf{G}_k$ for the aggregation state, with head indices suppressed, projected fine features $\mathbf{V}_{k-1}$ and mixing schedule $\alpha_\ell \in [0,1]$ give $\mathbf{G}_k^{(\ell)}=(1-\alpha_\ell)\mathbf{G}_k^{(\ell-1)}+\alpha_\ell\mathbf{A}_{\downarrow,k}^{(\ell)}\mathbf{V}_{k-1}$, initialized from the pooled features. For the next assignment estimate, output projection and per-supertoken feed-forward refinement produce the supertoken feature $\mathbf{F}_k$.

\textbf{Dynamic supertoken locations.} To let the spatial representatives adapt to learned groups and varying point-sampling patterns, refinement can optionally update supertoken locations using the same convex aggregation, $\mathbf{X}_k^{(\ell)}=(1-\alpha_\ell)\mathbf{X}_k^{(\ell-1)}+\alpha_\ell\mathbf{A}_{\downarrow,k}^{(\ell)}\mathbf{X}_{k-1}$.
In Lemma~\ref{app:lemma:convex_hull} we show that these locations remain in the convex hull of the fine-token locations. Thus, we retain the initial RAP cross-neighborhoods as an approximation during this constrained motion, saving significant computational overhead. Appendix~\ref{subsec:ablations} ablates RAP cross-neighborhoods, location updates, and refinement iterations. For the following encoder, making its intra-level connectivity follow the refined locations requires rebuilding the sparse grid for convolutions or the serialized order for attention after the final RAP output. In the fixed-index variant, we also retain the encoder's stored grid indices and serialization for more stable training while updating the geometric locations of the tokens.

\subsection{Decoder-Free Prediction}
\label{sec:pce_prediction}

\textbf{Mass propagation and hierarchical coupling.} A RAP layer can use a prior $\mathbf{m}_k$ specified independently at each level or learned. To couple the full hierarchy under a single probability law, we propagate each transition's output marginal as the next transition's input prior:
\[
\mathbf{m}_k=\mathbf{A}_k^\top\mathbf{m}_{k-1},
\qquad k=1,\ldots,K.
\]
This mass update makes the assignment-induced distributions consistent across shared levels. Consequently, for the composed operators
\[
\mathbf{U}_{1:K}=\mathbf{A}_1\cdots\mathbf{A}_K,
\qquad
\mathbf{D}_{1:K}=\mathbf{A}_{\downarrow,K}\cdots\mathbf{A}_{\downarrow,1},
\]
$\mathbf{D}_{1:K}$ is the Bayes reverse of $\mathbf{U}_{1:K}$, forming an endpoint time-reversible Markov chain satisfying the detailed balance identity:
\[
\mathbf{m}_0(t)\mathbf{U}_{1:K}[t,s]
=\mathbf{m}_K(s)\mathbf{D}_{1:K}[s,t].
\]
This reversibility gives our layer its name, Reversible Attention Pooling (RAP).
The single-stage, endpoint, and multipartite Markov constructions are formalized in Appendix Lemmas~\ref{app:lemma:markov}--\ref{app:lemma:multipartite}. This consistency provides a probabilistic interpretation for upcasting across the whole hierarchy through the product of learned assignment matrices. Multiplication by $\mathbf{A}_k$ transports a coarse signal to the fine level. Its reverse $\mathbf{A}_{\downarrow,k}$ transports fine signals to the coarse level. A latent signal $\mathbf{Y}_K$ is mapped to the input points by:
$$\widehat{\mathbf{Y}}_0=\mathbf{U}_{1:K}\mathbf{Y}_K.$$
This reuses the encoder's assignments without a parametric decoder or feature skip connections ("decoder-free"). Our architecture also provides flexibility on where to place the output prediction head. For example, for a vocabulary of $C$ candidate classes, a pointwise output head $h$ maps features to class logits $\mathbf Z$, and $\mathbf P$ denotes class probabilities. We distinguish two prediction modes.

\textbf{Feature upsampling (PCE-FU).} The upcasting path outputs fine-level features, with $\mathbf Y_K=\mathbf F_K$. The output head acts on these features:
\[
\mathbf F_0^{\mathrm{up}}=\mathbf U_{1:K}\mathbf F_K,
\qquad \mathbf Z_0=h(\mathbf F_0^{\mathrm{up}}),
\qquad \mathbf P_0^{\mathrm{FU}}=\mathrm{softmax}_{C}(\mathbf Z_0).
\]
For an affine head $h(\mathbf F)=\mathbf F W+\mathbf1 b^\top$, row-normalized assignments give $\mathbf U_{1:K}\mathbf1=\mathbf1$ and hence
$
\mathbf Z_0=h(\mathbf U_{1:K}\mathbf F_K)
=\mathbf U_{1:K}h(\mathbf F_K)
=\mathbf U_{1:K}\mathbf Z_K, \mathbf Z_K=h(\mathbf F_K).
$
The shared affine head in Figure~\ref{fig:pce_overview} can therefore be applied at the coarse level, with $\mathbf Y_K=\mathbf Z_K$ for FU, avoiding application at every fine point. FU also exposes fine-level features for nonlinear heads and feature-level losses; nonlinear feature processing cannot in general be moved across the upcasting operator.

\textbf{Probability upsampling (PCE-PU).} We apply the head and class softmax at the coarsest level, then transport the resulting categorical distributions:
\[
\mathbf P_K=\mathrm{softmax}_{C}(h(\mathbf F_K)),
\qquad \mathbf Y_K=\mathbf P_K,
\qquad \mathbf P_0^{\mathrm{PU}}=\mathbf U_{1:K}\mathbf P_K.
\]
This is the law of total probability applied through the learned hierarchy. Because softmax is nonlinear, $\mathbf P_0^{\mathrm{PU}}$ generally differs from $\mathbf P_0^{\mathrm{FU}}$ even when the affine head is shared. PU is suitable when each forward pass defines a finite candidate vocabulary, including the supplied text prompts in open-vocabulary segmentation. FU retains the flexibility to expose features directly.

\subsection{Guarantees and Interpretation}
\label{sec:pce_guarantees}

\begin{theorem}[Decoder Self-Consistency and Task Optimality]
\label{thm:internal_self_consistency}
Fix an input $x$. For encoder parameters $\mathbf w$, including any coarse output head, write $\mathrm{PCE}_{\mathbf w}(x)=\bigl(Y_K,\{\mathbf A_k\}_{k=1}^K,\{\mathbf m_k\}_{k=0}^K\bigr)$, with positive masses $\mathbf m_k=\mathbf A_k^\top\mathbf m_{k-1}$. Set $\mathbf U_{1:K}=\mathbf A_1\cdots\mathbf A_K$, $\mathbf D_{1:K}=\mathbf A_{\downarrow,K}\cdots\mathbf A_{\downarrow,1}$, and $P(t,s)=\mathbf m_K(s)\mathbf D_{1:K}[s,t]$.
Let $q_{\mathbf w,\theta}(x,\cdot):\mathbb R^{N_K\times d}\to\mathbb R^{N_0\times d}$ be any decoder with additional parameters $\theta$ and access to the input, assignments, and encoder feature skips. Define the PCE decoder on the same domain by $q_{\mathrm{PCE}}(x,Z):=\mathbf U_{1:K}Z$, with no additional parameters.
\begingroup
\setlength{\parskip}{0pt}
\par\noindent\textbf{1. Self-consistency risk.} Define $R_{\mathrm{sc}}(Q):=\mathbb E_P[\|Y_K(S)-Q(T)\|^2]$. For every admissible $\mathbf w$ and every $\theta$, $R_{\mathrm{sc}}\bigl(q_{\mathrm{PCE}}(x,Y_K)\bigr)\leq R_{\mathrm{sc}}\bigl(q_{\mathbf w,\theta}(x,Y_K)\bigr)$.
\par\noindent\textbf{2. Task risk.} Let $Y_{\mathrm{true}}\mid(S=s,T=t)\sim\Lambda_x(\cdot\mid s,t)$ on $\mathbb R^d$, with finite second moment, and define $\overline P(t,s,dy)=\mathbf m_K(s)\mathbf D_{1:K}[s,t]\Lambda_x(dy\mid s,t)$. Let $R_{\mathrm{task}}(Q):=\mathbb E_{\overline P}[\|Y_{\mathrm{true}}-Q(T)\|^2]$. For every $\mathbf w$ satisfying \mbox{$\mathbb E_{\overline P}[Y_{\mathrm{true}}-Y_K(S)\mid T]=0$} and every $\theta$, $R_{\mathrm{task}}\bigl(q_{\mathrm{PCE}}(x,Y_K)\bigr)\leq R_{\mathrm{task}}\bigl(q_{\mathbf w,\theta}(x,Y_K)\bigr)$.
\par\endgroup
\end{theorem}
Proofs: Theorems~\ref{app:thm:optimality}--\ref{app:thm:decoder_optimality} and Appendix~\ref{app:sec:general_task_optimality}.

\textbf{Interpretation of 1: Decoder self-consistency.} Once the encoder has established a grouping through the joint distribution, the upsampling operator is MMSE-optimal to distribute the latent feature back to the points under this distribution. This result concerns the internal self-consistency of the grouping; it does not by itself establish how well the latent predictions approximate the task target.

\textbf{Interpretation of 2: Task optimality.} Our method places the modeling burden on the encoder and assignment structure, using only a minimal upsampling rule at inference. The condition characterises the regime where a more expressive parametric decoder cannot reduce the mean-squared error. A special case is when conditional mean sufficiency holds, \mbox{$\mathbb E_{\overline P}[Y_{\mathrm{true}}\mid T,S]=\mathbb E_{\overline P}[Y_{\mathrm{true}}\mid S]$}. Define $Y_K^*(s):=\mathbb E_{\overline P}[Y_{\mathrm{true}}\mid S=s]$. Then, for every $\theta$, $R_{\mathrm{task}}\bigl(q_{\mathrm{PCE}}(x,Y_K^*)\bigr)\leq R_{\mathrm{task}}\bigl(q_{\mathbf w,\theta}(x,Y_K^*)\bigr)$. For semantic segmentation with deterministic labels, this special case requires a supertoken to group only tokens of the same semantic class. If a supertoken spans a class boundary, fine token identity carries additional label information and the condition fails. The sufficiency condition thus directly measures the task-alignment quality of the supertoken grouping.

\section{Experiments}
\label{sec:experiments}
We organize the experiments around the main claim that learned spatial supertokens can replace rigid pooling and parametric decoders, while remaining effective across supervision regimes and scene scales. In Secs.~\ref{subsec:outdoors} and~\ref{subsec:ssl}, we show that our decoder-free approach improves dense prediction on Lidar semantic segmentation benchmarks in the standard supervision regime and via self-supervised learning, respectively.
%
%
In Sec.~\ref{subsec:ovss}, we evaluate open-vocabulary 3D semantic segmentation on indoor RGB-D benchmarks, where mask-text supervision naturally tests whether supertokens can act as semantic primitives for language alignment. 
Finally, Secs.~\ref{subsec:self_adjusting} and~\ref{subsec:large_scene_processing} analyze properties enabled by the probabilistic assignment structure, including inference-time pruning as well as test-time generalization to large-scale point clouds.

\subsection{Supervised Lidar Semantic Segmentation}
\label{subsec:outdoors}
\textbf{Setup:} We first validate our model \wrt point-supervised Lidar semantic segmentation utilizing standard benchmarks: Waymo \cite{sun2020waymo}, Nuscenes \cite{caesar2020nuscenes} and SemanticKITTI \cite{behley2019semantickitti}.
We follow evaluation protocol from \cite{wu2024ptv3}, by applying test-time augmentation and report the mean Intersection-over-Union over classes (mIoU), the mean Accuracy over classes (mAcc), and point-accuracy (allAcc). The outdoor training recipe, augmentations and model configuration are reported in Appendix Tables~\ref{tab:outdoor_semseg_training_setting}, \ref{tab:outdoor_semseg_model_setting}. 
The output head maps features to the dataset's semantic-class logits. PCE-FU applies this head to upcast fine-level features, equivalently transporting coarse logits for an affine head; PCE-PU applies the class softmax before transporting probabilities, as defined in Sec.~\ref{sec:pce_prediction}.
%
 
\textbf{Discussion:} As can be seen in Tab.~\ref{tab:outdoor_semantic_segmentation}, using about $35$\% of the parameters of PTv3, our decoder-free models (PCE-PU, PCE-FU) consistently outperform state-of-the-art models across all three datasets both in the standard single-dataset supervised setting and in the multi-dataset synergistic learning setting (+PPT variants) (\cite{wu2024ppt}).
Additionally, we observe that the PCE-PU variant that applies softmax at the supertoken level before upcasting the class probabilities back can lead to additional performance benefits in some cases.
Lastly, we form a PCE-AD model (AD : assignment decoder), where we add a symmetric decoder, as in PTv3, but we substitute unpooling with our learned assignments (see Fig.~\ref{fig:pceunet}). This variant outperforms PTv3 confirming that our grouping layers provide better hierarchical modeling than rigid pooling. However, this decoder variant does reach the performance of our encoder-only models (PCE-PU,PCE-FU), justifying that a better encoder model with a minimal non-parametric decoder can lead to additional benefits.
For qualitative results, showing also the learned groupings, Appendix, Fig.~\ref{fig:outdoor_segmentation_qualitative}, ~\ref{fig:semantic_kitti_viz}.

\begin{table}[!ht]
    \caption{\textbf{Lidar semantic segmentation}. PCE-PU,PCE-FU denote probability and feature upcasting while PCE-AD alternates our learned upsampling operators with parametric decoders (See Fig. \ref{fig:pceunet}). Parameter counts are rounded to one decimal place in millions.}\label{tab:outdoor_semantic_segmentation}
    \centering
        \vspace{1mm}
        \resizebox{\linewidth}{!}{%
        \begin{tabular}{lrrrrrrrrrrr}\toprule
        Outdoor Sem. Seg. & &\multicolumn{3}{c}{nuScenes Val~\cite{caesar2020nuscenes}} &\multicolumn{3}{c}{Waymo Val~\cite{sun2020waymo}} &\multicolumn{3}{c}{Sem.KITTI Val~\cite{behley2019semantickitti}} \\
        \cmidrule(lr){1-1} \cmidrule(lr){2-2} \cmidrule(lr){3-5} \cmidrule(lr){6-8} \cmidrule(lr){9-11}
        Methods &\#Params &mIoU &mAcc &allAcc &mIoU &mAcc &allAcc &mIoU &mAcc &allAcc \\\midrule
        MinkUNet~\cite{choy2019minkowski} &- &73.3 &- &- &65.9 &76.6 &- &63.8 &- &- \\
        SphereFormer~\cite{lai2023sphereformer} &- &78.4 &- &- &69.9 &- &- &67.8 &- &- \\
        PTv2~\cite{wu2022ptv2} &- &80.2 &- &- &70.6 &80.2 &- &70.3 &- &- \\
        \scratch PTv3~\cite{wu2024ptv3} &46.2M &80.4 &87.2 &94.7 &71.3 &80.5 &94.7 &69.1 &76.1 &92.6 \\
        \cellcolor[HTML]{f3f7fc}\scratch PCE-AD &29.0M &81.9 &88.3 &94.8 &72.9 &80.4 &94.9 &69.8 &76.2 &92.8 \\
        \cellcolor[HTML]{f3f7fc}\scratch PCE-PU &16.0M &81.8 &88.4 &95.0 &73.1 &80.9 &95.1 &70.0 &76.4 &92.7 \\
        \cellcolor[HTML]{f3f7fc}\scratch PCE-FU &16.0M &81.9 &88.4 &95.2 &72.9 &81.0 &95.0 &70.1 &76.2 &92.8 \\
        \hline
        \pretrain PTv3 + PPT~\cite{wu2024ppt}~ &46.2M &81.2 &87.5 &94.8 &72.1 &81.3 &94.8 &\secondcell{72.3} &77.5 &93.4 \\
        \cellcolor[HTML]{f3f7fc}PCE-AD +PPT   &29.0M &82.3 &88.4 &\secondcell{96.1} &72.9 &\secondcell{81.8} &95.0 &\secondcell{72.3} &\bestcell{77.6} &\bestcell{93.5} \\
        \cellcolor[HTML]{f3f7fc}PCE-PU +PPT   &16.0M &\bestcell{82.5} &\bestcell{88.6} &96.0 &\bestcell{73.1} &81.7 &\bestcell{95.2} &\secondcell{72.3} &\secondcell{77.5} &93.4 \\
        \cellcolor[HTML]{f3f7fc}PCE-FU +PPT   &16.0M &\secondcell{82.4} &\secondcell{88.6} &\bestcell{96.2} &\secondcell{73.0} &\bestcell{81.9} &\secondcell{95.2} &\bestcell{72.4} &77.4 &\secondcell{93.4} \\
        \bottomrule
        \end{tabular}
        }   
\end{table}
\subsection{Self-Supervised Pretraining and Task Adaptation}
\label{subsec:ssl}
\textbf{Pretraining.} We pretrain PCE on unlabeled point clouds from nuScenes, Waymo, and SemanticKITTI~\cite{caesar2020nuscenes,sun2020waymo,behley2019semantickitti}, following Sonata's student--teacher self-distillation framework~\cite{wu2025sonata}. We retain the PCE encoder and RAP structure described above, scaling the encoder depth and width for this setting. The teacher is an exponential moving average of the student; global, local, and masked views provide spatially matched supervision. With four hierarchy transitions ($K=4$), each network upcasts its coarsest features twice, $\mathbf F_2^{\mathrm{up}}=\mathbf A_3\mathbf A_4\mathbf F_4=\mathbf U_{3:4}\mathbf F_4$, before applying a nonlinear prototype head. Student and teacher prototype distributions are compared at matched level-2 tokens. Thus the SSL objective uses our assignment-based upcasting to retain Sonata's intermediate supervision resolution; it does not require prediction at the input points. Appendix~\ref{app:ssl} provides the view generation, objective, architecture, and optimization details. Figure~\ref{fig:ssl_supertoken_queries} in Appendix~\ref{app:ssl_queries} additionally visualizes point-to-group feature similarity from a frozen pretrained encoder, before downstream adaptation.

\textbf{Downstream protocols.} We replace the prototype head with an affine semantic-class head $h(\mathbf F)=\mathbf F W+\mathbf1b^\top$, and initialize the downstream variants from the same pretrained backbone. \emph{Affine-head probing} freezes both the encoder blocks and RAP and trains only this head. \emph{Decoder probing} freezes the pretrained backbone and trains a hierarchical decoder with same-resolution encoder \emph{feature} skip connections and an affine head. PCE decoder variants reuse the learned assignments for upcasting (Fig.~\ref{fig:pceunet}). \emph{Full fine-tuning} updates the encoder blocks, RAP, and affine head; separate decoder variants also train a decoder, with or without feature skips. \emph{RAP adaptation} naturally enables parameter-efficient fine-tuning~\cite{houlsby2019parameter}, refining groupings and the affine head with fixed encoder blocks ($4.7$M trainable parameters, $12\%$ of full PCE) and no parametric decoder.
\begin{table}[!ht]
    \caption{\textbf{Self-Supervised Pretraining and Task Adaptation}}
    \label{tab:outdoor_semantic_segmentation-ssl}
    \centering
    \setlength{\tabcolsep}{3.1pt}
    \resizebox{\linewidth}{!}{%
    \begin{tabular}{lrrrrrrrrrr}
    \toprule
    & & \multicolumn{3}{c}{nuScenes Val~\cite{caesar2020nuscenes}} & \multicolumn{3}{c}{Waymo Val~\cite{sun2020waymo}} & \multicolumn{3}{c}{Sem.KITTI Val~\cite{behley2019semantickitti}} \\
    \cmidrule(lr){3-5}\cmidrule(lr){6-8}\cmidrule(lr){9-11}
    Method / prediction modules & \#Params & mIoU & mAcc & allAcc & mIoU & mAcc & allAcc & mIoU & mAcc & allAcc \\
    \midrule
    \multicolumn{11}{l}{\cellcolor[HTML]{ECF3FA}\rule[-0.45ex]{0pt}{2.7ex}\textit{Supervised references (without SSL)}} \\
    \textcolor{darkgray}{Sonata}~\cite{wu2024ptv3} & 124.8M & \textcolor{darkgray}{80.4} & \textcolor{darkgray}{87.2} & \textcolor{darkgray}{94.7} & \textcolor{darkgray}{71.3} & \textcolor{darkgray}{80.5} & \textcolor{darkgray}{94.7} & \textcolor{darkgray}{69.1} & \textcolor{darkgray}{76.1} & \textcolor{darkgray}{92.6} \\
    \textcolor{darkgray}{PCE} & 39.5M & \secondcell{\textcolor{darkgray}{81.9}} & \bestcell{\textcolor{darkgray}{88.9}} & \secondcell{\textcolor{darkgray}{95.2}} & \secondcell{\textcolor{darkgray}{72.9}} & \secondcell{\textcolor{darkgray}{81.6}} & \secondcell{\textcolor{darkgray}{95.2}} & \textcolor{darkgray}{70.7} & \textcolor{darkgray}{77.5} & \secondcell{\textcolor{darkgray}{93.2}} \\
    \midrule
    \multicolumn{11}{l}{\cellcolor[HTML]{ECF3FA}\rule[-0.45ex]{0pt}{2.7ex}\textit{Affine-head probing: pretrained backbone frozen}} \\
    Sonata (affine head) & 0.02M & 66.1 & 77.2 & 92.4 & 60.5 & 72.5 & 92.5 & 62.0 & 72.5 & 91.0 \\
    PCE (affine head) & 0.02M & 66.6 & 80.0 & 91.1 & 63.0 & 73.0 & 92.9 & 62.0 & 72.6 & 91.0 \\
    \midrule
    \multicolumn{11}{l}{\cellcolor[HTML]{ECF3FA}\rule[-0.45ex]{0pt}{2.7ex}\textit{Decoder probing: pretrained backbone frozen}} \\
    Sonata (decoder + skips) & 16.3M & 77.3 & 85.9 & 94.2 & 70.8 & 78.8 & 94.3 & 68.4 & 76.5 & 92.3 \\
    PCE (decoder + skips) & 6.9M & 79.1 & 85.8 & 94.3 & 72.0 & 80.1 & 94.3 & 69.1 & 76.6 & 92.4 \\
    \midrule
    \multicolumn{11}{l}{\cellcolor[HTML]{ECF3FA}\rule[-0.45ex]{0pt}{2.7ex}\textit{Full fine-tuning: encoder and all prediction modules trained}} \\
    Sonata (encoder + decoder + skips) & 124.8M & 81.7 & \secondcell{87.9} & 95.0 & \secondcell{72.9} & \bestcell{81.9} & 94.9 & \secondcell{72.6} & 77.9 & \bestcell{93.4} \\
    PCE (encoder + affine head) & 39.5M & \bestcell{82.0} & \bestcell{88.9} & \bestcell{95.3} & \bestcell{73.1} & \bestcell{81.9} & \bestcell{95.4} & 72.4 & \bestcell{78.1} & \bestcell{93.4} \\
    PCE (encoder + decoder + no skips) & 46.3M & 81.6 & 87.6 & 94.7 & 72.8 & 81.5 & 94.7 & 72.2 & 77.0 & 92.8 \\
    PCE (encoder + decoder + skips) & 46.5M & 81.7 & \secondcell{87.9} & 95.0 & \secondcell{72.9} & \bestcell{81.9} & 94.9 & \bestcell{72.8} & \secondcell{78.0} & \bestcell{93.4} \\
    \midrule
    \multicolumn{11}{l}{\cellcolor[HTML]{C6DCF0}\rule[-0.45ex]{0pt}{2.7ex}\textbf{RAP adaptation: encoder blocks frozen, no parametric decoder}} \\
    PCE (RAP + affine head) & 4.7M & 81.5 & 87.6 & 94.9 & 72.6 & \secondcell{81.6} & 94.6 & 72.4 & 77.2 & 92.8 \\
    \bottomrule
    \end{tabular}
    }
\end{table}

\textbf{Discussion.} Table~\ref{tab:outdoor_semantic_segmentation-ssl} shows that PCE achieves comparable mIoU to Sonata under full fine-tuning with only an affine prediction head and $39.5$M parameters, versus $124.8$M for Sonata's encoder--decoder ($68\%$ fewer). With only $12\%$ of full PCE's trainable parameters, \emph{RAP adaptation} trails decoder-free PCE's full fine-tuning by just $0.5$ mIoU points on nuScenes and Waymo and matches it on SemanticKITTI. Thus, refining groupings while fixing the encoder blocks recovers much of full adaptation's benefit without a parametric decoder. The benefit of decoder capacity depends on whether the backbone is frozen. Under full fine-tuning, decoders with or without feature skips do not improve on the affine-head model despite increasing the parameter count: both reduce mIoU on nuScenes and Waymo, while the decoder with skips gains $0.4$ points on SemanticKITTI.

\subsection{Open-Vocabulary 3D Semantic Segmentation}
\label{subsec:ovss}
\textbf{Setup.} Next, we evaluate PCE on open-vocabulary 3D semantic segmentation benchmark. In this setting the model receives a scene and an arbitrary set of class names or phrases and assigns each point to one of the provided concepts. 
Unlike closed-set semantic segmentation, the class vocabulary is not fixed during training. 
We train our model on Mosaic3D-5.6M~\cite{lee2025mosaic3d}, a large-scale mask-text dataset containing over $30$K annotated indoor scenes and $5.6$M mask-text pairs collected using open-vocabulary image segmentation models and region-aware vision foundation models. 
The model is trained directly from these mask-text pairs and does not use images at inference time. This task focuses on indoor datasets and requires models to handle large, dense point clouds with color information and form interpretable groups without point-level semantic-class labels. 

\textbf{Model output and training objective.}
Following Mosaic3D~\cite{lee2025mosaic3d}, we align 3D point features with language embeddings through a contrastive objective. Let $\{(s_r,c_r)\}_{r=1}^{M}$ be caption-mask pairs, where $s_r[t]$ indicates membership of point $t$ in mask $r$; PCE produces coarse features $\mathbf F_K$ and assignments $\mathbf U_{1:K}$. A learned affine projection maps the upcast features into the $768$-dimensional space of the frozen Recap-CLIP text encoder~\cite{recapclip}:
$
\mathbf F_0^{\mathrm{up}}=\mathbf U_{1:K}\mathbf F_K,
\qquad \mathbf E_0=\mathbf F_0^{\mathrm{up}}W_{\mathrm{text}}+\mathbf1 b_{\mathrm{text}}^\top.
$
For caption training, we use point embeddings $\bar{\mathbf e}_t$ from $\mathbf E_0$ and $L^2$-normalized text embeddings $\mathbf t_c$. With $\mathcal C_B$ the set of unique captions in the batch and $\Omega=\sum_{r,t}s_r[t]$, the implemented mask-caption loss is
$
\mathcal L_{\mathrm{caption}}
=-\frac{1}{\Omega}\sum_{r=1}^{M}\sum_{t=1}^{N_0}s_r[t]
\log\frac{\exp(\bar{\mathbf e}_t^\top\mathbf t_{c_r}/\tau_c)}
{\sum_{c\in\mathcal C_B}\exp(\bar{\mathbf e}_t^\top\mathbf t_c/\tau_c)}.
$
Here $\tau_c>0$ is a learned contrastive temperature, distinct from RAP's assignment temperature $\tau$. Both readout variants use this feature-alignment objective, without a semantic-class supervision loss. 

\textbf{Evaluation protocol.}
At inference, the candidate prompts define the vocabulary. Let $\mathbf T\in\mathbb R^{C\times768}$ contain their $L^2$-normalized text embeddings. The output head combines the learned projection with text-similarity scoring,
\[
h_{\mathbf T}(\mathbf F)=(\mathbf F W_{\mathrm{text}}+\mathbf1 b_{\mathrm{text}}^\top)\mathbf T^\top.
\]
Following Mosaic3D~\cite{lee2025mosaic3d} and prior open-vocabulary 3D segmentation protocols, we report foreground mIoU (f-mIoU) and foreground mAcc (f-mAcc), excluding background classes such as wall, floor, and ceiling. Training details and model settings are reported in Appendix Tables~\ref{tab:mosaic3d_training_setting} and~\ref{tab:mosaic3d_model_setting}.

\textbf{Discussion.}
Tab.~\ref{tab:scannet200_semantic} compares PCE with existing annotation-free open-vocabulary 3D segmentation methods on ScanNet \cite{dai2017scannet}, ScanNet++ \cite{yeshwanth2023scannet++}, Matterport3D-160 \cite{chang2017matterport3d}, and ScanNet200 \cite{scannet200}. 
PCE variants achieve consistently improved performance both when training on ScanNet-only and in the multi-dataset training setting while avoiding the decoder-heavy design used by Mosaic3D. 
The resulting encoder-only models are more parameter-efficient (around $30$\%) while preserving language-aligned point predictions. 
PCE performs especially well on datasets with a large number of long-tail classes (\eg, Matterport3d-160). 
We also evaluate PCE-AD to show that replacing rigid pooling with learned RAP-style assignments can benefit a decoder-based architecture (see Fig. \ref{fig:pceunet}), but the strongest design motivation remains the decoder-free PCE-PU/PCE-FU formulation. We observe consistently that the encoder-only variants compare favorably to PCE-AD, which in turn advances the baselines. In ScanNet++ all our variants have +2\% mIoU from the baseline while in Matterport3d-160 we see that the encoder-only models compare favorably to the PCE-AD variant by around 2\%. In Appendix \ref{app:sec:ovss} we show extensive visuals across many datasets and discuss the learned groupings semantics.


\begin{table*}[!t]
    \caption{
        \textbf{
        Open-vocabulary 3D semantic segmentation.
        }
        We report f-mIoU and f-mAcc excluding background classes (wall, floor, ceiling), following~\cite{Peng2023OpenScene}.
        $^{\dagger}$ denotes official checkpoints and $^{\flat}$ denotes reproductions of \cite{lee2025mosaic3d}.
        The numbers in parentheses indicate the total number of classes in each dataset.
        PCE-AD denotes Assignment Decoder architecture, PCE-PU (-FU) probability (feature) upsampling.
    }
    \centering
    \resizebox{\linewidth}{!}{
    \begin{tabular}{lllrrrrrrrr}
        \toprule
        Open-Vocabulary Segmentation &
        &
        &
        \multicolumn{2}{c}{ScanNet20 (20)} &
        \multicolumn{2}{c}{ScanNet++ (100)} &
        \multicolumn{2}{c}{Matterport3D (160)} &
        \multicolumn{2}{c}{ScanNet200 (200)} \\
        \cmidrule(lr){1-1} \cmidrule(lr){2-2} \cmidrule(lr){3-3} \cmidrule(lr){4-5} \cmidrule(lr){6-7} \cmidrule(lr){8-9} \cmidrule(lr){10-11}
        Method & Source Datasets & \#Params & f-mIoU & f-mAcc & f-mIoU & f-mAcc & f-mIoU & f-mAcc & f-mIoU & f-mAcc \\
        \midrule

        OpenScene-3D$^{\dagger}$~\cite{Peng2023OpenScene} &
        ScanNet~\cite{dai2017scannet} &
        - &
        57.5 & 72.4 & 8.8 & 14.7 & 5.7 & 10.7 & 6.4 & 12.2 \\

        PLA~\cite{ding2022pla} &
        ScanNet~\cite{dai2017scannet} &
        - &
        19.1 & 41.5 & - & - & - & - & 1.8 & 3.1 \\

        RegionPLC~\cite{yang2024regionplc} &
        ScanNet~\cite{dai2017scannet} &
        - &
        59.6 & 77.5 & - & - & - & - & 9.1 & 17.3 \\

        RegionPLC$^{\flat}$~\cite{yang2024regionplc} &
        ScanNet~\cite{dai2017scannet} &
        - &
        55.6 & 76.3 & 11.3 & 20.1 & 6.2 & 13.3 & 9.2 & 16.4 \\

        OV3D~\cite{jiang2024open} &
        ScanNet~\cite{dai2017scannet} &
        - &
        64.0 & 76.3 & - & - & - & - & 8.7 & - \\

        Mosaic3D &
        ScanNet~\cite{dai2017scannet} &
        43.7M &
        65.0 & 82.5 & 16.2 & 27.1 & 8.6 & \secondcell{17.8} & 13.0 & \secondcell{24.5} \\
        \cellcolor[HTML]{f3f7fc}PCE-AD &
        ScanNet~\cite{dai2017scannet} &
        44.8M &
        {66.4} & {82.7} & {18.0} & \bestcell{32.0} & {8.6} & {17.7} & \secondcell{13.1} & {24.4}\\
        \cellcolor[HTML]{f3f7fc}PCE-PU &
        ScanNet~\cite{dai2017scannet} &
        31.1M &
        \bestcell{66.6} & \bestcell{82.9} & \bestcell{18.2} & \secondcell{31.1} & \secondcell{8.7} & {17.7} & {13.1} & {24.4}\\
        \cellcolor[HTML]{f3f7fc}PCE-FU &
        ScanNet~\cite{dai2017scannet}  &
        31.1M &
        \secondcell{66.6} & \secondcell{82.9} & \secondcell{18.1} & {31.1} & \bestcell{8.8} & \bestcell{17.9} & \bestcell{13.3} & \bestcell{24.6}\\
        \midrule

        \multirow{2}{*}{\shortstack{RegionPLC~\cite{yang2024regionplc} \\ + SceneVerse~\cite{jiaSceneVerseScaling3D2024}}} &
        \multirow{2}{*}{\shortstack{MS~\cite{mao2022multiscan} + 3RS~\cite{wald2019rio} + SN~\cite{dai2017scannet} + AR~\cite{baruch2021arkitscenes} \\
        + HM3D~\cite{ramakrishnan2021habitat} + S3D~\cite{zheng2020structured3d} + PT~\cite{deitke2022}}} &
        \multirow{2}{*}{-} &
        \multirow{2}{*}{61.0} & \multirow{2}{*}{79.7} &
        \multirow{2}{*}{-} & \multirow{2}{*}{-} &
        \multirow{2}{*}{-} & \multirow{2}{*}{-} &
        \multirow{2}{*}{-} & \multirow{2}{*}{-} \\
        & & & & & & & & & & \\

        Mosaic3D$^{\dagger}$ &
        SN~\cite{dai2017scannet} + AR~\cite{baruch2021arkitscenes} + SN2~\cite{yeshwanth2023scannet++} + M~\cite{chang2017matterport3d} + S3D~\cite{zheng2020structured3d} &
        43.7M &
        68.1 & 84.4 & 18.0 & 29.0 & 13.1 & 27.7 & 15.7 & \secondcell{28.3} \\
        \hline
        \cellcolor[HTML]{f3f7fc}PCE-AD &
        SN~\cite{dai2017scannet} + AR~\cite{baruch2021arkitscenes} + SN2~\cite{yeshwanth2023scannet++} + M~\cite{chang2017matterport3d} + S3D~\cite{zheng2020structured3d} &
        44.8M &
        68.6 & 85.0 & 20.0 & 32.1 & 13.3 & 26.0 & 15.7 & 28.0\\
        \cellcolor[HTML]{f3f7fc}PCE-PU &
        SN~\cite{dai2017scannet} + AR~\cite{baruch2021arkitscenes} + SN2~\cite{yeshwanth2023scannet++} + M~\cite{chang2017matterport3d} + S3D~\cite{zheng2020structured3d} &
        31.1M &
        \secondcell{70.0} & \secondcell{86.0} & \bestcell{20.3} & \bestcell{32.6} & \bestcell{15.1} & \bestcell{29.2} & \secondcell{16.0} & {28.2}\\
        \cellcolor[HTML]{f3f7fc}PCE-FU &
        SN~\cite{dai2017scannet} + AR~\cite{baruch2021arkitscenes} + SN2~\cite{yeshwanth2023scannet++} + M~\cite{chang2017matterport3d} + S3D~\cite{zheng2020structured3d} &
        31.1M &
        \bestcell{70.1} & \bestcell{86.1} & \secondcell{20.2} & \secondcell{32.5} & \secondcell{15.1} & \secondcell{29.2} & \bestcell{16.2} & \bestcell{28.4}\\
        \bottomrule
    \end{tabular}
     }
    \label{tab:scannet200_semantic}
\end{table*}

\subsection{Internal Self-Adjusting Size Mechanism}
\label{subsec:self_adjusting}
\begin{figure}[htbp]
    \centering
    \captionsetup[subfigure]{font=scriptsize,labelfont=bf}
    \begin{subfigure}[t]{0.49\linewidth}
        \centering
        \includegraphics[width=\linewidth,trim=0 0 0 20,clip]{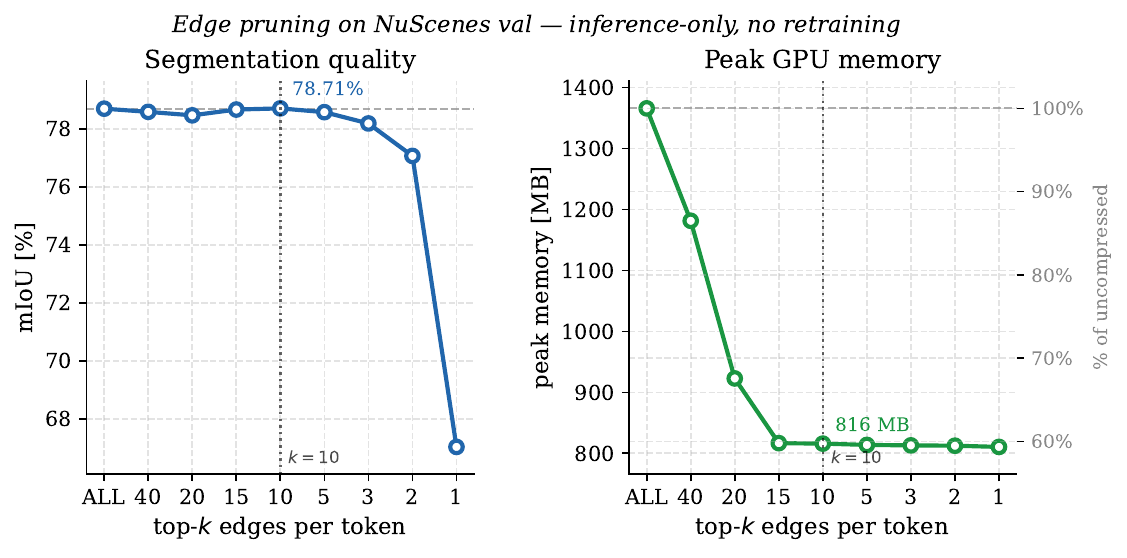}
        \caption{Markov Transition Edge pruning}
        \label{fig:markov_tran_edge_prun}
    \end{subfigure}
    \hfill
    \begin{subfigure}[t]{0.49\linewidth}
        \centering
        \includegraphics[width=\linewidth,trim=0 0 0 20,clip]{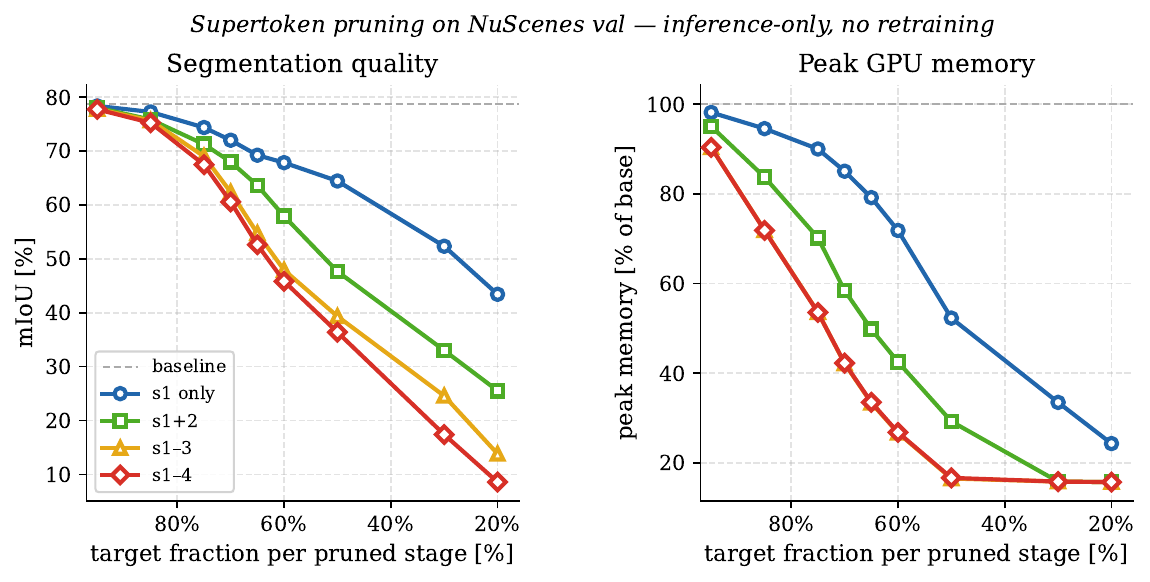}
        \caption{Probabilistic Supertoken pruning}
        \label{fig:prob_supertok_prun}
    \end{subfigure}
    \caption{\textbf{Adaptive memory compression via edge and token pruning on NuScenes val}. \textbf{(a) Markov Transition Edge Pruning:} Each token retains only its top-$k$ supertoken connections; the assignment matrix is renormalized so the dual upcasting operator remains exact. (b) \textbf{Probabilistic Supertoken Pruning (PSP):}
    We show stage 1 only pruning (blue), stages 1-2 (green), 1-3 (amber), all four stages (red).
    When supertokens in stage $k$ are pruned, they no longer participate in the encoder blocks of that stage; their absence may also prevent the formation of supertokens at subsequent stages entirely, leading to a cascaded pruning effect even when later stages are not additionally pruned. 
    }
    \label{fig:pruning_compact_summary}
\end{figure}

Our probabilistic treatment provides a mechanism for inference-time pruning by leveraging the assignment matrices and token masses. 
For each token we select the $\mathrm{top-k}$ supertokens and then renormalize the matrix before computing the reverse and update the masses (\textit{Markov Transition Edge Pruning}). 
In Fig.~\ref{fig:markov_tran_edge_prun}, we analyze the effects of edge pruning on a model, trained on NuScenes dataset (evaluated on the validation split without test-time augmentations or multi-crop fragments and voting that can correct errors and overestimate the robustness of pruning).


We report the percentage of pruned/kept edges on the dataset and the maximum peak memory in a forward pass over the dataset.
Remarkably, even though this is inference-time pruning (not applied during the model training), we can save up to $40\%$ of memory. Additionally, our method supports \textit{probabilistic supertoken pruning} by removing tokens with small masses. In that setting, supertokens are removed from the representation, including encoder blocks.
%
In Fig.~\ref{fig:prob_supertok_prun} we show segmentation quality and peak GPU memory vs. target fraction ranging between $0.2$ and $0.95$ across four pruning scopes: stage 1 pruning only, stages 1-2, 1-3, and 1-4.
At $75\%$ stage 1 pruning loses only $4.3$ mIoU, whereas pruning all four stages loses $11.2$ mIoU. 
Pruning early leads to smoother performance drop due to our local grouping in early layers. 
Memory savings go way below edge pruning, reaching ${\sim}15\%$ of baseline at very aggressive fractions with nearly linear performance drop. 
Figure~\ref{fig:token_pruning_combined_curves} shows the same metrics for the combined mode, where edge-$k{=}10$ is applied on top of token pruning.

\subsection{Test-Time Generalization To Large-Scale Point Clouds}
\label{subsec:large_scene_processing}
In this section, we show a remarkable property of our model: PCE generalizes to significantly larger point clouds than those used for training.
%
%
For this experiment, we focus on Matterport3d-160 that provides scenes consisting up to $6.5$M points. The standard procedure (which we follow) is to train on scene crops (cca. $200$K points) that are heuristically merged at inference. In Appendix Tab.~\ref{tab:large_scene_mp3d160} we report per-scene results across all $18$ test buildings, where we process full point clouds. Appendix Tab.~\ref{tab:per_class_mp3d160} reports the largest class-level changes. 
While our model already improves over prior art by processing crops (Tab~\ref{tab:scannet200_semantic}), we see that f-mIoU increases further from $15.1 \to 15.5$ and accuracy from $29.2 \to 29.5$, \textit{even though full-scene point clouds were never seen during our training}, showcasing remarkable generalization.
%
%
%
%
%
Intuitively, via cropping, the model may be missing scene context
%
(\eg, the shape of the chair next to a ``table-like shape`` can differentiate a desk from a dining table). 
%
%
Our methods can fully capture such relations via the learned hierarchy of supertokens, and requires no post-processing. We provide visuals in Appendix, Fig.~\ref{fig:region_vs_full_matterport}

\section{Conclusion}
We presented Point Clustering Encoders (PCE), a decoder-free architecture that processes 3D point clouds as a hierarchy of end-to-end learned spatial supertokens, eliminating the need for parametric decoders and feature skip connections. We demonstrated that due to our parameter-efficient network design, our network excels when supervised with noisy/sparse supervision, performs well across different domains and benchmarks, opens up possibilities for parameter-efficient fine-tuning and gracefully scales to large-scale point clouds.





\label{sec:conclusion}

\newpage

\begin{ack}
The financial support by the grants NSF FRR 2220868, NSF IIS 2212433, and ONR N00014-22-1-2677 is gratefully appreciated.
\end{ack}

%
%
\bibliographystyle{pce_draft/splncs04}
\bibliography{pce_draft/main}

\newpage
\appendix

\section{Reversible Attention Pooling (RAP) Algorithm}

\begin{algorithm}[H]
\caption{Reversible Attention Pooling (RAP) from Stage $k-1$ to Stage $k$}
\label{app:alg:spatial_supertoken_formation}
\DontPrintSemicolon
\SetKwInOut{Input}{Input}
\SetKwInOut{Output}{Output}
\SetKwFunction{FAssign}{AssignmentUpdate}
\SetKwProg{Fn}{Function}{:}{}

\Input{$\mathcal T = (\mathbf{X}_{k-1},\mathbf{F}_{k-1})$ with
$\mathbf{X}_{k-1} \in \mathbb{R}^{N_{k-1} \times d_x}$ and
$\mathbf{F}_{k-1} \in \mathbb{R}^{N_{k-1} \times d_f}$; heads $H$; temperature $\tau > 0$; refinement steps $L$; token priors $\{\mathbf{m}_{k-1}^{(h)}\}_{h=1}^H \in \mathbb{R}^{N_{k-1}}$.
}
\Output{Spatial supertokens $\mathcal S = (\mathbf{X}_{k},\mathbf{F}_{k})$, $\mathbf{X}_{k} \in \mathbb{R}^{N_{k} \times d_x}$ and
$\mathbf{F}_{k} \in \mathbb{R}^{N_{k} \times d_f}$;\\
assignment matrices $\{\mathbf{A}_k^{(h)}\}_{h=1}^{H} \in \mathbb{R}^{N_{k-1} \times N_{k}}$ (sparse over topology).
}
\BlankLine

\Fn{\FAssign{$\mathbf{F}_k,\, \mathbf{A}_k,\, \mathbf{m},\, \mathbf{F}_{k-1},\, \alpha$}}{
    \tcp{Compute mass-weighted downsampling operator}
    $\mathbf{A}_{\downarrow}[s,t] \leftarrow \mathbf{m}(t)\,\mathbf{A}_k[t,s] \;/\; \sum_{t'}\mathbf{m}(t')\,\mathbf{A}_k[t',s]$\;
    \tcp{Aggregate fine-level information into supertokens}
    $\mathbf{F}_k \leftarrow (1-\alpha)\,\mathbf{F}_k + \alpha\,\mathbf{A}_{\downarrow}\,\mathbf{F}_{k-1}$\;
    \Return{$\mathbf{F}_k$}\;
}
\BlankLine

\textbf{Initialization}\;
$\mathbf{X}_k \leftarrow \mathrm{SupertokenLocInit}\!\left(\mathcal T \right)$
\tcp*{e.g. means of pooled child locations}
$\mathbf{F}_k \leftarrow \mathrm{SupertokenFeatInit}\!\left(\mathcal T, \mathbf{X}_k\right)$; $\mathbf{G}_k^{(h)}\leftarrow\mathbf{F}_k^{(h)}$, $h=1,\ldots,H$\;
$\mathcal S \leftarrow (\mathbf{X}_{k},\mathbf{F}_{k})$\;
$\mathcal{N}_{\mathcal{T} \rightarrow \mathcal{S}} \leftarrow \mathrm{TopologyGenerator}(\mathcal{T}, \mathcal{S})$
\tcp*{union over loc. spatial or feature-based}
\BlankLine

\For{$\ell = 1$ \KwTo $L$}{
  \tcp{Step 1: Estimate soft token-to-supertoken assignments}
  \For{$h = 1$ \KwTo $H$}{
    $K^{(h)} \leftarrow \mathrm{LN}(\mathbf{F}_{k-1})W_K^{(h)}$\;
    $Q^{(h)} \leftarrow \mathrm{LN}(\mathbf{F}_{k})W_Q^{(h)}$\;
    $K^{(h)},Q^{(h)} \leftarrow \mathrm{PE}_{t}^{(h)}(K^{(h)}),\,\mathrm{PE}_{s}^{(h)}(Q^{(h)})$\;
    \For{$t = 1$ \KwTo $N_{k-1}$}{
      \ForEach{$s \in \mathcal{N}_{\mathcal{T} \rightarrow \mathcal{S}}(t)$}{
        $\mathrm{logits}^{(h)}_{ts} \leftarrow
        \langle K^{(h)}_{t}, Q^{(h)}_{s}\rangle/(\sqrt{d_h}\,\tau)$\;
      }
      $\mathbf{A}_k^{(h)}[t,s] \leftarrow
      \mathrm{softmax}_{s \in \mathcal{N}_{\mathcal{T} \rightarrow \mathcal{S}}(t)}
      \!\bigl(\mathrm{logits}^{(h)}_{ts}\bigr)$\;
    }
  }
  \BlankLine
  \tcp{Step 2: Update supertoken locations via mean across heads}
  $\mathbf{X}_k \leftarrow \mathrm{mean}_h\!\left[
    \FAssign{$\mathbf{X}_k,\, \mathbf{A}_k^{(h)},\, \mathbf{m}_{k-1}^{(h)},\, \mathbf{X}_{k-1},\,
    \alpha_\ell := \tfrac{\ell}{L}$}
  \right]$\;
  \BlankLine
  \tcp{Step 3: Update supertoken features per head then project}
  \For{$h = 1$ \KwTo $H$}{
    $\mathbf{V}^{(h)} \leftarrow \mathbf{F}^{(h)}_{k-1}W_V^{(h)}$ 
    $\mathbf{G}^{(h)}_k \leftarrow
    \FAssign{$\mathbf{G}^{(h)}_k,\, \mathbf{A}_k^{(h)},\, \mathbf{m}_{k-1}^{(h)},\,
    \mathbf{V}^{(h)},\,
    \alpha_\ell := \tfrac{\ell}{L}$}$\;
  }
  $\mathbf{F}_k \leftarrow \bigl[\bigoplus_{h=1}^H \mathbf{G}^{(h)}_k\bigr] W_O$
  \tcp*{concatenate heads and project}
  \BlankLine
  \tcp{Step 4: Refine supertoken features with feed-forward block}
  $\mathbf{F}_k \leftarrow \mathrm{LN}\!\bigl(\mathbf{F}_k + \mathrm{MLP}(\mathbf{F}_k)\bigr)$\;
  $\mathcal S \leftarrow (\mathbf{X}_{k},\mathbf{F}_{k})$\;
}
\BlankLine
\Return{$\mathcal S,\, \{\mathbf{A}_k^{(h)}\}_{h=1}^{H}$}\;
\end{algorithm}

\textbf{Note:} Theory uses $H=1$; Appendix~\ref{app:sec:multistability_heads} discusses alternative groupings and reports the preliminary ablation of $H>1$ in Table~\ref{tab:multihead_ablation}.


\newpage
\subsection{RAP Operator Visualization}

\begin{figure}[H]
    \centering
    \includegraphics[width=\linewidth]{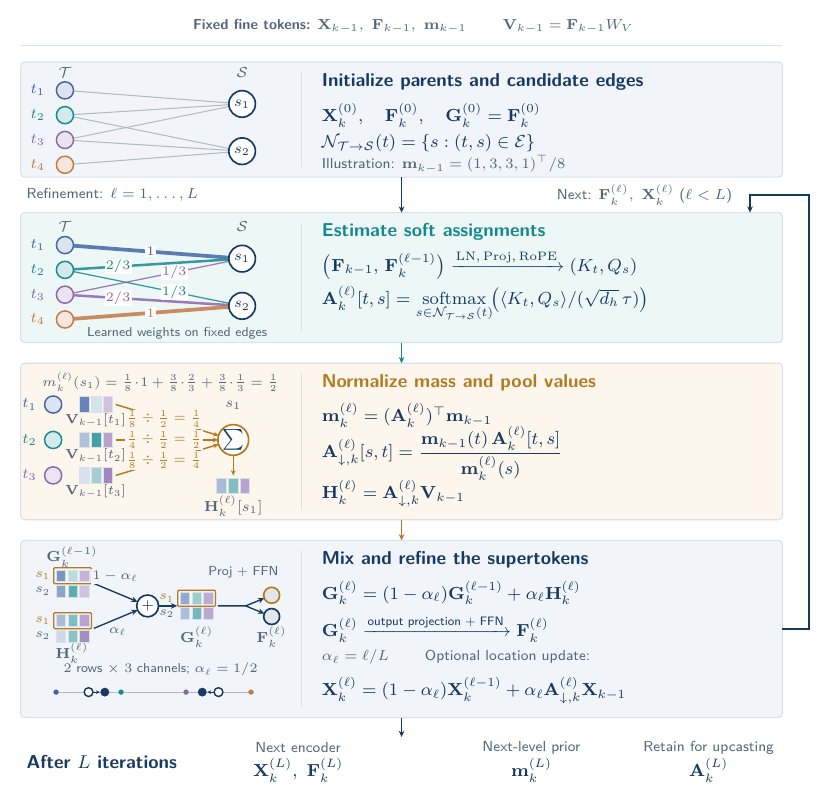}
    \caption{\textbf{Reversible Attention Pooling (RAP).} Four fine tokens $\mathcal T$ and two parent supertokens $\mathcal S$ illustrate transition $k$. Node colors identify fine tokens; each three-cell strip depicts one dense feature row, with fill intensity encoding illustrative component values. Initialization fixes the candidate edges, while their assignment weights change during refinement. In the attention panel, line widths and labels encode $\mathbf A_k^{(\ell)}[t,s]$. The pooling panel follows $s_1$: its three incoming mass contributions sum to $m_k^{(\ell)}(s_1)=1/2$, giving normalized weights $(1/4,1/2,1/4)$. Pooling arrows aggregate whole feature rows from fine tokens to parents, yielding $\mathbf H_k^{(\ell)}[s_1]$. The refinement panel shows the full matrices: two supertoken rows $(s_1,s_2)$ and three illustrative feature channels, with the $s_1$ row outlined in gold. For the second row, $\mathbf V_{k-1}[t_4]=\mathbf V_{k-1}[t_3]$. The pooled matrix mixes with the persistent state $\mathbf G_k^{(\ell-1)}$, then projection and refinement produce $\mathbf F_k^{(\ell)}$ for both parents. The location inset shows hollow previous and filled updated parent positions for $\alpha_\ell=1/2$; location refinement is optional and retains the candidate edges. Here $\mathbf X$, $\mathbf F$, and $\mathbf m$ denote locations, features, and probability masses, and $\mathbf V$ contains projected fine features. Fine inputs remain fixed, whereas queries and their positional encoding use the previous parent state. Softmax acts over candidate parents; $d_h$ is the key/query dimension per head and $\tau>0$ the temperature. After $L$ iterations, the last assignments are retained for upcasting and the final masses become the next-level prior. Head indices are suppressed.}
    \label{fig:rap}
\end{figure}

\newpage
\subsection{RAP in U-Net-style Architectures}

\begin{figure}[H]
    \centering
    \includegraphics[width=\linewidth]{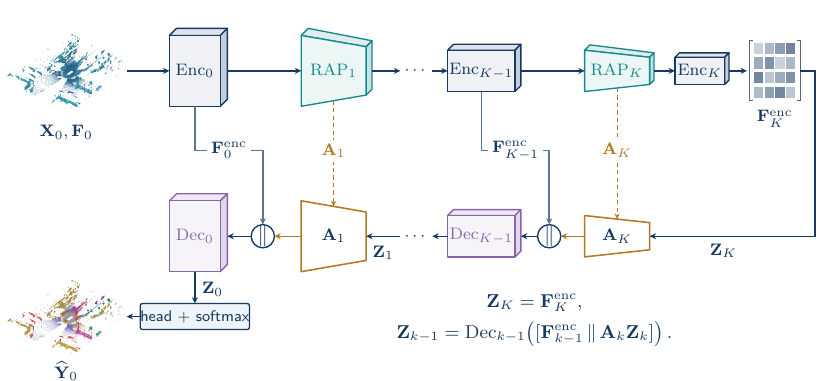}
    \caption{\textbf{RAP with U-Net-style decoding.} Reversible Attention Pooling (RAP) can also be used as an add-on to existing encoder--decoder pipelines, replacing their pooling and upcasting operators. RAP forms the encoder hierarchy and retains its soft assignments $\mathbf{A}_k$. Each decoder stage upcasts the coarse features through $\mathbf{A}_k\mathbf{Z}_k$, concatenates the encoder features at the same resolution, and then applies a parametric decoder block. Here $\mathbf{F}_k^{\mathrm{enc}}$ denotes the output of $\mathrm{Enc}_k$, $\mathbf{Z}_k$ denotes decoder features, and $\Vert$ denotes channelwise concatenation. The prediction head follows the final decoder. As in Fig.~\ref{fig:pce_overview}, shaded blocks contain trainable parameters, while outlined assignment operators reuse the encoder's learned assignments through sparse matrix multiplication. This U-Net-style variant retains feature skip connections and decoder computation; our primary goal remains to move heavy computation to the encoder side, as in the decoder-free PCE architecture of Fig.~\ref{fig:pce_overview}.}
    \label{fig:pceunet}
\end{figure}

Figure~\ref{fig:pceunet} illustrates RAP as an add-on to U-Net-style pipelines. Grid pooling uses rigid, non-overlapping cells; sparse-convolution pooling in sparse U-Nets~\cite{lee2025mosaic3d} also has non-overlapping support when kernel size equals stride, using learned kernels shared across locations and independent of feature context. RAP can initialize from these operations and iteratively refine their supertokens with context-dependent assignments. For upcasting, reusing $\mathbf{A}_k$ couples the encoder and decoder through an \emph{assignment skip connection}. Parametric decoder blocks can then process the upcast signal, optionally concatenated with same-resolution encoder features through \emph{feature skip connections}, as in U-Net.

\clearpage
\section{Ablations}
\label{subsec:ablations}
Here, we ablate architectural choices regarding the RAP layers. In Tab.~\ref{tab:centroid_topology_ablation} (\textit{left}) we start with a baseline from a fully local (spatial) RAP with a grid neighborhood of radius $(3,3,3,4)$ and static supertokens.
We add the dynamic supertoken update (+Dynamic Supertokens) which leads to +0.9\% mIoU. 
Then, we additionally substitute the last local RAP layer with our serialized RAP with serialized window 64 (++Serialized RAP), yielding an additional 0.8\% mIoU.
This justifies our model choices in Sec \ref{sec:rap}.
With dynamic supertokens, the fixed-candidate variant reaches 81.1\% mIoU, while the reported parent-reserialization and grid-based reassignment variants reach 79.2\%, and the 1-NN reassignment variant reaches 80.0\%. These variants concern the RAP cross-neighborhoods, formed from parent windows and fine-token-to-parent memberships. The comparison favors retaining the initial RAP candidate graph in the reported setting; it does not isolate a single refresh of the following encoder's intra-level connectivity. Convex-hull containment alone does not guarantee unchanged neighborhoods.
In Tab.~\ref{tab:centroid_topology_ablation} (\textit{right}) we show that refinement iterations from 2 to 3  help (+0.2\% mIoU) while adding mass propagation via the learned hierarchy instead of selecting the masses uniformly at every layer also helps (+0.3\% mIoU).
\begin{table}[!ht]
    \caption{\textbf{Dynamic Supertokens and topology ablation.} All variants are evaluated on nuScenes Val without test-time augmentation. Spatial RAP: grid-radius (3,3,3,4); dynamic supertokens update parent coordinates; Serialized RAP substitutes the last spatial RAP layer with a serialized window of $64$. Re-serialization variants rebuild the parent windows used for RAP cross-neighborhoods and optionally recompute fine-token-to-parent memberships from moved parents (using grid-based or 1-NN rules). \textbf{Iterations and mass propagation ablation.} Uniform denotes independent uniform token masses; propagate denotes token-mass propagation through the learned hierarchy.}\label{tab:centroid_topology_ablation}
    \centering
        \vspace{1mm}
        \resizebox{0.54\linewidth}{!}{%
        \begin{tabular}{lrrrr}\toprule
        Variant & mIoU & mAcc & allAcc & Latency \\\midrule
        Spatial RAP  & 79.4 & 85.6 & 94.5 & - \\
        ~ + Dynamic Supertokens & 80.3 & 86.6 & 94.6 & +5\% \\
        ~~ ++ Serialized RAP & \textbf{81.1} & \textbf{87.1} & \textbf{94.6} & +5\% \\
        ~~~ +++ Reserialize parent & 79.2 & 85.2 & 94.4 & +6\% \\
        ~~~~ ++++ Reserialize assignments: grid & 79.2 & 85.5 & 94.4 & +11\% \\
        ~~~~ ++++ Reserialize assignments: 1-NN & 80.0 & 85.5 & 94.5 & +11\% \\
        \bottomrule
        \end{tabular}
        }
    \centering
        \vspace{1mm}
        \resizebox{0.45\linewidth}{!}{%
        \begin{tabular}{llrrr}\toprule
        Variant & Setting & mIoU & mAcc & allAcc \\\midrule
        Spatial RAP & it: 2, uniform & 79.8 & 86.4 & 94.5 \\
        Spatial RAP & it: 3, uniform & 80.0 & 86.4 & 94.6 \\
        Spatial RAP & it: 3, propagate & 80.3 & 86.6 & 94.6 \\
        \bottomrule
        \end{tabular}
        }
\end{table}

\textbf{Number of grouping heads.} Appendix~\ref{app:sec:multistability_heads} discusses alternative groupings and reports a preliminary multi-head ablation; the other experiments use $H=1$.

\clearpage
\section{Self-Supervised Learning}
\label{app:ssl}
This section details the pretraining and downstream adaptation protocols of Section~\ref{subsec:ssl}. We adopt a student--teacher approach, with teacher parameters updated by an exponential moving average of the student, and progressively increase the difficulty of the pretext tasks.

\textbf{View Generation} To train the models we follow the view generation of \cite{wu2023msc}. We generate 2 global views of a given point cloud with large mask sizes $[0.4,1]$ where the second is sampled with center inside the first and with random spatial (z-axis rotation up to $\pi/3$, scaling between 0.9 and 1.1, flip). These additionally include slight random Gaussian jitter ($\sigma=0.005$) to point coordinates. We also add 4 local views with smaller cropping ratios $[0.05,0.4]$ again with centers inside the global views as well as 2 masked views from the global views with large mask ratios where the features on random patches are substituted by learnable mask tokens. Subtle point, masking is happening after the sparse stem, aka a small convolutional point embedding layer. These masked points are also jittered more heavily ($\sigma=0.05$) to avoid introducing heavy dependence on their location since their features are masked. Adjusting these ratios during pretraining increases the difficulty of the tasks akin to curriculum learning \cite{curriculum}. We adjust the mask size from 10cm to 40cm and mask ratio from 30\% to 70\% over the first 5\% of the training process.

\textbf{Point Self-Distillation} The student network processes the local and masked views and the goal is to align with the global views processed by the teacher by aligning the spatial supertokens of that stage. Each local view is aligned with the first global view, while the masked views are aligned with all global views. All loss terms are evenly weighted. For each view, the four-transition PCE hierarchy produces coarsest features $\mathbf F_4$ and assignments $\mathbf A_1,\ldots,\mathbf A_4$. We transport the coarsest features to level~2 using $\mathbf F_2^{\mathrm{up}}=\mathbf A_3\mathbf A_4\mathbf F_4=\mathbf U_{3:4}\mathbf F_4$. No intermediate encoder features are concatenated into this SSL readout. A pointwise nonlinear head, comprising an MLP, feature normalization, and a learned prototype projection, processes these level-2 features. Coordinate-based matching at level~2 identifies the student--teacher pairs; a student softmax is matched to Sinkhorn--Knopp teacher targets. As in \cite{wu2025sonata} we apply DINOv2 \cite{oquab2023dinov2} pretraining including Sinkhorn-Knopp centering \cite{caron2020unsupervised} with 4096 prototypes, KoLeo regularizations \cite{sablayrolles2018spreading} and clustering assignments \cite{caron2020unsupervised}.  We also apply a progressive scheduler to the teacher's temperature from 0.04 to 0.07 during the first 10 epochs while the student temperature stays at 0.1.

\textbf{Training} We train PCE on the collection of these three outdoor datasets (Waymo \cite{sun2020waymo}, Nuscenes \cite{caesar2020nuscenes}, Semantic Kitti \cite{behley2019semantickitti}) for 200 epochs, using AdamW optimizer \cite{loshchilov2018decoupled} with a batch size of 96 distributed across 8 NVIDIA B200 GPUs 180 GB HBM3e, 64CPUs, 256GB RAM  (for a week for pretraining and 1 B200 GPUs 180 GB HBM3e for fine-tuning for 1.5 days). The learning rate linearly warms up over the first 10 epochs to a base value of 0.004, then decays following a cosine schedule. We apply weight decay from 0.04 to 0.2 and momentum 0.994 to 1. We scale the PCE hierarchy to encoder depths $(3,3,3,12,3)$ and channels $(48,96,192,384,504)$, retaining the encoder block types and spatial/serialized RAP structure described in Section~\ref{sec:pce_hierarchy}. This gives a 39.5M-parameter backbone. The four transitions retain the supervision resolution used by Sonata while replacing its upsampling with our learned assignment operators.

\textbf{Downstream adaptation and prediction.} All PCE protocols initialize from the same SSL-pretrained encoder hierarchy; the nonlinear prototype head is discarded. The semantic prediction head, is a shared affine map $h(\mathbf F)=\mathbf F W+\mathbf1b^\top$ to the dataset's classes. For the decoder-free main-table rows, PCE-FU predicts $\mathbf P_0=\mathrm{softmax}_C(h(\mathbf U_{1:K}\mathbf F_K))$; the affine map may equivalently precede feature/logit upcasting, as derived in Appendix~\ref{app:sec:prediction_heads}. PCE-PU instead predicts $\mathbf P_0=\mathbf U_{1:K}\mathrm{softmax}_C(h(\mathbf F_K))$. These downstream readouts do not alter the intermediate-level SSL objective.

Affine-head probing fixes both encoder blocks and RAP. Decoder probing fixes the pretrained backbone and trains the added decoder and affine head. In PCE, decoder stages use the learned assignment operators to upcast features, with optional concatenation of same-resolution encoder features before processing (Fig.~\ref{fig:pceunet}). Removing these feature skips does not remove the assignment-based upcasting path. Full fine-tuning trains the encoder blocks and RAP together with the head and, when present, the decoder. The decoder-free and decoder-based full-fine-tuning rows therefore compare prediction capacity under the same adaptation regime. RAP adaptation trains RAP and the affine head while keeping the encoder blocks fixed.

\clearpage
\subsection{Point-to-group similarity from pretrained features}
\label{app:ssl_queries}
PCE provides direct access to spatial supertokens and their learned assignments, enabling group-level probing. Feature similarity can be computed in supertoken space and displayed at the original points. Complementary to PCA-colored features and $k$-means clustering~\cite{wu2025sonata}, this view uses the grouping produced by the forward pass, without additional clustering or a trained probe.

Figure~\ref{fig:ssl_supertoken_queries} uses the same frozen SSL-pretrained student across all three datasets, without downstream adaptation or a semantic prediction head. Define $s(t)=\arg\max_s\mathbf U_{1:4}[t,s]$. Given a query $t_q$, we color each finest-level token by $c_q(t)=\cos(\mathbf F_4[s(t_q)],\mathbf F_4[s(t)])$. The soft assignments are composed before taking the argmax; raw points inherit their finest-level token's score through the preprocessing inverse map. Ground truth only selects and identifies illustrative queries and provides visual reference; it does not enter the features or similarity calculation.

\begin{figure}[H]
    \centering
    \includegraphics[width=\textwidth]{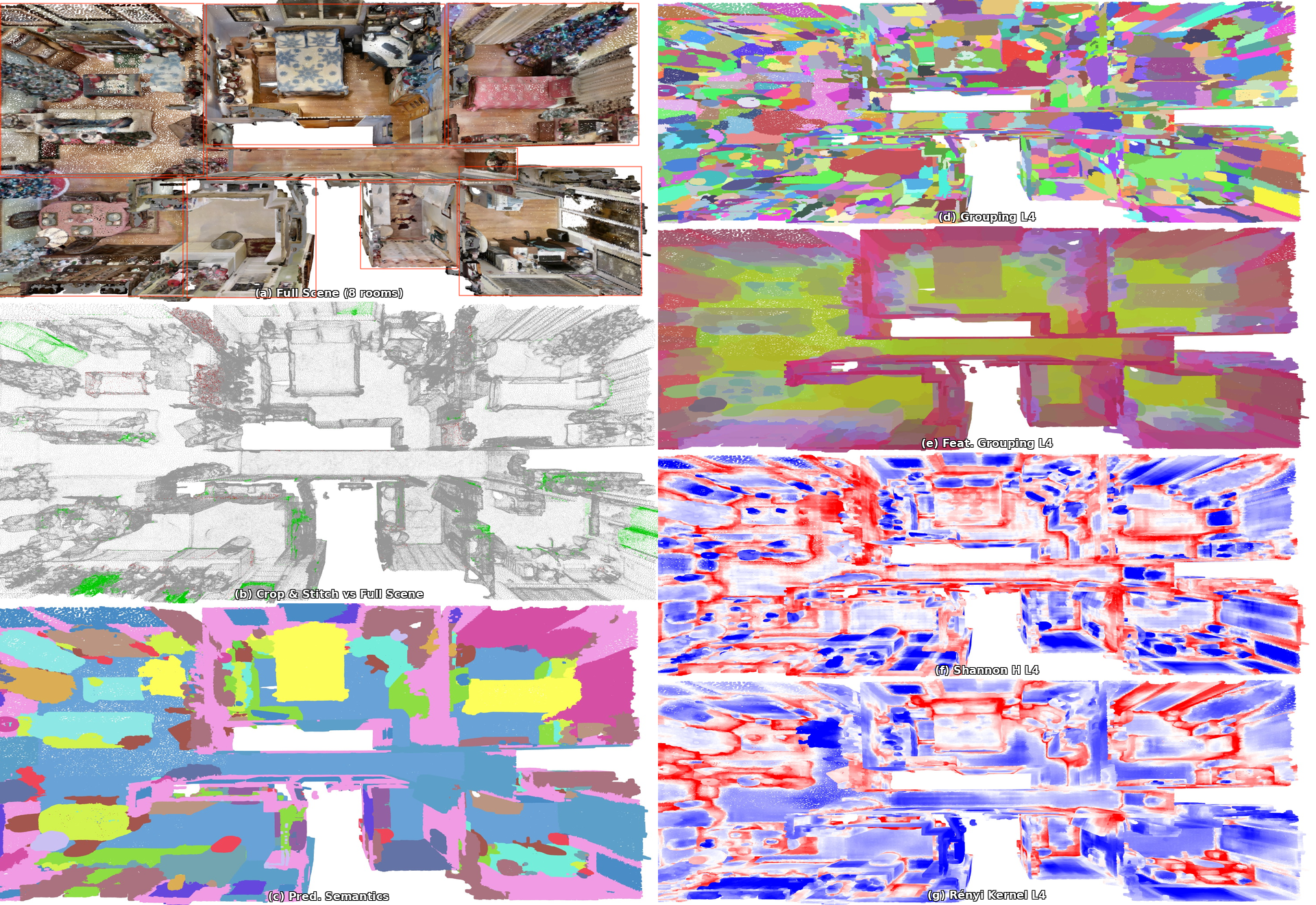}
    \caption{
        Full-scene vs.\ crop-and-stitch comparison on Matterport3D scene \texttt{RPmz2sHmrrY}.
        \textit{Left column:}
        \textbf{(a)} Matterport3D input RGB point cloud (8 rooms shown in red boxes).
        Total points: 1{,}384{,}701; average points per room: $\sim$173{,}087.
        \textbf{(b)} Green points indicate predictions \emph{corrected} by native hierarchical full-scene processing compared to cropping the regions and stitching the predictions; red points indicate the opposite.
        \textbf{(c)} Predicted semantics.
        \textit{Right column:}
        \textbf{(d)} Final grouping into superpoints at level $\ell{=}4$.
        \textbf{(e)} Same as \textbf{(d)} but colored by feature similarity via upcasting on the PCA-projected superpoint features.
        \textbf{(f)} Shannon entropy of the soft assignment distribution (not kernelized membership); high entropy indicates points shared across multiple superpoints.
        \textbf{(g)} Rényi kernel entropy at $\ell{=}4$; unlike Shannon, this uses kernelized membership accounting for feature-space diversity among parent superpoints.
        Matterport3d test contains up to 42 regions and up to 6.3M points in full scenes, including multi-floor houses.
        We can also observe that in Feature Grouping finer level detail is preserved (e.g., a table with plates on top, or a bed with pillows) even though in the semantic predictions of the fewer classes of Matterport3D they will be assigned to the same label.
        However, the model keeps the option of finer-level classes (which exist for example in Matterport3D-160) open by assigning the points to different groups and these groups to close but different features.
    }
    \label{fig:region_vs_full_matterport}
\end{figure}

The learned soft assignments additionally provide entropy maps of grouping ambiguity at multiple hierarchy levels, with no direct analogue in PCA coloring or hard $k$-means partitions. These maps can highlight boundaries between regions with dissimilar features, as illustrated by our indoor visualizations in Figures~\ref{fig:renyi_qualitative}--\ref{fig:renyi_qualitative_matterport} and~\ref{fig:region_vs_full_matterport}.

\begin{figure}[H]
    \centering
    \includegraphics[page=1,width=\linewidth]{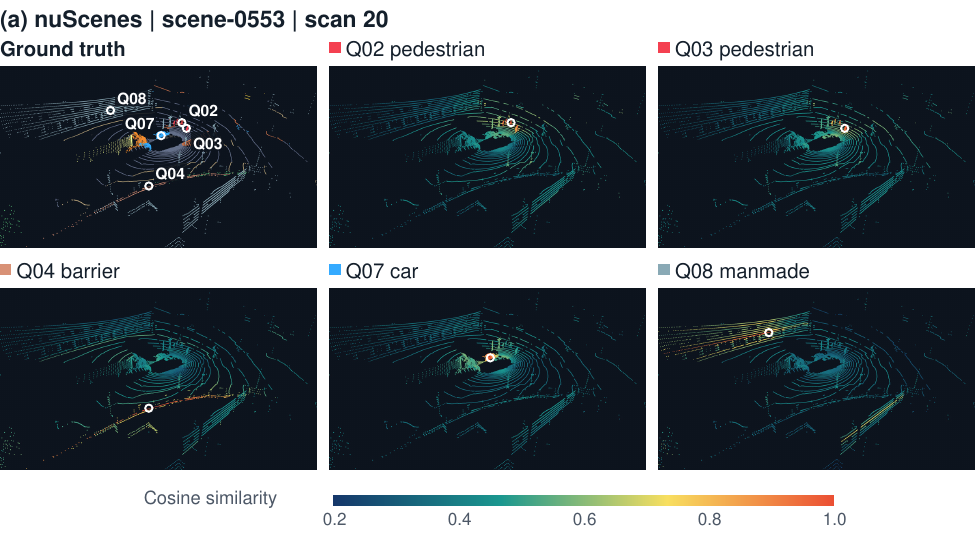}
    \caption{\textbf{Point-to-group feature similarity before downstream adaptation.} Ground truth is shown only as a visual reference. Similarity colors use the same cosine scale, clipped to $[0.2,1]$, throughout. The pretrained model compares native coarsest supertoken features, and each point receives the score of its argmax supertoken under $\mathbf U_{1:4}$. These maps visualize feature similarity from the pretrained model, without any downstream fine-tuning.}
    \label{fig:ssl_supertoken_queries}
\end{figure}

\clearpage
\begin{figure}[H]
    \ContinuedFloat
    \centering
    \includegraphics[page=2,width=\linewidth]{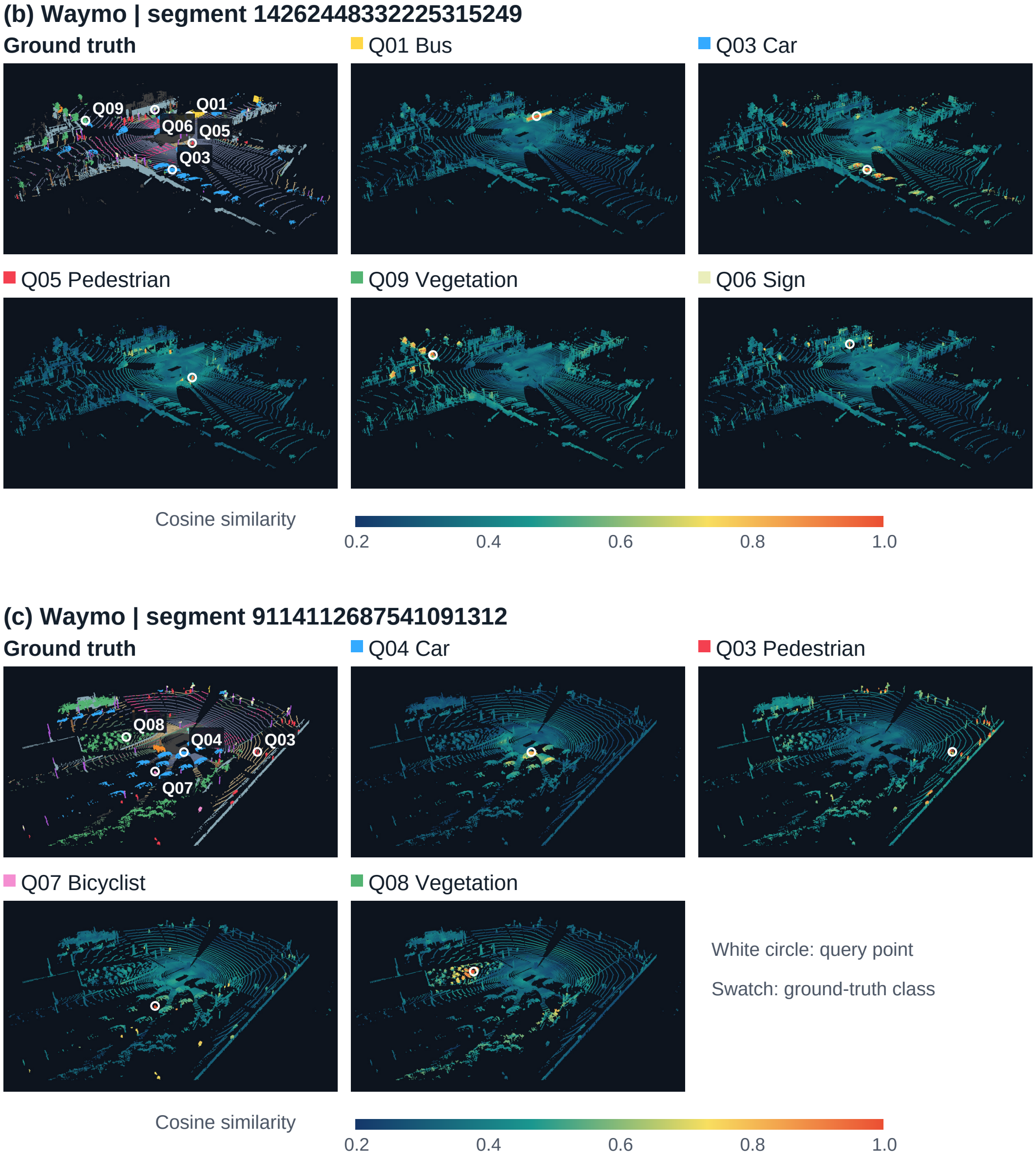}
    \caption[]{\textbf{Point-to-group feature similarity before downstream adaptation (continued).} Two Waymo scenes, each with ground truth followed by its selected queries across two rows. The class swatches, query markers, and cosine scale follow the first page of the figure.}
\end{figure}

\clearpage
\begin{figure}[H]
    \ContinuedFloat
    \centering
    \includegraphics[page=3,width=\linewidth]{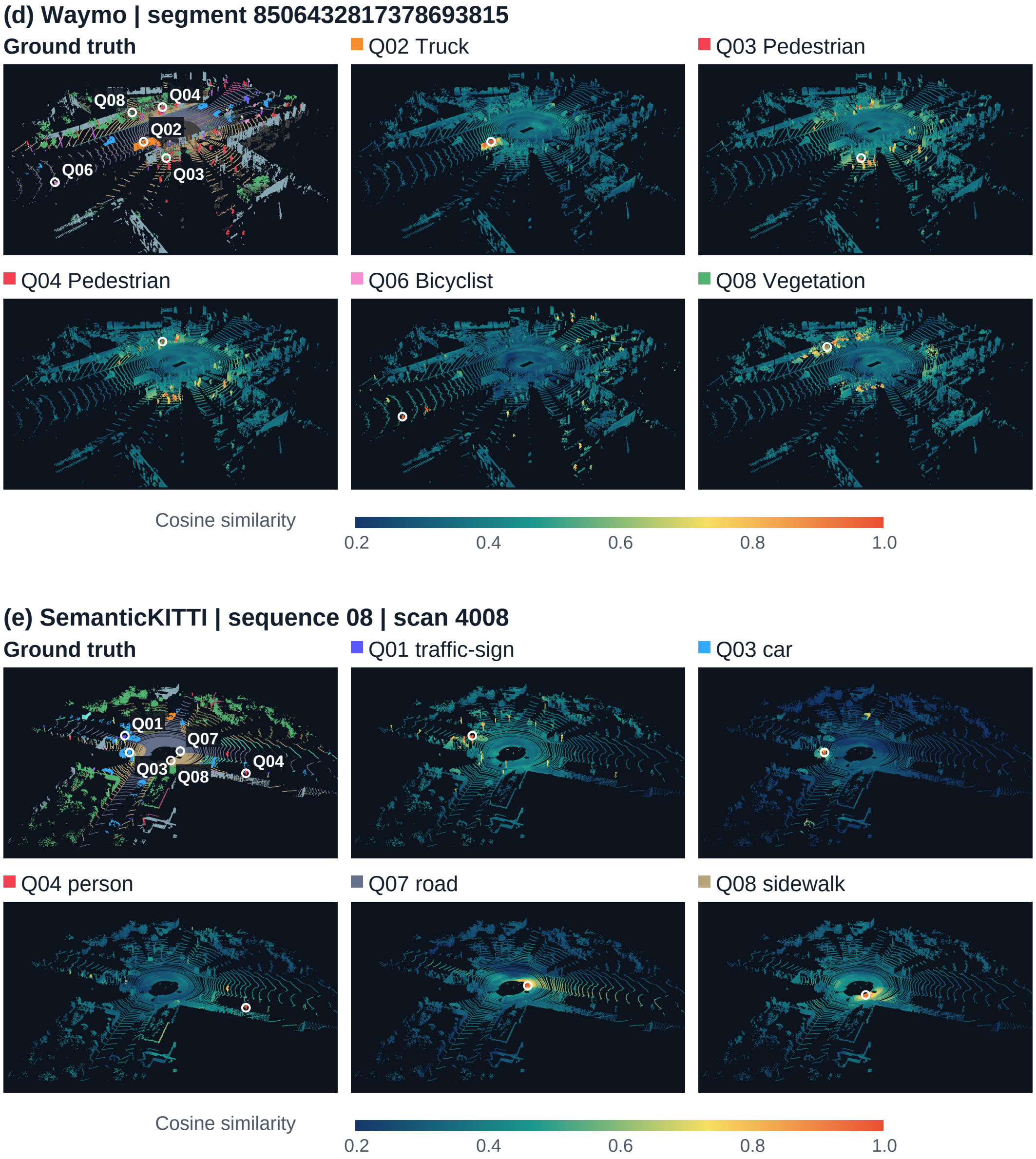}
    \caption[]{\textbf{Point-to-group feature similarity before downstream adaptation (continued).} Waymo and SemanticKITTI scenes, each with ground truth followed by five selected queries across two rows. The class swatches, query markers, and cosine scale follow the first page of the figure.}
\end{figure}

\clearpage
\section{Outdoor Semantic Segmentation}
\label{app:sec:experimental_details}

\subsection{Additional Experimental Details}
\label{app:sec:outdoor_semseg}
This section collects the training details, model settings, and additional qualitative material corresponding to the outdoor semantic segmentation experiments in Section~\ref{subsec:outdoors}. In Table \ref{tab:outdoor_semseg_data_augmentations}, \ref{tab:outdoor_semseg_model_setting} we provide the training details and model specification. The full training and evaluation was executed on a single NVIDIA B200 GPU with 180 GB HBM3e, 32 CPU, 256GB RAM for two days for training and one for precise evaluation.

\begin{table}[!ht]
    \centering
    \caption{Outdoor Sem. Seg. Training and Data Augmentations.}
    \label{tab:outdoor_semseg_training_setting}
    \label{tab:outdoor_semseg_data_augmentations}
    \vspace{1mm}
    \resizebox{\linewidth}{!}{%
    \begin{tabular}{lll@{\hspace{2em}}ll}\toprule
    \multicolumn{3}{c}{Outdoor Sem. Seg. Training} & \multicolumn{2}{c}{Outdoor Sem. Seg. Data Augmentations} \\
    \cmidrule(lr){1-3}\cmidrule(lr){4-5}
    Config & Scratch & +PPT & Augmentation & Parameters \\\midrule
    optimizer & AdamW & AdamW & random rotate & axis:z, angle: $[-\pi,\pi]$, p: 0.5 \\
    scheduler & OneCycleLR, cosine & Cosine & point clipping & $[-75.2,75.2]^2\times[-4,2]$ \\
    criteria & CrossEntropy (1), Lovasz (1) & CrossEntropy (1), Lovasz (1) & random scale & $[0.9,1.1]$ \\
    learning rate & $2\times10^{-3}$ & $2\times10^{-3}$ & random flip & p: 0.5 \\
    lr scalers & block/down: $10^{-1}$; tau: $2.5\times10^{-2}$ & block: $10^{-1}$ & random jitter & $\sigma: 0.005$, clip 0.02 \\
    weight decay & $5\times10^{-3}$ & $5\times10^{-3}$ & grid sampling & grid size 0.05 \\
    batch size & 12 total & 24 total & test-time rotations & z: $0,\frac{\pi}{2},\pi,\frac{3\pi}{2}$ \\
    datasets & nuScenes / Waymo / Sem.KITTI & nuScenes (1) / Waymo (1) / Sem.KITTI (1) & mix probability & 0.0 \\
    warmup & pct\_start 0.04 ($\approx$2 epochs) & 9k iters & & \\
    training length & 50 epochs & 180k iters & & \\
    mixed precision & fp16 AMP & - & & \\
    \bottomrule
    \end{tabular}
    }
\end{table}

\begin{table}[!ht]
    \caption{Outdoor Semantic Segmentation Model Settings. }\label{tab:outdoor_semseg_model_setting}
    \centering
        \vspace{1mm}
        \resizebox{\linewidth}{!}{%
        \begin{tabular}{ll@{\hspace{2em}}ll}\toprule
        Config & Value & Config & Value \\\midrule
        serialization pattern & Z + TZ + H + TH & grouping layers & [True, True, True, True] \\
        patch interaction & Shift + Shuffle Order & RAP & [spatial,spatial,serialized,serialized] \\
        positional encoding & 3-RoPE-1D, freq. 100, & grouping edge mode & [grid radius, grid radius, serialized parent partition, serialized parent partition] \\
        intra-token encoder & [sparse conv, sparse conv, sparse conv, ser. attn, ser. attn] & cross-neighborhood & grid radius [3, 3, -, -]; serialized window [-, -, 32, 64] \\
        encoder depth & [2, 2, 2, 6, 2] & recompute cross-edges. & [False,False,False,False]  \\
        encoder channels & [36, 72, 144, 252, 504] & dynamic positions & True \\
        encoder num heads & [-, -, -, 14, 28] & reserialize after move & False \\
        encoder patch size & [-, -, -, 1024, 1024] & grouping temperature & 1.0, fixed \\
        conv. kernel size  & [3,3,3,-,-] & grouping qk dim ratio & 0.5 \\
        decoder depth & [0, 0, 0, 0] & grouping num heads & 1 \\
        down stride & [$\times$2, $\times$2, $\times$2, $\times$2] & grouping iterations & 3  \\
        mlp ratio & 4 & grouping mixing & convex schedule $\alpha_l = l/L$ \\
        qkv bias & True & token masses & \textbf{propagate} / independent / learned \\
        drop path & 0.3 & output head & affine class logits (FU/PU) \\
        feat. skip connections & False & grouping drop path & 0.1 \\
        decoder path & PCE upcasting & grouping dtype & fp32 \\
        class softmax & after upcasting (FU); before (PU) & grouping head gating & none \\
        & & cross positional encoding & 3-RoPE-1D, freq. 100 \\
        \bottomrule
        \end{tabular}
        }
\end{table}

\begin{figure}[H]
    \centering
    \includegraphics[width=\textwidth]{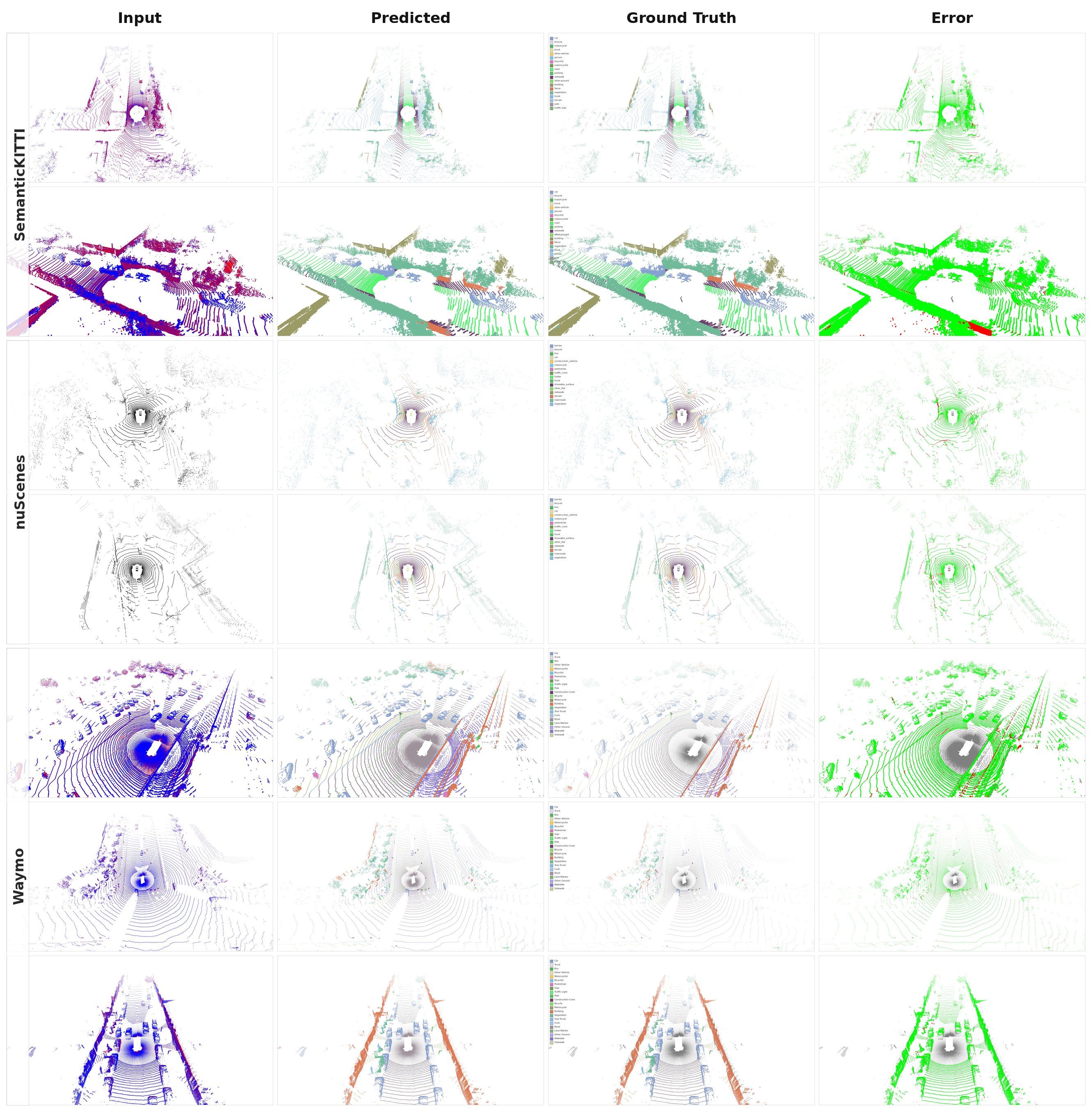}
    \caption{
        Outdoor semantic segmentation qualitative results across SemanticKITTI, nuScenes, and Waymo.
        Columns show the input point cloud, predicted semantics, ground-truth semantics, and
        an error map where green denotes correct predictions and red denotes mistakes.
    }
    \label{fig:outdoor_segmentation_qualitative}
\end{figure}

\begin{figure}[H]
    \centering
    \includegraphics[width=\textwidth]{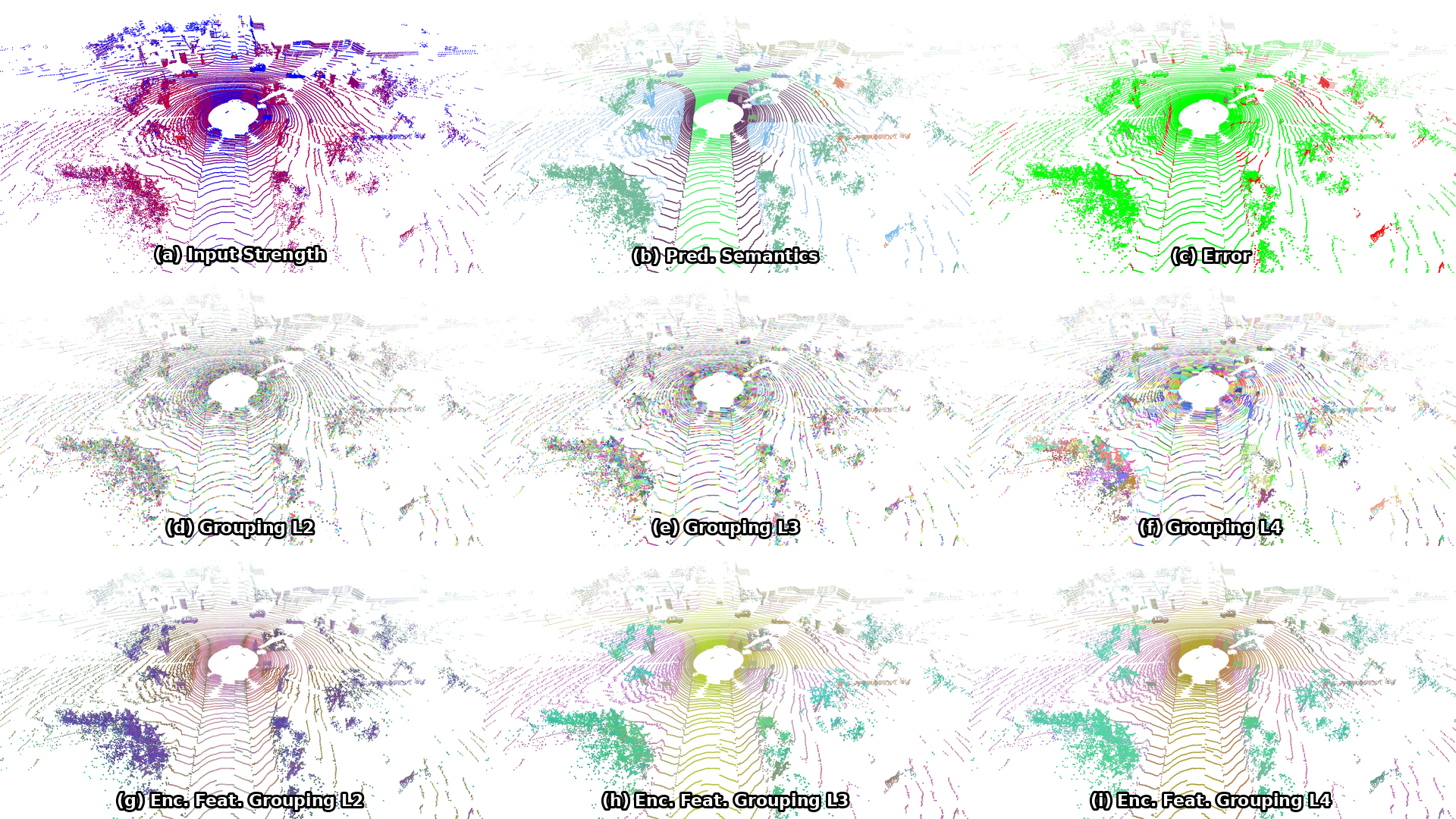}
    \includegraphics[width=\textwidth]{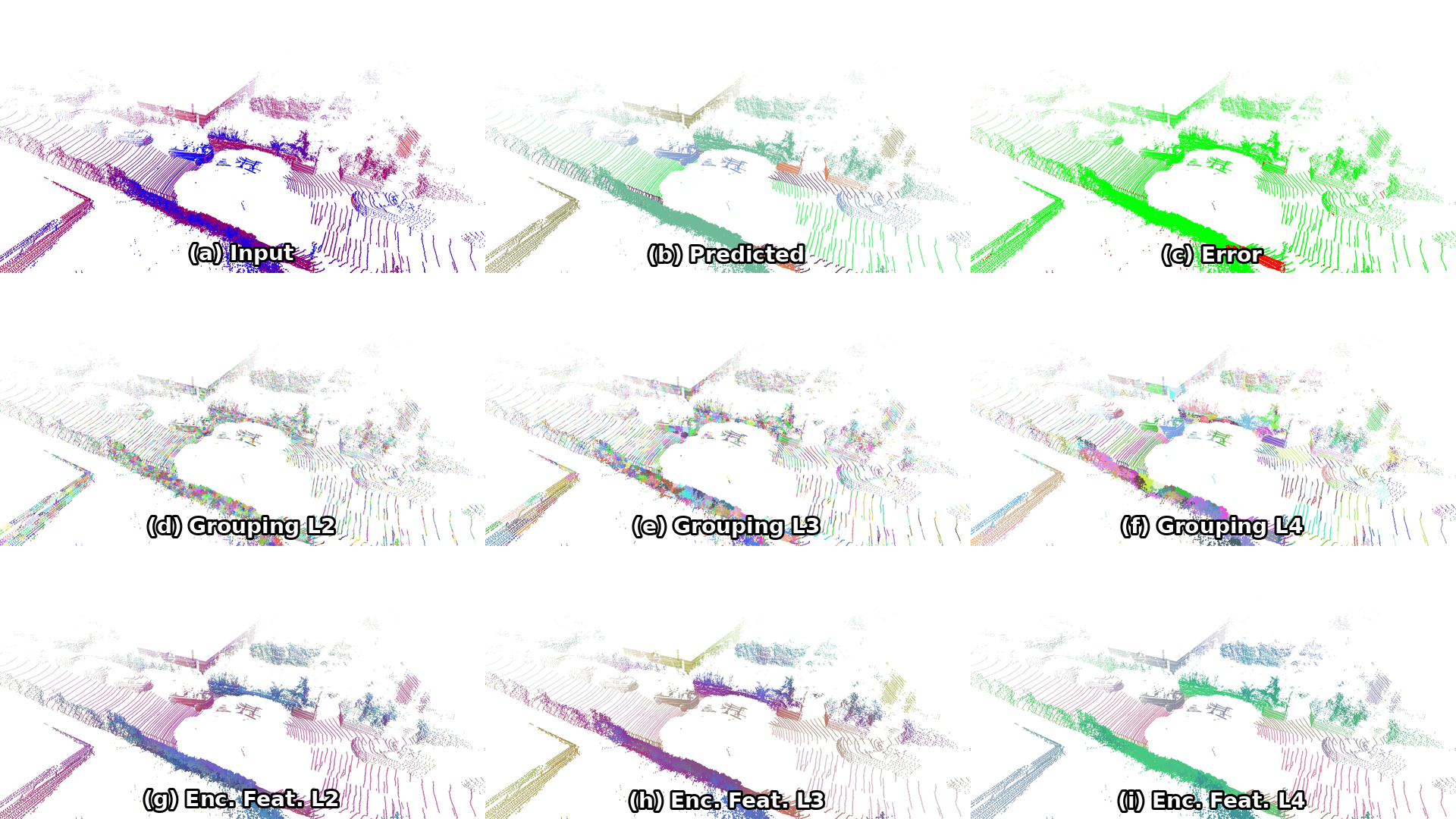}
    \caption{
        SemanticKITTI qualitative visualizations for validation scans \texttt{08\_000006} and \texttt{08\_003521}.
        The first row shows the input LiDAR rendering, semantic prediction, and error map
        (green correct, red incorrect).
        The second row shows learned grouping assignments at levels $\ell{=}2,3,4$, and
        the third row shows the corresponding encoder-feature grouping colors.
    }
    \label{fig:semantic_kitti_viz}
\end{figure}

Figures~\ref{fig:outdoor_segmentation_qualitative} and~\ref{fig:semantic_kitti_viz} provide the additional outdoor semantic segmentation visualizations referenced in Section~\ref{subsec:outdoors}. In Fig. \ref{fig:semantic_kitti_viz} we show the learned groupings as well as the features learned from the encoder in different levels of the hierarchy upcasted via the learned assignment operators. 
\newpage
\newpage

\newpage
\subsection{Internal Self-Adjusting Size Mechanism}
\label{app:sec:self_adjusting}
\begin{figure}[H]
    \centering
    \includegraphics[width=0.8\linewidth, trim=0 0 0 20,clip]{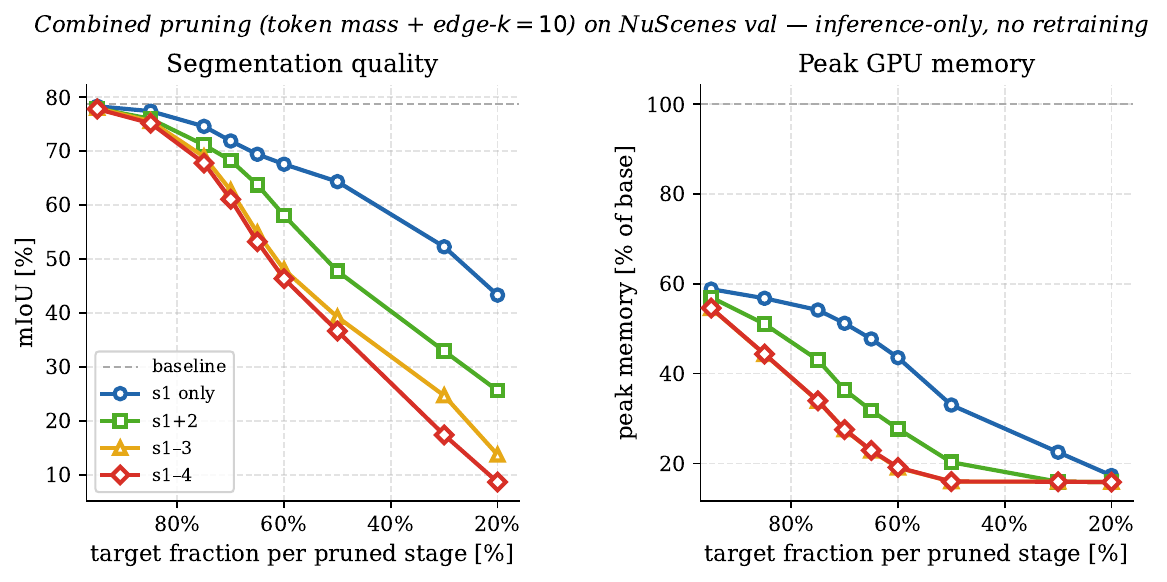}
    \caption{\textbf{Combined pruning (token mass + edge-$k{=}10$) on NuScenes val.}
    Same layout as Figure~\ref{fig:pruning_compact_summary} but with edge-$k{=}10$ applied on top of token pruning at each scope.
    Quality degrades similarly to token-only pruning.
    Memory starts well below baseline even at mild fractions (${\approx}55$ to $60\%$) because the edge filter contributes an additional ${\approx}40\%$ reduction on top of token savings.
    Results inference-only; no pruning-aware retraining.}\label{fig:token_pruning_combined_curves}
\end{figure}

This section collects the visual summaries for the inference-time size-adjustment experiments discussed in Section~\ref{subsec:self_adjusting}. In Fig. \ref{fig:token_pruning_combined_curves} we show the effects of combining our two pruning strategies.

\section{Open-Vocabulary Semantic Segmentation}
\label{app:sec:ovss}

\subsection{Training and Model Setting}
Tables~\ref{tab:mosaic3d_training_setting} and~\ref{tab:mosaic3d_model_setting} provide the training and model settings for the open-vocabulary semantic segmentation experiments in Section~\ref{subsec:ovss}.  The full training and evaluation for the multi-dataset training and evaluation setting was executed on 2 NVIDIA B200 GPUs 180 GB HBM3e, 64 CPUs, 512GB RAM for 5 days for both training and evaluation. 

\textbf{RAP initialization.} At each of the four hierarchy transitions, we initialize parent features with a sparse convolution of kernel size $2$ and stride $2$, followed by normalization and ReLU. Its non-overlapping supports define the initial parent groups. Parent locations are the resulting coarse-grid locations, expressed in the preceding level's grid units. RAP then refines these initial groups using content-dependent assignments.

\begin{table}[H]
    \centering
    \caption{Open-Vocabulary Semantic Segmentation Training Details and Data Augmentations.}
    \label{tab:mosaic3d_training_setting}
    \vspace{1mm}
    \resizebox{\linewidth}{!}{%
    \begin{tabular}{ll@{\hspace{2em}}ll}\toprule
    \multicolumn{2}{c}{Training} & \multicolumn{2}{c}{Data Augmentations} \\
    \cmidrule(lr){1-2}\cmidrule(lr){3-4}
    Config & Value & Augmentation & Parameters \\\midrule
    optimizer & SGD, momentum $0.9$, Nesterov & random rotate $z$ & angle: $[-\pi,\pi]$\,rad, $p{=}0.5$ \\
    scheduler & OneCycleLR, cosine & random rotate $x,y$ & angle: $[-\pi/64,\pi/64]$\,rad, $p{=}0.5$ \\
    criteria & CaptionLoss (contrastive), weight $1.0$ & random scale & $[0.9,1.1]$ \\
    learning rate & $0.1$ & random flip & $p{=}0.5$ \\
    warmup & pct\_start $0.05$ (${\approx}6$ epochs) & random jitter & $\sigma{=}0.005$, clip $0.02$ \\
    lr div. factor & init: $\times10^{-1}$; final: $\times10^{-4}$ & elastic distortion & default \\
    weight decay & $10^{-4}$ & chromatic auto-contrast & $p{=}0.2$ \\
    batch size & $32$ total& chromatic translation & $p{=}0.95$, ratio $0.05$ \\
    datasets & ScanNet / ARKitScenes / ScanNetPP & chromatic jitter & $p{=}0.95$, std $0.05$ \\
              & Matterport3D / Structured3D  & sphere crop & ${\leq}250\text{K}$ pts (ScanNet, MP3D); \\
    training length & $128$ epochs & & $80\%$ sample $+{\leq}120\text{K}$ pts (others) \\
    mixed precision & fp16 AMP & voxel grid size & $0.02$\,m \\
    input features & RGB color ($3$-dim) & color normalization & $[0,255]\to[-1,1]$ \\
    CLIP encoder & ViT-L-16-HTxt-Recap-CLIP, frozen & caption filter & $1$-$50$ words, ${\geq}50\%$ letters, \\
    contrastive temperature $\tau_c$ & learned, init $0.07$ & & max $40\%$ repetition, max $3$ consecutive \\
    val. monitor & ScanNet200 val mIoU & & \\
    \bottomrule
    \end{tabular}
    }
\end{table}

\begin{table}[H]
    \caption{Open-Vocabulary Semantic Segmentation Model Settings.}
    \label{tab:mosaic3d_model_setting}
    \centering
    \vspace{1mm}
    \resizebox{\linewidth}{!}{%
    \begin{tabular}{ll@{\hspace{2em}}ll}\toprule
    Config & Value & Config & Value \\\midrule
    serialization pattern & Z + TZ + H + TH & grouping layers & [True, True, True, True] \\
    patch interaction & Shift + Shuffle Order & RAP & [spatial, spatial, serialized, serialized] \\
    intra-token encoder & [sp.conv, sp.conv, sp.conv, ser.attn., ser.attn.] & grouping edge mode & [grid radius, grid radius, ser. parent partition, ser. parent partition] \\
    encoder channels & [32, 64, 128, 256, 256] & cross-neighborhood & grid radius [3, 3, -, -]; serialized window [-, -, 32, 64] \\
    encoder depths & [2, 3, 4, 6, 2+1] & recompute cross-edges & [False, False, False, False] \\
    decoder channels & \textbf{[0,0,0]} / [128, 96, 96] & dynamic positions & False \\
    decoder depths & \textbf{[0,0,0]} / [2, 2, 2] & reserialize after move & False \\
    text embedding dim & 768 (HTxt-Recap ViT-L-16) & grouping temperature & $1.0$, fixed \\
    patch size & [-,-,-,1024,1024] & grouping qk dim ratio & $0.5$ \\
    encoder kernel size & [3,3,3,-,-] & grouping num heads & 1 \\
    bottleneck attention & non-overlapping SDPA, depth 1, heads 1 & grouping iterations & 3 \\
    bottleneck attn topk & 16 & grouping mixing & convex schedule $\alpha_l = l/L$ \\
    positional encoding & 3-RoPE-1D, freq. $100$ & token masses & \textbf{propagate} / independent / learned \\
    normalization & PDNorm (adaptive, affine, decoupled) & output head & affine projection + text similarity \\
    conditions (PDNorm) & 5 (ScanNet/ARKit/ScanNetPP/MP3D/S3D) & grouping drop path & $0.1$ \\
    context channels & 256 & grouping dtype & fp32 \\
    decoder path & PCE upcasting & grouping head gating & none \\
    down stride & [$\times$2, $\times$2, $\times$2, $\times$2] & cross positional encoding & 3-RoPE-1D, freq. $100$ \\
    mlp ratio & 4 & evaluation readout & fine logits (FU); coarse softmax + upcasting (PU) \\
    qkv bias & True & grouping topk & 16 \\
    RAP initialization & sparse conv., kernel $2$, stride $2$ & grouping pre-norm & True \\
    & & grouping post-norm & False \\
    & &  &  \\
    & & dense last topk & 16 \\
    & & dense last pos.\ enc. & 3-RoPE-1D, freq. $100$ \\
    & &  &  \\
    & & output projection & $768$, affine ($1{\times}1$ conv) \\
    \bottomrule
    \end{tabular}
    }
\end{table}

\subsection{Entropy Measures}
We describe the entropy measures computed and visualized in the next figures. Each token's soft assignment row $\mathbf{w}_i=\{\tilde{w}_{ij}\}$ defines a distribution over its $K_i$ parent supertokens.
We visualize the following entropy measures.
\emph{Shannon entropy} $H_i=-\sum_j \tilde{w}_{ij}\log\tilde{w}_{ij}$ captures overall uncertainty,
\emph{Rényi-2 entropy} (also called \emph{collision entropy}) $H_i^{(2)}=-\log\!\sum_j \tilde{w}_{ij}^2$ penalises the collision probability.
Finally, the \emph{kernelised Rényi-2} replaces the weight inner product with a Gaussian kernel over superpoint features: $H_i^{\mathrm{K}}=-\log Q_i$, where $Q_i=\sum_{a,b}w_a w_b\,\exp(-\|f_a-f_b\|^2/2\sigma^2)$ and $\sigma$ is the median, over tokens with at least three parents, of the distance between the weighted-mean feature and the third-highest-weight parent feature estimated efficiently for millions of tokens via Random Fourier Features~\cite{rahimi2007random}.
Unlike the purely distributional measures, where the entropy is high when a token is split across many supertokens, $H_i^{\mathrm{K}}$ accounts for the variation of the features of these supertokens thus entropy is low when a token is split across many supertokens that share similar features, and high only when the parent features are semantically diverse, making it sensitive to \emph{feature-space} boundaries than to assignment sharpness alone.

\newpage
\subsection{ScanNet Grouping and Entropy}
\begin{figure}[H]
    \centering
    \includegraphics[width=\textwidth]{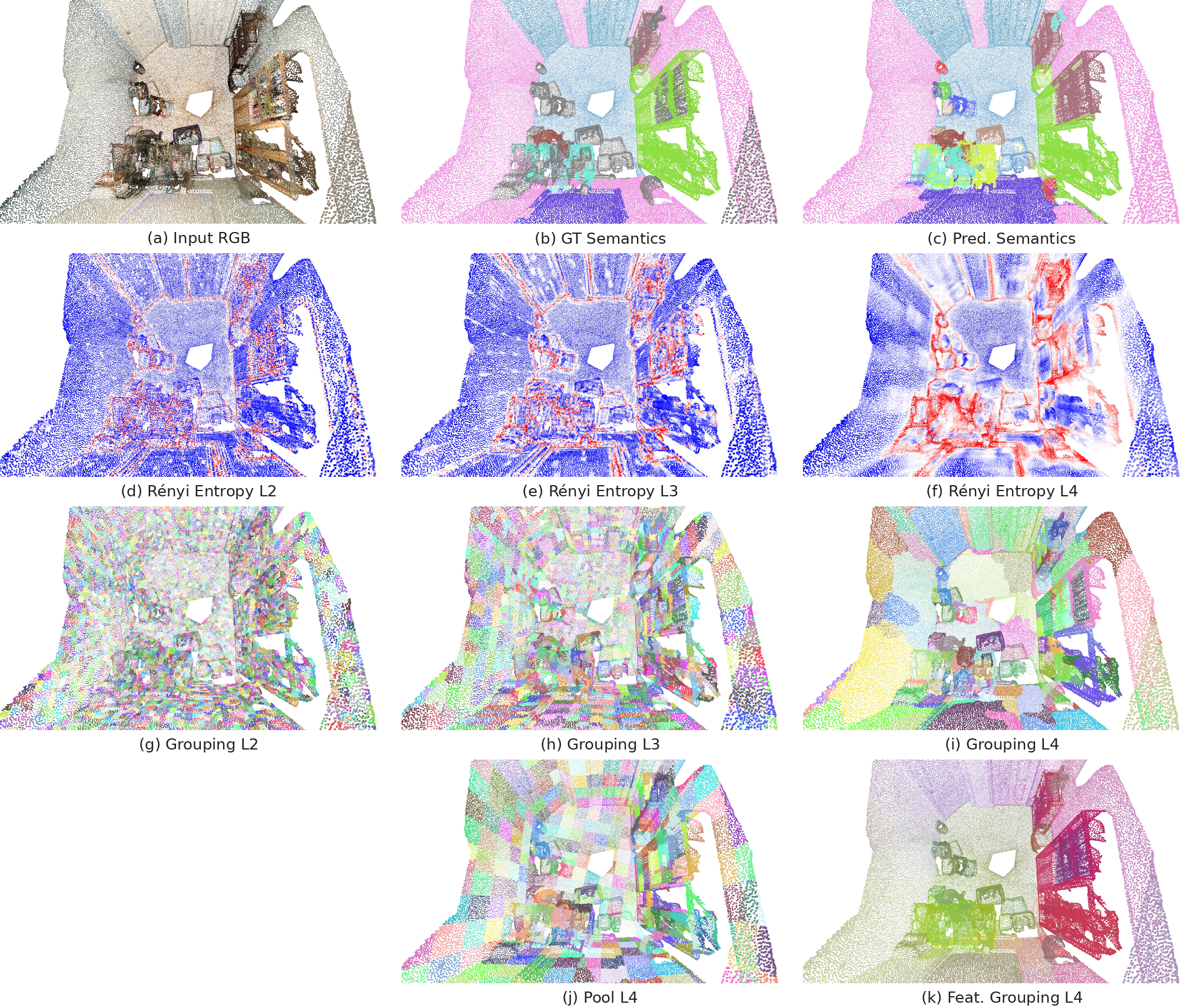}
    \caption{
        Qualitative visualization on a ScanNet scene (scene0241\_01).
        \textbf{Row 1:} (a)~input RGB point cloud; (b)~ground-truth semantic labels; (c)~predicted semantic labels.
        \textbf{Row 2:} (d to f)~Rényi entropy ($\alpha{=}2$) of the soft grouping assignments, kernelized with a Gaussian kernel
        $k(f_a, f_b) = \exp\!\left(-\|f_a - f_b\|^2 / 2\sigma^2\right)$, where $\sigma$ is set to the median,
        over all tokens with at least three parents, of the distance between the weighted-mean feature and the
        third-highest-weight parent feature.
        Red indicates high entropy (the point is softly split among supertokens with diverse features, i.e., near a
        region boundary); blue indicates low entropy (hard or near-hard assignment).
        Columns d, e, f correspond to grouping levels $\ell{=}2,3,4$ respectively.
        \textbf{Row 3:} (g to i)~argmax grouping coloring at levels $\ell{=}2,3,4$; each supertoken is assigned a
        random color and every token inherits the color of its highest-weight supertoken.
        \textbf{Row 4:} (j)~pooled features at level $\ell{=}4$ via non-context-dependent pooling
        (non-overlapping sparse convolution), shown for comparison with the learned soft grouping above.
        (k)~feature grouping at level $\ell{=}4$: identical to (i) but supertoken colors are derived
        from the first three PCA components of the supertoken features, so supertokens with similar
        semantic features receive similar colors.
    }
    \label{fig:renyi_qualitative}
\end{figure}

\newpage
\subsubsection{ScanNet++ Grouping and Entropy}
\begin{figure}[H]
    \centering
    \includegraphics[width=\textwidth]{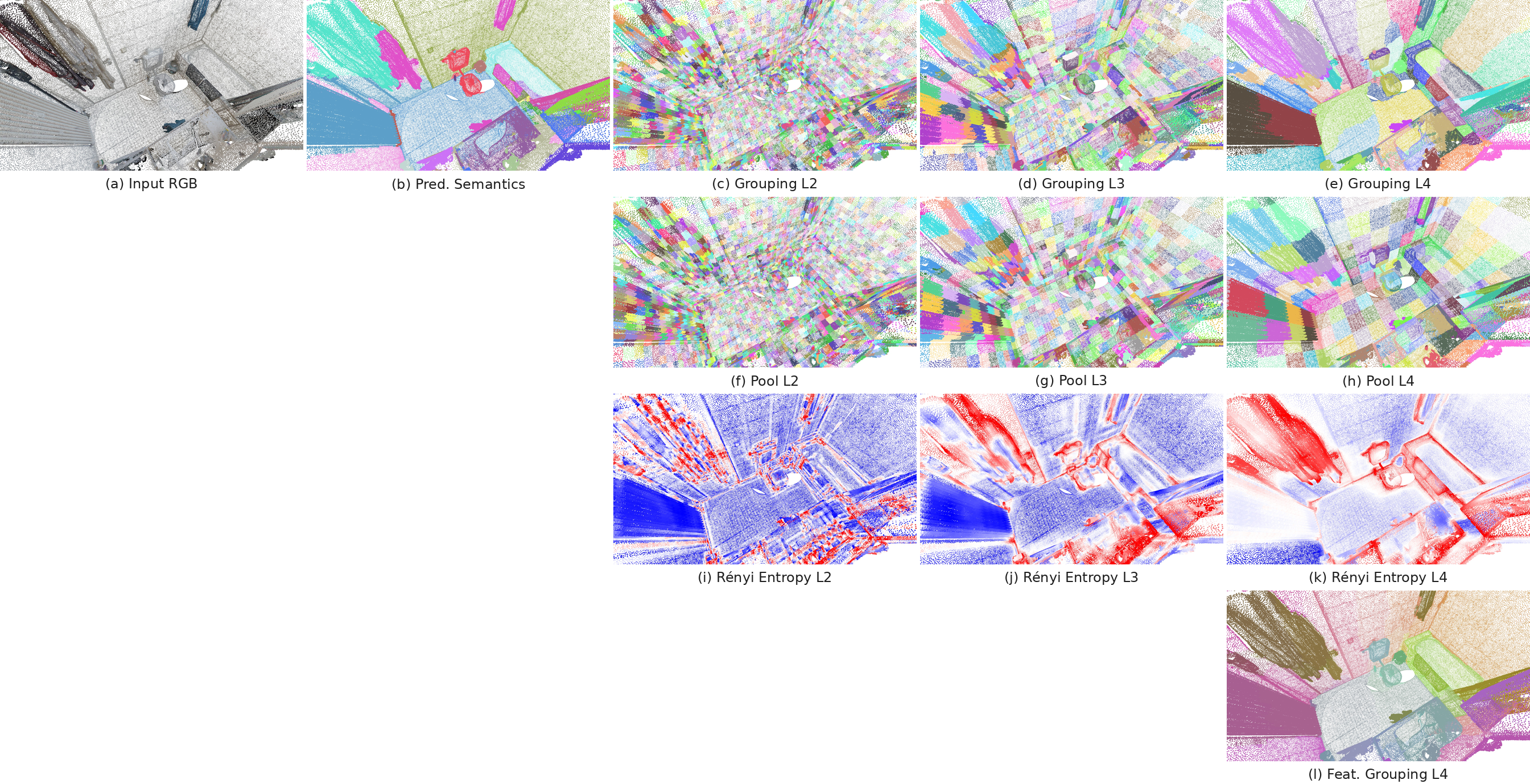}
    \caption{
        Qualitative visualization on a ScanNet++ scene (45b0dac5e3).
        \textbf{Row 1:} (a)~input RGB point cloud; (b)~predicted semantic labels;
        (c to e)~argmax grouping coloring at levels $\ell{=}2,3,4$, where each superpoint is assigned a random
        color and every point inherits the color of its highest-weight parent superpoint.
        \textbf{Row 2:} (f to h)~non-context-dependent pooling (non-overlapping sparse convolution) at levels
        $\ell{=}2,3,4$, shown for comparison with the learned soft grouping.
        \textbf{Row 3:} (i to k)~Rényi entropy ($\alpha{=}2$) of the soft grouping assignments, kernelized with a
        Gaussian kernel $k(f_a, f_b) = \exp\!\left(-\|f_a - f_b\|^2 / 2\sigma^2\right)$, where $\sigma$ is set
        to the median, over all voxels with at least three parents, of the distance between the weighted-mean
        feature and the third-highest-weight parent feature.
        Red indicates high entropy (point softly split among superpoints with diverse features, i.e., near a region
        boundary); blue indicates low entropy (hard or near-hard assignment).
        Columns i, j, k correspond to levels $\ell{=}2,3,4$ respectively.
        \textbf{Row 4:} (l)~feature grouping at level $\ell{=}4$: identical to (e) but superpoint colors are
        derived from the first three PCA components of the superpoint features, so superpoints with
        similar semantic features receive similar colors.
    }
    \label{fig:renyi_qualitative_scannetpp}
\end{figure}

\newpage
\subsubsection{Matterport3D Grouping and Entropy}
\begin{figure}[H]
    \centering
    \includegraphics[width=\textwidth]{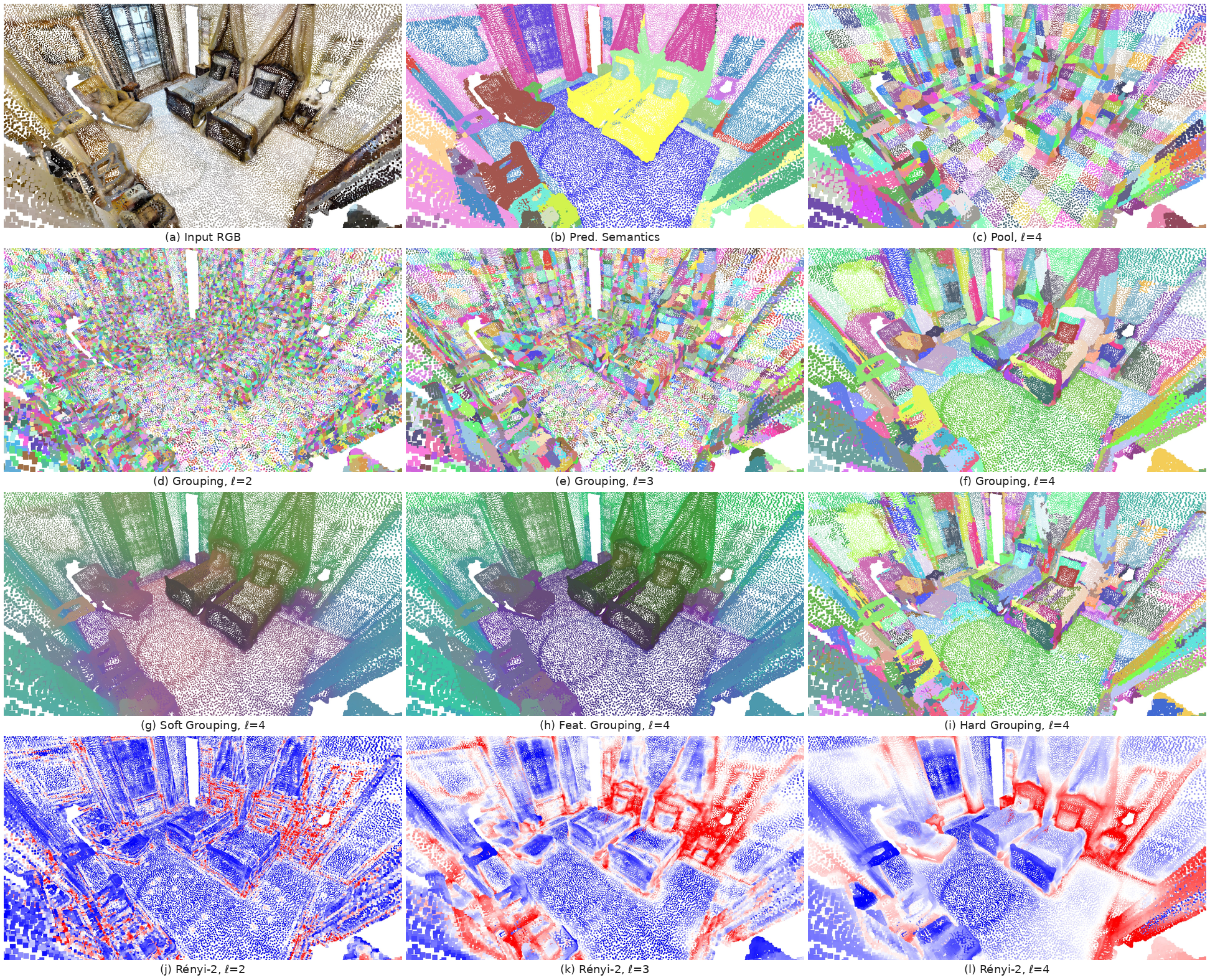}
    \caption{
        Qualitative visualization on a Matterport3D region (pa4otMbVnkk, region 4).
        \textbf{Row 1:} (a)~input RGB point cloud; (b)~predicted semantic labels;
        (c)~pooled features at level $\ell{=}4$ via non-context-dependent pooling
        (non-overlapping sparse convolution), shown for comparison with the learned soft grouping.
        \textbf{Row 2:} (d to f)~argmax grouping coloring at levels $\ell{=}2,3,4$; each superpoint is assigned a
        random color and every point inherits the color of its highest-weight parent superpoint.
        \textbf{Row 3:} (g)~soft grouping at level $\ell{=}4$: each point's color is a weighted blend of its
        parent superpoint colors, proportional to the soft assignment weights, revealing the degree of overlap
        at region boundaries.
        (h)~feature grouping at level $\ell{=}4$: superpoint colors are derived from the first three PCA
        components of the superpoint features, so superpoints with similar semantic features share similar colors.
        (i)~hard grouping at level $\ell{=}4$: each point is assigned exclusively to its highest-weight
        superpoint (argmax), with no soft overlap.
        \textbf{Row 4:} (j to l)~Rényi entropy ($\alpha{=}2$) of the soft grouping assignments, kernelized with a
        Gaussian kernel $k(f_a, f_b) = \exp\!\left(-\|f_a - f_b\|^2 / 2\sigma^2\right)$, where $\sigma$ is set
        to the median, over all voxels with at least three parents, of the distance between the weighted-mean
        feature and the third-highest-weight parent feature.
        Red indicates high entropy (point softly split among superpoints with diverse features, i.e., near a region
        boundary); blue indicates low entropy (hard or near-hard assignment).
    }
    \label{fig:renyi_qualitative_matterport}
\end{figure}

\newpage
\subsubsection{Cross-Dataset Grouping}
\begin{figure}[H]
    \centering
    \includegraphics[width=\textwidth]{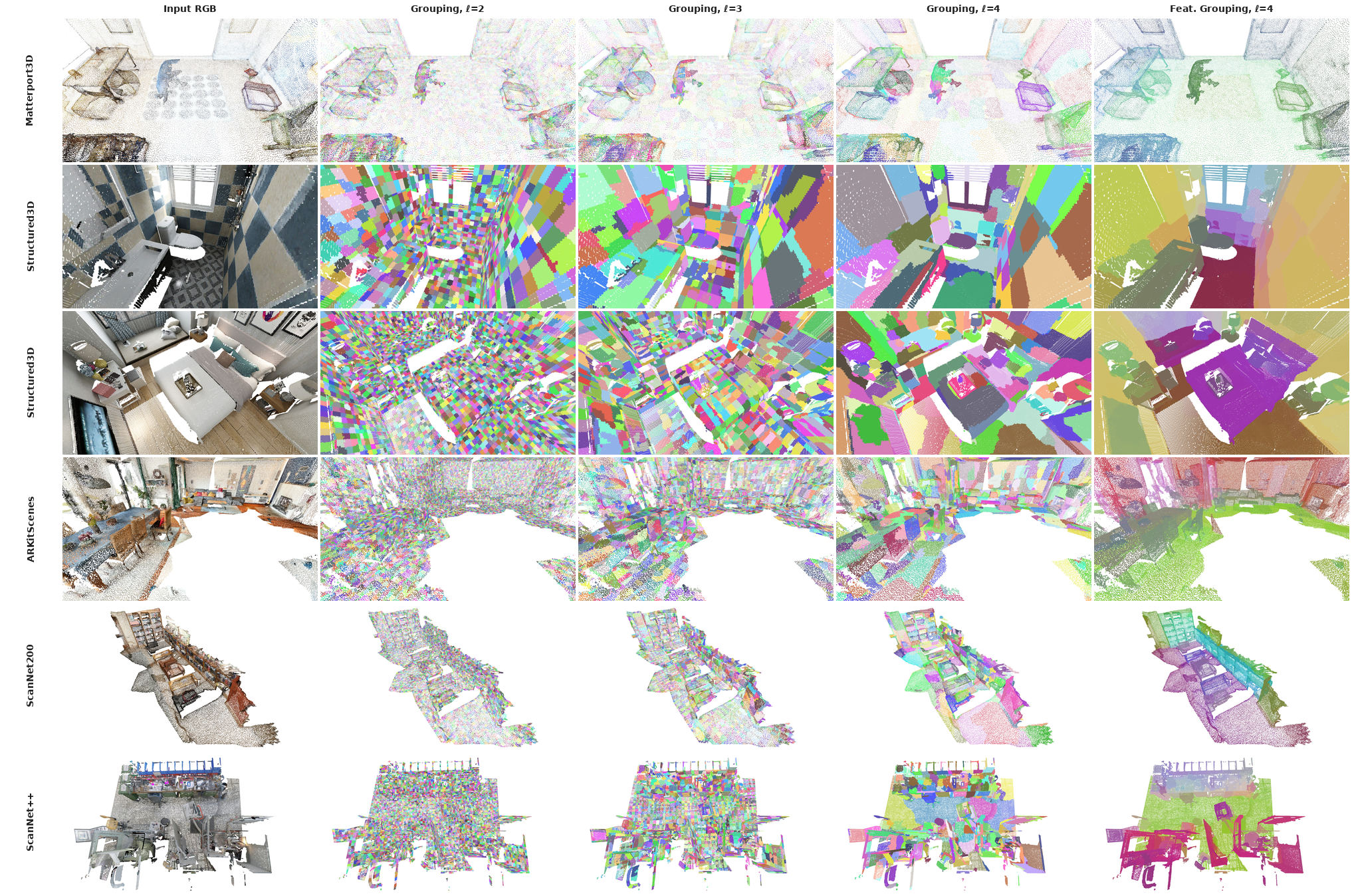}
    \caption{
        Qualitative grouping visualizations across six scenes from five datasets.
        Each row is one scene (dataset name on the left); each column is one visualization mode.
        \textbf{Column 1:} input RGB point cloud.
        \textbf{Columns 2 to 4:} argmax grouping coloring at levels $\ell{=}2,3,4$; each superpoint
        is assigned a random color and every point inherits the color of its highest-weight parent
        superpoint, revealing how the learned soft grouping induces a hierarchical partition of the scene across spatial scales.
        \textbf{Column 5:} feature grouping at level $\ell{=}4$; exactly like the grouping but with feature-based coloring.
        constructed from the first three PCA components of the superpoint features.
        Rows top to bottom: Matterport3D (indoor region), Structured3D (two synthetic rooms),
        ARKitScenes (mobile capture), ScanNet200 (indoor scan), ScanNet++ (indoor scan).
    }
    \label{fig:grouping_multidataset}
\end{figure}
\textbf{Learned Grouping Hierarchy.}
In Appendix Figures ~\ref{fig:renyi_qualitative}, \ref{fig:renyi_qualitative_scannetpp}, \ref{fig:renyi_qualitative_matterport}, \ref{fig:grouping_multidataset} we provide extensive qualitative results on the learned grouping hierarchy, showing additionally how the groupings are refined against initial pooling. We show that the groups remain spatially coherent despite being trained from automatically generated mask-text supervision which can be noisy, partial or overlapping. Nevertheless, the groups remain robust and edge preserving, suggesting that the learned supertokens act as useful semantic primitives rather than only compression units. Upcasted latent features are also shown. We observe that the groups can learn to oversegment semantic regions which we view as a feature of our hierarchy in this setting (since the model does not know a-priori the phrases, splitting e.g. the floor into "kitchen floor" or "bedroom floor" might be advantageous). On the other hand undersegmentation (leaking) is heavily prevented during training from our design since the simple built-in upcasting operation cannot recover from such leaking, resulting in higher training losses. As an additional diagnostic property we visualize in Figure~\ref{fig:phrase_grounding} inference-time results where the model is queried with more general phrases, opening up the potential to use the model on the more general problem of referring-expression comprehension.

\newpage
\subsubsection{Large Scene Processing}
\label{app:sec:large_scene_processing}
\begin{table}[H]
\centering
\caption{Crop-and-stitch (sequential region-by-region) vs.\ full-scene inference on Matterport3D-160 (test split, 18 buildings). \textbf{Bold} indicates the better result per scene and metric.}
\label{tab:large_scene_mp3d160}
\resizebox{\textwidth}{!}{%
\begin{tabular}{lrr rr rr}
\toprule
\multirow{2}{*}{Scene} & \multirow{2}{*}{\#Pts (M)} & \multirow{2}{*}{\#Reg.}
  & \multicolumn{2}{c}{mIoU (\%)} & \multicolumn{2}{c}{mAcc (\%)} \\
\cmidrule(lr){4-5}\cmidrule(lr){6-7}
& & & Crop \& Stitch & Full Scene & Crop \& Stitch & Full Scene \\
\midrule
2t7WUuJeko7 & 1.09 &  6 & 15.9              & \textbf{16.4} & 45.9              & \textbf{49.1} \\
5ZKStnWn8Zo & 4.34 & 28 & 16.8              & \textbf{17.0} & \textbf{46.5}     & 42.9          \\
ARNzJeq3xxb & 2.80 & 19 & 20.1              & \textbf{20.2} & \textbf{53.3}     & 51.9          \\
RPmz2sHmrrY & 1.38 &  8 & 11.1              & \textbf{12.3} & 39.0              & \textbf{39.8} \\
UwV83HsGsw3 & 3.85 & 30 & 11.9              & \textbf{13.0} & 47.9              & \textbf{48.9} \\
Vt2qJdWjCF2 & 3.26 & 25 & \textbf{9.1}      & 8.7           & 26.2              & \textbf{26.9} \\
WYY7iVyf5p8 & 2.85 & 25 & 16.3              & \textbf{21.7} & 50.0              & \textbf{57.2} \\
YFuZgdQ5vWj & 2.76 & 24 & 18.6              & \textbf{20.5} & \textbf{51.2}     & 50.8          \\
YVUC4YcDtcY & 1.59 & 10 & 8.3               & \textbf{10.0} & 35.0              & \textbf{37.9} \\
fzynW3qQPVF & 4.64 & 31 & 13.4              & \textbf{14.0} & \textbf{49.0}     & 48.1          \\
gYvKGZ5eRqb & 0.22 &  1 & 3.4               & 3.4           & 19.4              & 19.4          \\
gxdoqLR6rwA & 0.61 &  4 & 3.3               & \textbf{3.7}  & \textbf{21.6}     & 20.2          \\
jtcxE69GiFV & 5.61 & 38 & \textbf{15.0}     & 14.1          & \textbf{43.3}     & 42.9          \\
pa4otMbVnkk & 6.23 & 37 & 14.6              & \textbf{15.0} & \textbf{41.5}     & 40.4          \\
q9vSo1VnCiC & 3.53 & 22 & 14.6              & \textbf{15.6} & 45.6              & \textbf{47.5} \\
rqfALeAoiTq & 3.00 & 27 & 9.7               & \textbf{10.5} & 36.2              & \textbf{41.0} \\
wc2JMjhGNzB & 6.64 & 42 & 16.5              & \textbf{19.1} & 42.4              & \textbf{45.8} \\
yqstnuAEVhm & 4.10 & 29 & \textbf{17.4}     & 16.9          & \textbf{40.7}     & 38.4          \\
\midrule
\textit{All scenes (per-point)} & - & - & 15.1 & \textbf{15.5} & 29.2 & \textbf{29.5} \\
\bottomrule
\end{tabular}}
\end{table}

\newpage
\begin{table}[H]
\centering
\caption{Classes with the largest f-mIoU gain (top~15) and drop (bottom~5) when switching from crop-and-stitch to full-scene inference on Matterport3D-160 (test split). Per-class IoU and Acc are computed from the global confusion matrix (all 18 buildings pooled) \textbf{Bold}: better value per class and metric.}\label{tab:per_class_mp3d160}
\begin{tabular}{l rr r rr}
\toprule
\multirow{2}{*}{Class} & \multicolumn{2}{c}{f-mIoU (\%)} & \multirow{2}{*}{$\Delta$ IoU} & \multicolumn{2}{c}{f-mAcc (\%)} \\
\cmidrule(lr){2-3}\cmidrule(lr){5-6}
& Crop & Full & & Crop & Full \\
\midrule
ball                & 0.1  & \textbf{29.9}  & $+$29.8 & 0.2  & \textbf{49.9} \\
pool table          & 73.2 & \textbf{100.0} & $+$26.8 & 90.0 & \textbf{100.0} \\
printer             & 23.1 & \textbf{45.7}  & $+$22.6 & 42.4 & \textbf{66.8} \\
column              & 48.2 & \textbf{59.1}  & $+$10.9 & 75.7 & \textbf{76.7} \\
shelves             & 21.5 & \textbf{31.4}  & $+$9.9  & 31.7 & \textbf{49.2} \\
faucet              & 28.2 & \textbf{37.5}  & $+$9.3  & 42.8 & \textbf{52.1} \\
microwave           & 8.4  & \textbf{17.4}  & $+$9.0  & 33.5 & \textbf{57.8} \\
ottoman             & 0.0  & \textbf{8.6}   & $+$8.6  & 0.0  & \textbf{10.4} \\
blanket             & 0.6  & \textbf{7.4}   & $+$6.8  & 1.6  & \textbf{14.1} \\
desk                & 24.9 & \textbf{30.2}  & $+$5.3  & 39.8 & \textbf{47.0} \\
exercise equipment  & 4.9  & \textbf{9.8}   & $+$4.9  & 9.0  & \textbf{17.7} \\
television          & 40.0 & \textbf{44.9}  & $+$4.9  & \textbf{65.5} & 64.9 \\
water cooler        & 0.6  & \textbf{4.7}   & $+$4.1  & 2.0  & \textbf{17.6} \\
treadmill           & 0.0  & \textbf{4.1}   & $+$4.1  & 0.0  & \textbf{4.8} \\
washing machine     & 51.8 & \textbf{55.7}  & $+$3.9  & 59.4 & \textbf{61.0} \\
\hline\hline
piano               & \textbf{78.7} & 56.6 & $-$22.1 & \textbf{98.5} & 70.8 \\
rug                 & \textbf{27.2} & 12.6 & $-$14.6 & \textbf{57.3} & 22.8 \\
garbage bin         & \textbf{36.1} & 27.5 & $-$8.6  & \textbf{74.8} & 70.4 \\
blinds              & \textbf{12.4} & 4.0  & $-$8.4  & \textbf{69.8} & 18.3 \\
telephone           & \textbf{7.0}  & 0.0  & $-$7.0  & \textbf{7.6}  & 0.0 \\
\bottomrule
\end{tabular}
\end{table}

\newpage

\subsubsection{Phrase Grounding}
\label{app:sec:phrase_grounding}
\begin{figure}[H]
    \centering
    \begin{subfigure}[b]{\linewidth}
        \includegraphics[width=\linewidth]{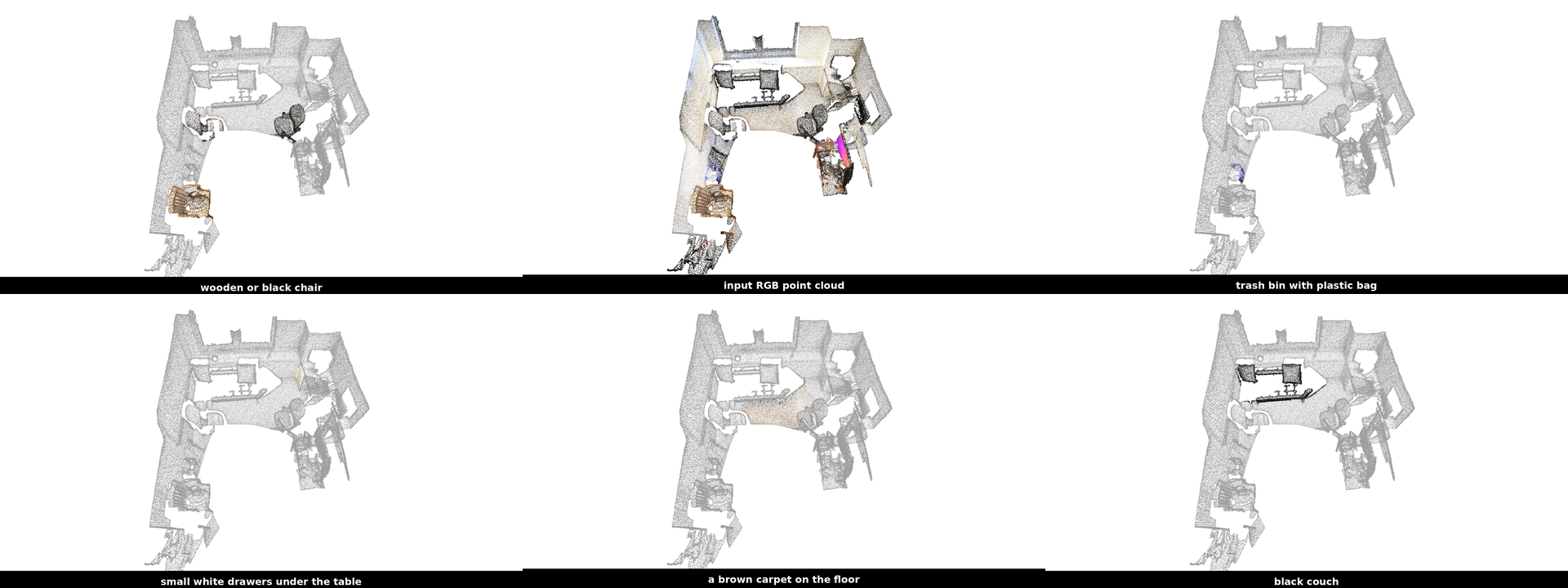}
    \end{subfigure}
    \vspace{2pt}
    \begin{subfigure}[b]{\linewidth}
        \includegraphics[width=\linewidth]{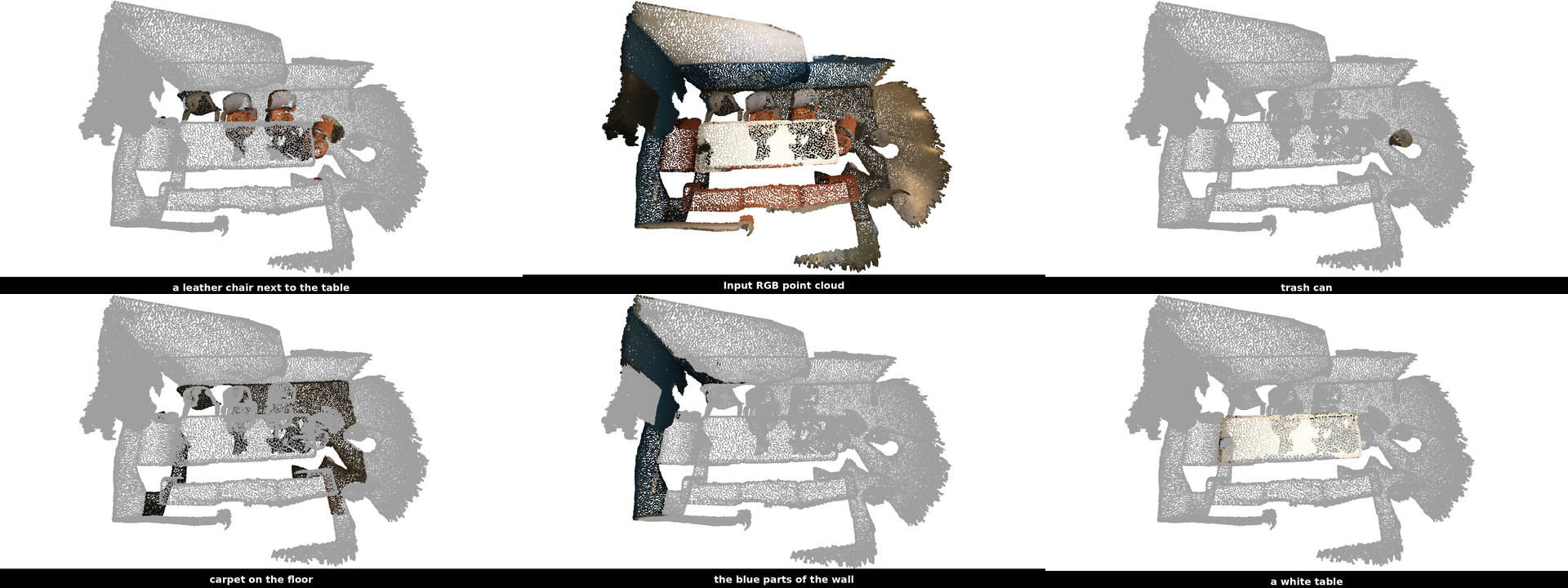}
    \end{subfigure}
    \caption{\textbf{Phrase grounding on ScanNet training scenes.} In the top-center, we show the input RGB point cloud, and the rest of the panels show phrase-grounded regions (top-$K$ points sorted by cosine similarity, with $K$ equal to the ground-truth region size). Matched points retain their original color; unmatched points are shown in gray.}
    \label{fig:phrase_grounding}
\end{figure}

\textbf{Phrase grounding behavior.}
We additionally visualize phrase grounding as a diagnostic property of the learned representation. This setting is different from open-vocabulary semantic segmentation. In semantic segmentation, the candidate vocabulary defines a mutually exclusive label set, whereas a free-form phrase such as ``the chair next to the desk'' denotes an arbitrary region and requires an absolute decision about which points belong to the phrase. Our model is not trained with this binary referring-expression objective, and we do not claim to solve the full calibration problem. Instead, Figure~\ref{fig:phrase_grounding} shows that the learned point-text logits provide a meaningful ranking of points for free-form phrases. For visualization, we select the top-$K$ points by cosine similarity, where $K$ is set to the ground-truth region size. This experiment should be interpreted as evidence that PCE retains phrase-selective localization cues, rather than as a complete referring-expression comprehension method. We leave more extensive evaluation for future work.

Figure~\ref{fig:phrase_grounding} provides the phrase-grounding qualitative diagnostic discussed in Section~\ref{subsec:ovss}.

\section{Prediction Heads at Different Hierarchy Levels}
\label{app:sec:prediction_heads}

The assignment operators act on token indices and can transport features, logits, probabilities, or other vector-valued signals without new free parameters. The output head need not be restricted to the finest or coarsest level. Write $\mathbf U_{a:b}=\mathbf A_a\cdots\mathbf A_b$, with empty products equal to the identity. For a pointwise head $h$, possibly nonlinear, prediction at level $j\in\{0,\ldots,K\}$ follows
\[
\mathbf F_j^{\mathrm{up}}=\mathbf U_{j+1:K}\mathbf F_K,
\qquad \mathbf Y_j=h(\mathbf F_j^{\mathrm{up}}),
\qquad \widehat{\mathbf Y}_0^{(j)}=\mathbf U_{1:j}\mathbf Y_j.
\]
Thus features are first transported to the selected level, processed by the head, and the resulting signal is transported to the input points. When $h$ returns logits for $C$ candidate classes, use $\mathbf Y_j=\mathbf P_j=\mathrm{softmax}_C(h(\mathbf F_j^{\mathrm{up}}))$, giving
\[
\mathbf P_0^{(j)}=\mathbf U_{1:j}\,
\mathrm{softmax}_C\!\left(h\!\left(\mathbf U_{j+1:K}\mathbf F_K\right)\right).
\]
The endpoint $j=K$ is PCE-PU: $\mathbf Y_K=\mathbf P_K$ is upcast through the full hierarchy. The endpoint $j=0$ is PCE-FU: the transported latent signal is $\mathbf Y_K=\mathbf F_K$, and the prediction head and softmax act on the resulting fine-level features.

\textbf{Affine and nonlinear components.} Suppose the head begins with a shared affine map $a(\mathbf F)=\mathbf F W+\mathbf1b^\top$, followed by a possibly nonlinear map $\rho$, so $h=\rho\circ a$. For $\mathbf U=\mathbf U_{j+1:K}$, row-stochasticity gives $\mathbf U\mathbf1=\mathbf1$, and therefore
\[
a(\mathbf U\mathbf F_K)=\mathbf U a(\mathbf F_K),
\qquad
\rho\!\left(a(\mathbf U\mathbf F_K)\right)
=\rho\!\left(\mathbf U a(\mathbf F_K)\right).
\]
The affine component can consequently be evaluated on fewer, coarser tokens, potentially reducing computation; the nonlinear suffix remains at the selected level. In particular, feature normalization and softmax cannot generally be moved across upcasting. This identity uses the same scalar assignment operator for every feature channel, as in our single-head experiments; distinct assignment operators on different channel groups need not commute with a channel-mixing projection.

\textbf{Intermediate-level objectives and readouts.} To retain Sonata's intermediate supervision resolution~\cite{wu2025sonata}, our setting with $K=4$ and two upcasting steps feeds $\mathbf F_2^{\mathrm{up}}=\mathbf U_{3:4}\mathbf F_4$ into a nonlinear SSL head comprising an MLP, feature normalization, and a learned prototype projection. Coordinate-based matching at level~2 identifies the student--teacher pairs whose prototype distributions are compared, using a student softmax and Sinkhorn--Knopp teacher targets. These prototypes are not semantic classes. The training objective stops at level~2, without further upcasting of the head outputs.

More generally, an intermediate categorical readout can continue to the input points through
\[
\mathbf P_0^{(2)}=\mathbf U_{1:2}\,
\mathrm{softmax}_C\!\left(h\!\left(\mathbf U_{3:K}\mathbf F_K\right)\right).
\]
This intermediate-level counterpart of probability upcasting realizes feature upcasting to level~2, output prediction there, and probability upcasting through the remaining levels. 

\section{Multistability and Grouping Heads}
\label{app:sec:multistability_heads}

Multistability in Gestalt perception describes competing coherent organizations of the same stimulus: a dot lattice, for example, can be grouped into horizontal rows or vertical columns~\cite{kubovy1995grouping}. PCE learns task-aligned soft groupings, but its probabilistic interpretation specifies token--supertoken conditionals, not a coupling of assignments across tokens. It therefore does not determine a joint distribution over coherent discrete grouping modes.

The semantic interpretation in Sec.~\ref{sec:pce_guarantees} further clarifies the role of grouping. Under the conditional-mean-sufficiency special case with deterministic labels, a supertoken can receive positive membership only from tokens of the same semantic class: there is no cross-class leakage. A fine token may still distribute its membership among several supertokens of that class, and this condition does not select a unique class-coherent grouping. Even with deterministic semantic labels, the grouping itself is unknown: our soft clustering provides a differentiable relaxation of the hard combinatorial problem of discrete token-to-supertoken assignment.

Multiple grouping heads provide an internal mechanism for representing alternative soft organizations of the same input, through distinct assignment matrices $\{\mathbf A_k^{(h)}\}_{h=1}^{H}$ and their corresponding upcasting paths. We leave the analysis of whether these heads develop distinct, coherent grouping modes, their discretization, and head-specific supervision to future work. Additional heads increase assignment memory. We provide a preliminary ablation of the number of heads below.

\textbf{Preliminary multi-head ablation.} Table~\ref{tab:multihead_ablation} reports supervised PCE-FU with single-dataset training, no PPT, and no test-time augmentation; the other experiments use $H=1$. We keep the total feature width fixed: channels are split into $H$ slices, each head computes assignments and aggregates its corresponding slice, and the results are concatenated and projected before the next encoder block. The FU path upcasts each latent slice through its head's assignments, concatenates the fine-level slices, and then applies the pointwise prediction head. Three heads improve mIoU over one head by $0.6$, $0.4$, and $0.5$ percentage points on nuScenes, Waymo, and SemanticKITTI, respectively; a fourth head gives no further improvement.

\begin{table}[H]
    \centering
    \caption{\textbf{Number of grouping heads.} Supervised PCE-FU with fixed total feature width, single-dataset training (no PPT), and no test-time augmentation. All metrics are percentages.}
    \label{tab:multihead_ablation}
    \small
    \resizebox{\linewidth}{!}{%
    \begin{tabular}{lrrrrrrrrr}
    \toprule
    & \multicolumn{3}{c}{nuScenes Val} & \multicolumn{3}{c}{Waymo Val} & \multicolumn{3}{c}{SemanticKITTI Val} \\
    \cmidrule(lr){2-4}\cmidrule(lr){5-7}\cmidrule(lr){8-10}
    Variant & mIoU & mAcc & allAcc & mIoU & mAcc & allAcc & mIoU & mAcc & allAcc \\
    \midrule
    PCE-FU, $H=1$ & 78.7 & 87.4 & 94.2 & 70.0 & 80.0 & 94.0 & 68.0 & 74.3 & 91.8 \\
    PCE-FU, $H=2$ & 79.0 & 87.2 & 94.8 & 70.2 & 80.0 & 94.1 & 68.4 & 74.5 & 91.8 \\
    PCE-FU, $H=3$ & 79.3 & 87.2 & 94.8 & 70.4 & 80.0 & 94.2 & 68.5 & 74.5 & 91.9 \\
    PCE-FU, $H=4$ & 79.3 & 87.2 & 94.7 & 70.2 & 80.0 & 94.1 & 68.5 & 74.5 & 91.9 \\
    \bottomrule
    \end{tabular}}
\end{table}

\clearpage
\section{Probabilistic Structure of RAP}

\subsection{No-Isolated-Supertokens Assumption}

\textbf{Assumption (No isolated supertokens).} Throughout the following theoretical analysis, we assume that at every level $k\in\{1,\ldots,K\}$ and for every supertoken $s\in\{1,\ldots,N_k\}$, the incoming assignment mass is strictly positive:
\[
\sum_{t=1}^{N_{k-1}}\mathbf{m}_{k-1}(t)\mathbf{A}_k[t,s]>0.
\]

\textbf{Note (Mass propagation).} Under our propagation rule $\mathbf{m}_k=\mathbf{A}_k^\top\mathbf{m}_{k-1}$, this assumption is equivalent to $\mathbf{m}_k(s)>0$ for every level $k\in\{1,\ldots,K\}$ and every supertoken $s\in\{1,\ldots,N_k\}$. The positive incoming mass ensures that the denominator of each mass-weighted reverse operator $\mathbf{A}_{\downarrow,k}$ is nonzero.

The assumption requires each retained supertoken to receive positive assignment mass from at least one token with positive prior mass. We initialize $\mathbf{m}_0(t)=1/N_0$. The condition holds across the hierarchy when the candidate topology retains an initial-child edge for each supertoken and that edge is not removed by pruning; otherwise, it must be checked separately. The spatial and serialized constructions are defined in \hyperref[par:cross_topology]{Section~\ref*{sec:rap}, \textit{Cross Topology in Unstructured 3D}}; Appendix~\ref{app:sec:cross_neighborhoods} discusses their construction and coverage conditions.

\subsection{Row-Stochasticity of the Mass-Weighted Downsampling Operator}
\begin{lemma}[Row-Stochasticity of the Mass-Weighted Downsampling Operator]
\label{app:lemma:row_stochastic}
Let $\mathbf{A}_k \in \mathbb{R}^{N_{k-1} \times N_k}$ be a row-stochastic assignment
matrix and let $\mathbf{m} \in \mathbb{R}^{N_{k-1}}$ be a valid probability vector,
i.e. $\mathbf{m}(t) > 0$ for all $t$ and $\sum_t \mathbf{m}(t) = 1$. Define the
mass-weighted downsampling operator $\mathbf{A}_{\downarrow} \in
\mathbb{R}^{N_k \times N_{k-1}}$ entrywise as (Line 2):
$\mathbf{A}_{\downarrow}[s,t] =\mathbf{m}(t)\,\mathbf{A}_k[t,s] / \displaystyle\sum_{t'=1}^{N_{k-1}}\mathbf{m}(t')\,\mathbf{A}_k[t',s].$
Then $\mathbf{A}_{\downarrow}$ is row-stochastic, i.e. $\mathbf{A}_{\downarrow}[s,t] \geq 0$
for all $s,t$ and $\sum_t \mathbf{A}_{\downarrow}[s,t] = 1$ for all $s$.
\end{lemma}

\begin{proof}
Non-negativity follows immediately since $\mathbf{m}(t) > 0$, $\mathbf{A}_k[t,s] \geq 0$,
and $Z(s) := \sum_{t'}\mathbf{m}(t')\,\mathbf{A}_k[t',s] > 0$ for all $s$. For the
row sums, fixing any $s \in \{1,\ldots,N_k\}$:
$$\sum_{t=1}^{N_{k-1}} \mathbf{A}_{\downarrow}[s,t]
= \sum_{t=1}^{N_{k-1}} \frac{\mathbf{m}(t)\,\mathbf{A}_k[t,s]}{Z(s)}
= \frac{1}{Z(s)}\sum_{t=1}^{N_{k-1}}\mathbf{m}(t)\,\mathbf{A}_k[t,s]
= \frac{Z(s)}{Z(s)} = 1$$
\end{proof}

\subsection{Single-Stage Time Reversibility}

\begin{lemma}[Single Stage Time-Reversible Markov Chain]
\label{app:lemma:markov}
For stage $k \in \{1, \ldots, K\}$, let $\mathbf{A}_k \in \mathbb{R}^{N_{k-1} \times N_k}$
be an assignment matrix whose
rows are softmax distributions so that $\mathbf{A}_k[t,s] = P(S=s \mid T=t)$, and let
$\mathbf{m}_{k-1} \in \mathbb{R}^{N_{k-1}}$ be a strictly positive probability vector
over the fine tokens. Define the mass-weighted downsampling operator
$\mathbf{A}_{\downarrow,k} \in \mathbb{R}^{N_k \times N_{k-1}}$ entrywise as (Line 2 in Alg. \ref{app:alg:spatial_supertoken_formation}):
$$\mathbf{A}_{\downarrow,k}[s,t] = \frac{\mathbf{m}_{k-1}(t)\,\mathbf{A}_k[t,s]}
{\displaystyle\sum_{t'=1}^{N_{k-1}}\mathbf{m}_{k-1}(t')\,\mathbf{A}_k[t',s]}.$$
Then the bipartite transition matrix
\[
\mathbf{P}_k
=
\begin{pmatrix}
\mathbf{0} & \mathbf{A}_k \\
\mathbf{A}_{\downarrow,k} & \mathbf{0}
\end{pmatrix}
\]
defines a time-reversible Markov chain on the bipartite graph between fine tokens
$t \in \{1,\ldots,N_{k-1}\}$ and supertokens $s \in \{1,\ldots,N_k\}$, with stationary
distribution specified in the proof.
\end{lemma}

\begin{proof}
Let $\mathcal{T}$ and $\mathcal{S}$ be the disjoint fine-token and supertoken state sets at stage $k$, and write $\Omega_k=\mathcal{T}\sqcup\mathcal{S}$.
Define the joint distribution over fine token $t$ and supertoken $s$:
$$P_k(T=t,\, S=s) = \mathbf{m}_{k-1}(t)\,\mathbf{A}_k[t,s]$$
This is a valid joint distribution (also well-defined from the assumption) since $\mathbf{m}_{k-1}(t) \geq 0$,
$\mathbf{A}_k[t,s] \geq 0$, and:
$$\sum_{t,s} \mathbf{m}_{k-1}(t)\,\mathbf{A}_k[t,s] = \sum_t \mathbf{m}_{k-1}(t)
\sum_s \mathbf{A}_k[t,s] = \sum_t \mathbf{m}_{k-1}(t) = 1$$
The marginals follow immediately:
$$\pi_k(t) = P_k(T=t) = \mathbf{m}_{k-1}(t), \qquad
\mu_k(s) = P_k(S=s) = \sum_{t'}\mathbf{m}_{k-1}(t')\,\mathbf{A}_k[t',s]$$
and the conditional distributions recover the two matrices exactly:
$$P_k(S=s \mid T=t) = \mathbf{A}_k[t,s], \qquad
P_k(T=t \mid S=s) = \mathbf{A}_{\downarrow,k}[s,t]$$
The corresponding bipartite chain alternates between fine tokens and supertokens with transition matrix
\[
\mathbf{P}_k
=
\begin{pmatrix}
\mathbf{0} & \mathbf{A}_k \\
\mathbf{A}_{\downarrow,k} & \mathbf{0}
\end{pmatrix}.
\]
This matrix is row-stochastic because $\mathbf{A}_k$ and $\mathbf{A}_{\downarrow,k}$ are row-stochastic. Define
$\boldsymbol{\rho}_k(t)=\frac{1}{2}\mathbf{m}_{k-1}(t)$ on the fine states and
$\boldsymbol{\rho}_k(s)=\frac{1}{2}\mu_k(s)$ on the supertoken states. Since
$\sum_t \mathbf{m}_{k-1}(t)=\sum_s\mu_k(s)=1$, $\boldsymbol{\rho}_k$ is a valid probability distribution.

The full detailed balance constraint for the bipartite chain is
\[
\boldsymbol{\rho}_k(i)\,\mathbf{P}_k[i,j]
=
\boldsymbol{\rho}_k(j)\,\mathbf{P}_k[j,i],
\qquad \forall\,(i,j)\in\Omega_k\times\Omega_k.
\]
The within-level constraints, with $(i,j)\in\mathcal{T}\times\mathcal{T}$ or $(i,j)\in\mathcal{S}\times\mathcal{S}$, are trivial because the diagonal blocks of $\mathbf{P}_k$ are zero.
For cross-level transitions $(t,s)\in\mathcal{T}\times\mathcal{S}$, the full constraint becomes
\[
\frac{1}{2}\mathbf{m}_{k-1}(t)\,\mathbf{A}_k[t,s]
=
\frac{1}{2}\mu_k(s)\,\mathbf{A}_{\downarrow,k}[s,t],
\]
which is equivalent to the reduced constraint
\[
\mathbf{m}_{k-1}(t)\,\mathbf{A}_k[t,s]
=
\mu_k(s)\,\mathbf{A}_{\downarrow,k}[s,t].
\]
Substituting the definition of $\mathbf{A}_{\downarrow,k}$ directly:
\begin{align*}
\mu_k(s)\,\mathbf{A}_{\downarrow,k}[s,t]
&= \sum_{t'}\mathbf{m}_{k-1}(t')\,\mathbf{A}_k[t',s]
\cdot \frac{\mathbf{m}_{k-1}(t)\,\mathbf{A}_k[t,s]}
{\sum_{t''}\mathbf{m}_{k-1}(t'')\,\mathbf{A}_k[t'',s]}\\
&= \mathbf{m}_{k-1}(t)\,\mathbf{A}_k[t,s] \qquad     
\end{align*}
Thus detailed balance holds, so the chain is time-reversible. In particular,
$\boldsymbol{\rho}_k=(\frac{1}{2}\pi_k,\frac{1}{2}\mu_k)$ is stationary. This can also be checked directly:
\[
\sum_t \boldsymbol{\rho}_k(t)\,\mathbf{A}_k[t,s]
=
\frac{1}{2}\sum_t \mathbf{m}_{k-1}(t)\mathbf{A}_k[t,s]
=
\frac{1}{2}\mu_k(s)
=
\boldsymbol{\rho}_k(s),
\]
and
\[
\sum_s \boldsymbol{\rho}_k(s)\,\mathbf{A}_{\downarrow,k}[s,t]
=
\frac{1}{2}\sum_s \mu_k(s)
\frac{\mathbf{m}_{k-1}(t)\mathbf{A}_k[t,s]}{\mu_k(s)}
=
\frac{1}{2}\mathbf{m}_{k-1}(t)\sum_s\mathbf{A}_k[t,s]
=
\boldsymbol{\rho}_k(t).
\]
\end{proof}

\textbf{Note:} For one bipartite layer, the input prior $\mathbf{m}_{k-1}$ and assignment $\mathbf{A}_k$ determine the Bayes reverse $\mathbf{A}_{\downarrow,k}$; no separate coarse prior is required. When composing several such operators, we impose the additional consistency constraint $\mathbf{m}_k=\mu_k$: the induced marginal from this proof is used as the next stage's input prior. As proved in Lemma~\ref{app:lemma:full_chain}, this ensures that the product of the reverse kernels, taken in reverse stage order, is the Bayes reverse of the product of the forward kernels.

\subsection{Mass Propagation and Full Hierarchical Reversibility}

\textbf{Time-reversibility under mass transport} Next, we show the important result that under a specific selection of the token prior $\mathbf{m}_{k}$ at level $k+1$ 
the time-reversibility extends to the whole chain. 
This prior is the sequential pushforward under the assigment matrix of the previous level $\mathbf{m}_{k} = \mathbf{A}_{k}^\top \mathbf{m}_{k-1}$ (used to construct $\mathbf{A}_{\downarrow,k+1}$ at the current level).
\begin{lemma}[Time-Reversibility of the Full Hierarchical Chain]
\label{app:lemma:full_chain}
For $k = 1, \ldots, K$, let $\mathbf{A}_k \in \mathbb{R}^{N_{k-1} \times N_k}$ be an
assignment matrix whose rows
are softmax distributions. Let $\mathbf{m}_0 \in \mathbb{R}^{N_0}$ be a strictly positive
probability vector over the original fine tokens, and define the sequence of token masses
by the pushforward recursion:
$$\mathbf{m}_k(s) = \sum_{t} \mathbf{m}_{k-1}(t)\,\mathbf{A}_k[t,s]
\qquad k = 1, \ldots, K$$
For each stage $k$, define the mass-weighted downsampling operator
$\mathbf{A}_{\downarrow,k} \in \mathbb{R}^{N_k \times N_{k-1}}$ entrywise as:
$$\mathbf{A}_{\downarrow,k}[s,t] = \frac{\mathbf{m}_{k-1}(t)\,\mathbf{A}_k[t,s]}
{\displaystyle\sum_{t'}\mathbf{m}_{k-1}(t')\,\mathbf{A}_k[t',s]}$$
and define the global downsampling and upsampling operators:
$$\mathbf{D}_{1:K} = \mathbf{A}_{\downarrow,K} \cdots \mathbf{A}_{\downarrow,1},
\qquad \mathbf{U}_{1:K} = \mathbf{A}_1 \mathbf{A}_2 \cdots \mathbf{A}_K$$
Then the pair $(\mathbf{U}_{1:K}, \mathbf{D}_{1:K})$ defines a time-reversible Markov
chain on the bipartite graph between the original fine tokens $t \in \{1,\ldots,N_0\}$
and the latent supertokens $s \in \{1,\ldots,N_K\}$, with joint distribution:
$$P(T=t,\, S=s) = \mathbf{m}_0(t)\,\mathbf{A}_{1:K}[t,s]$$
where $\mathbf{A}_{1:K} = \mathbf{A}_1\mathbf{A}_2\cdots\mathbf{A}_K$, satisfying
the detailed balance condition:
$$\mathbf{m}_0(t)\,\mathbf{A}_{1:K}[t,s] = \mathbf{m}_K(s)\,\mathbf{D}_{1:K}[s,t]
\qquad \forall\, t, s$$
\end{lemma}

\begin{proof}
Consider the composed bipartite transition matrix between the original fine tokens and
the final supertokens:
\[
\mathbf{P}_{1:K}
=
\begin{pmatrix}
\mathbf{0} & \mathbf{U}_{1:K} \\
\mathbf{D}_{1:K} & \mathbf{0}
\end{pmatrix}.
\]
This matrix is row-stochastic because $\mathbf{U}_{1:K}$ and $\mathbf{D}_{1:K}$ are
products of row-stochastic matrices. Define
$\boldsymbol{\rho}_{1:K}=(\frac{1}{2}\mathbf{m}_0,\frac{1}{2}\mathbf{m}_K)$ on the
two sides of the bipartite chain. The full detailed balance constraint is
\[
\boldsymbol{\rho}_{1:K}(i)\,\mathbf{P}_{1:K}[i,j]
=
\boldsymbol{\rho}_{1:K}(j)\,\mathbf{P}_{1:K}[j,i],
\qquad \forall\,i,j.
\]
The within-level constraints are trivial because the diagonal blocks of $\mathbf{P}_{1:K}$
are zero. The nontrivial cross-level constraints are therefore
\[
\frac{1}{2}\mathbf{m}_0(t)\,\mathbf{U}_{1:K}[t,s]
=
\frac{1}{2}\mathbf{m}_K(s)\,\mathbf{D}_{1:K}[s,t],
\qquad \forall\,t,s,
\]
or equivalently,
\[
\mathbf{m}_0(t)\,\mathbf{A}_{1:K}[t,s]
=
\mathbf{m}_K(s)\,\mathbf{D}_{1:K}[s,t],
\qquad \forall\,t,s.
\]
We prove this reduced constraint by induction on the number of stages $K$.

\textbf{Base case $K=1$.} This reduces exactly to Lemma~\ref{app:lemma:markov}, which
establishes detailed balance for the single-stage pair $(\mathbf{A}_1,
\mathbf{A}_{\downarrow,1})$ under the joint distribution
$P_1(T=t, S=s) = \mathbf{m}_0(t)\,\mathbf{A}_1[t,s]$.

\textbf{Inductive step.} Assume the result holds for $K-1$ stages, so that:
$$\mathbf{m}_0(t)\,\mathbf{A}_{1:K-1}[t,m] =
\mathbf{m}_{K-1}(m)\,\mathbf{D}_{1:K-1}[m,t] \qquad \forall\, t, m$$
We wish to establish detailed balance for the full $K$-stage chain. Fix any $t$ and $s$.
Expanding $\mathbf{A}_{1:K}[t,s] = \sum_m \mathbf{A}_{1:K-1}[t,m]\,\mathbf{A}_K[m,s]$:
$$\mathbf{m}_0(t)\,\mathbf{A}_{1:K}[t,s]
= \sum_m \mathbf{m}_0(t)\,\mathbf{A}_{1:K-1}[t,m]\,\mathbf{A}_K[m,s]$$
Applying the inductive hypothesis:
$$= \sum_m \mathbf{m}_{K-1}(m)\,\mathbf{D}_{1:K-1}[m,t]\,\mathbf{A}_K[m,s]$$
Applying Lemma~\ref{app:lemma:markov} at stage $K$, the single-stage detailed balance gives
$\mathbf{m}_{K-1}(m)\,\mathbf{A}_K[m,s] = \mathbf{m}_K(s)\,\mathbf{A}_{\downarrow,K}[s,m]$,
so:
$$= \sum_m \mathbf{m}_K(s)\,\mathbf{A}_{\downarrow,K}[s,m]\,\mathbf{D}_{1:K-1}[m,t]
= \mathbf{m}_K(s)\,\mathbf{D}_{1:K}[s,t]$$
where the last equality uses
$\mathbf{D}_{1:K} = \mathbf{A}_{\downarrow,K}\,\mathbf{D}_{1:K-1}$.

\end{proof}

\subsection{Multipartite Chain}

We can actually show the stronger result that time-reversibility under the pushforward constraint on the priors hold for a multipartite chain with proper transitions (the marginalization of which yields the result we showed on the composed operators on all levels).
\begin{lemma}[Time-Reversibility of the Full Multipartite Chain]
\label{app:lemma:multipartite}
For $k = 1, \ldots, K$, let $\mathbf{A}_k \in \mathbb{R}^{N_{k-1} \times N_k}$ be an
assignment matrix whose rows
are softmax distributions, and let $\mathbf{m}_0 \in \mathbb{R}^{N_0}$ be a strictly
positive probability vector. Define the pushforward mass sequence:
$$\mathbf{m}_k(s) = \sum_{t}\mathbf{m}_{k-1}(t)\,\mathbf{A}_k[t,s]
\qquad k = 1,\ldots,K$$
and the mass-weighted downsampling operators $\mathbf{A}_{\downarrow,k}$ as in
Lemma~\ref{app:lemma:markov}. Let $\lambda_k \in (0,1)$ for $k = 1,\ldots,K-1$ be
arbitrary splitting probabilities at the intermediate levels. Consider the Markov
chain on the full state space $\{1,\ldots,N_0\} \cup \{1,\ldots,N_1\} \cup \cdots
\cup \{1,\ldots,N_K\}$ of size $\sum_{k=0}^K N_k$, with block transition matrix
$$\mathbf{P} = \begin{pmatrix}
0 & \mathbf{A}_1 & 0 & \cdots & 0 \\
(1-\lambda_1)\mathbf{A}_{\downarrow,1} & 0 & \lambda_1\mathbf{A}_2 & \cdots & 0 \\
0 & (1-\lambda_2)\mathbf{A}_{\downarrow,2} & 0 & \cdots & 0 \\
\vdots & & \ddots & \ddots & \vdots \\
0 & \cdots & 0 & \mathbf{A}_{\downarrow,K} & 0
\end{pmatrix}$$
Then the Markov chain under this transition matrix $\mathbf{P}$ is time-reversible
with stationary distribution whose level-$k$ block satisfies:
$$\boldsymbol{\pi}_k \propto
\frac{\prod_{j=k+1}^{K-1}(1-\lambda_j)}
{\prod_{j=k}^{K-1}\lambda_j}\,\mathbf{m}_k \qquad k = 0,\ldots,K$$
where $\lambda_0=1$ and empty products are one. This distribution satisfies the
detailed balance condition at every interface $k = 1,\ldots,K$:
$$\boldsymbol{\pi}_{k-1}(t)\,\mathbf{P}_{k-1,k}[t,s] =
\boldsymbol{\pi}_k(s)\,\mathbf{P}_{k,k-1}[s,t]
\qquad \forall\, t \in \{1,\ldots,N_{k-1}\},\, s \in \{1,\ldots,N_k\}$$
The mass-weighted downsampling operators $\mathbf{A}_{\downarrow,k}$ are uniquely
determined by the detailed balance conditions independently of the choice of
$\{\lambda_k\}$:
$$\mathbf{A}_{\downarrow,k}[s,t] = \frac{\mathbf{m}_{k-1}(t)\,\mathbf{A}_k[t,s]}
{\mathbf{m}_k(s)} \qquad k = 1,\ldots,K$$
\end{lemma}

\begin{proof}
\textit{Row-stochasticity.} At level $0$: $\sum_s \mathbf{A}_1[t,s] = 1$ by
row-stochasticity of $\mathbf{A}_1$. At each intermediate level $k \in
\{1,\ldots,K-1\}$:
$$(1-\lambda_k)\sum_t \mathbf{A}_{\downarrow,k}[m,t] +
\lambda_k\sum_s \mathbf{A}_{k+1}[m,s] = (1-\lambda_k) + \lambda_k = 1$$
by row-stochasticity of $\mathbf{A}_{\downarrow,k}$ (Lemma~\ref{app:lemma:row_stochastic})
and $\mathbf{A}_{k+1}$. At level $K$: $\sum_m \mathbf{A}_{\downarrow,K}[s,m] = 1$
by Lemma~\ref{app:lemma:row_stochastic}. Also for $\lambda_k \in (0,1)$ we have $1-\lambda_k \in (0,1)$. So $\mathbf{P}_{ij} \geq 0$ for all $i,j$. Hence $\mathbf{P}$ is row-stochastic. 

\textit{Detailed balance.} At interface $k=1$, between level $0$ and level $1$,
for all $t, m$:
$$\boldsymbol{\pi}_0(t)\,\mathbf{A}_1[t,m] =
\boldsymbol{\pi}_1(m)\,(1-\lambda_1)\,\mathbf{A}_{\downarrow,1}[m,t]$$
Substituting $\mathbf{A}_{\downarrow,1}[m,t] =
\mathbf{m}_0(t)\,\mathbf{A}_1[t,m]/\mathbf{m}_1(m)$:
$$\boldsymbol{\pi}_0(t)\,\mathbf{A}_1[t,m] =
\boldsymbol{\pi}_1(m)\,(1-\lambda_1)\,\frac{\mathbf{m}_0(t)\,\mathbf{A}_1[t,m]}
{\mathbf{m}_1(m)}$$
This holds if $\boldsymbol{\pi}_0(t)/\mathbf{m}_0(t) =
\boldsymbol{\pi}_1(m)(1-\lambda_1)/\mathbf{m}_1(m)$. In particular, the ratio is
constant since the right-hand side is a function of $m$ and the left-hand side is
a function of $t$. Thus, $\boldsymbol{\pi}_0 = c_0\mathbf{m}_0$ for some constant
$c_0 > 0$, and the constraint gives $\boldsymbol{\pi}_1 = c_1\mathbf{m}_1$ with
$c_1 = c_0/(1-\lambda_1)$.

At interface $k \in \{2,\ldots,K-1\}$, between level $k-1$ and level $k$, for all $t, s$, the detailed balance equation gives:
$$\boldsymbol{\pi}_{k-1}(t)\,\lambda_{k-1}\,\mathbf{A}_k[t,s] =
\boldsymbol{\pi}_k(s)\,(1-\lambda_k)\,\mathbf{A}_{\downarrow,k}[s,t]$$
substituting  $\boldsymbol{\pi}_{k-1}(t)= c_{k-1}\mathbf{m}_{k-1}(t)$ from the previous level and the definition of $\mathbf{A}_{\downarrow,k}$ we get with the same argument that the equation is satisfied with $\boldsymbol{\pi}_{k}(s)= c_{k}\mathbf{m}_{k}(s)$ with the constraint:
$$c_k = \frac{\lambda_{k-1} c_{k-1}}{1-\lambda_k}$$
Between $K-1$ and $K$ the constraint becomes: $c_K = \lambda_{K-1}c_{K-1}$.

Unrolling the recursion from $c_K$. At the final interface $k=K$:
$$c_K = \lambda_{K-1}\,c_{K-1} \implies c_{K-1} = \frac{c_K}{\lambda_{K-1}}$$
At each interior interface $k \in \{2,\ldots,K-1\}$:
$$c_k = \frac{\lambda_{k-1}\,c_{k-1}}{1-\lambda_k} \implies 
c_{k-1} = \frac{(1-\lambda_k)\,c_k}{\lambda_{k-1}}$$
Unrolling backward from $c_K$:
$$c_{K-1} = \frac{c_K}{\lambda_{K-1}}$$
$$c_{K-2} = \frac{(1-\lambda_{K-1})\,c_{K-1}}{\lambda_{K-2}} = 
\frac{(1-\lambda_{K-1})}{\lambda_{K-2}\lambda_{K-1}}\,c_K$$
$$c_{K-3} = \frac{(1-\lambda_{K-2})\,c_{K-2}}{\lambda_{K-3}} = 
\frac{(1-\lambda_{K-2})(1-\lambda_{K-1})}{\lambda_{K-3}\lambda_{K-2}\lambda_{K-1}}\,c_K$$
and in general for $k = 1,\ldots,K-1$:
$$c_k = \frac{\prod_{j=k+1}^{K-1}(1-\lambda_j)}{\prod_{j=k}^{K-1}\lambda_j}\,c_K$$
and at the boundary $k=0$, using $c_1 = c_0/(1-\lambda_1)$:
$$c_0 = (1-\lambda_1)\,c_1 = 
\frac{\prod_{j=1}^{K-1}(1-\lambda_j)}{\prod_{j=1}^{K-1}\lambda_j}\,c_K$$
The normalisation condition $\sum_{k=0}^K c_k = 1$ gives:
$$c_K\left(\frac{\prod_{j=1}^{K-1}(1-\lambda_j)}{\prod_{j=1}^{K-1}\lambda_j} + 
\sum_{k=1}^{K-1}\frac{\prod_{j=k+1}^{K-1}(1-\lambda_j)}{\prod_{j=k}^{K-1}\lambda_j} 
+ 1\right) = 1$$
where by convention $\lambda_0 = \lambda_K = 1$ and $\prod_{j=a}^{b}(\cdot) = 1$ for $a > b$ is simplified to:
$$c_K = \left(\sum_{k=0}^{K}\frac{\prod_{j=k+1}^{K-1}(1-\lambda_j)}
{\prod_{j=k}^{K-1}\lambda_j}\right)^{-1}$$
and the stationary distribution is:
$$\boldsymbol{\pi}_k \propto \frac{\prod_{j=k+1}^{K-1}(1-\lambda_j)}
{\prod_{j=k}^{K-1}\lambda_j}\,\mathbf{m}_k \qquad k = 0,\ldots,K$$
For the special case $\lambda_k=1/2$ we get:
$$\boldsymbol{\pi} = \frac{1}{2K}\left(\mathbf{m}_0,\; 2\mathbf{m}_1,\; 2\mathbf{m}_2,\; \cdots,\; 2\mathbf{m}_{K-1},\; \mathbf{m}_K\right)$$
\end{proof}

Observe that the $\{\mathbf{A}_{\downarrow,k}\}_k$ are defined independently of $\{\lambda_k\}_k$. In other words, the upsampling and downsampling pairs define families of time-reversible Markov chains for the intermediate states (some of which depend on the probability split we saw in the proof). As we showed in the previous theorem, though these are marginalized out in the composed operators $\mathbf{A}_{1:K},\mathbf{D}_{1:K}$ yielding a unique chain on the bipartite graph of the initial tokens and final supertokens defined through $\{\mathbf{A}_{k}\}_k, \mathbf{m}_0$.

The composed pair still leaves one remaining degree of freedom, the prior over the initial tokens $\mathbf{m}_0$ with $\mathbf{m}_0(t)>0$. We choose the uniform prior for that. 


\textbf{Side Note:} To admit a unique stationary distribution for a given Markov chain, we also need to make it irreducible. The property of irreducibility is easily established in our case. In the bipartite Markov chain between fine tokens and latent supertokens, established via $\mathcal{N}_{T \rightarrow S}$ and the reverse arrows (since the downsampling operator has the same support as the upsampling), it holds when the bipartite graph is \textit{connected} (a single connected component rather than many). Connectivity now imposes constraints on the locality of the grouping and the formation of the local neighborhoods. Uniqueness of the stationary is not necessary for our setting so we do not deal with this constraint. 


\section{Optimality of Assignment Upcasting}

\subsection{Conditional Expectation Representation}

In the next theorems, we will show our main theoretical result on the \textbf{internal self-consistency of the grouping}: We prove that once the encoder has produced $(Y_K, \{\mathbf{A}_k\}, \{\mathbf{m}_k\})$ and thus established a grouping through the joint distribution, the upsampling operator is the optimal decoder to distribute the latent feature back to the points under this distribution. This is a theorem on the internal self-consistency of the assignment structure and should not be conflated with how well the latent encoder features $Y_K$ approximate the output $Y_{true}$, which is a statement we will address later. First we discuss an important lemma.

\begin{lemma}[Conditional Expectation Representation of $\mathbf{D}_{1:K}$ and $\mathbf{U}_{1:K}$]
\label{app:lemma:conditional_expectation}
Retain the definitions and assumptions of Lemma~\ref{app:lemma:full_chain}, and write
$\mathbf{A}_{\downarrow,1:K}$ for the matrix of the composed reverse operator $\mathbf{D}_{1:K}$.
The bipartite endpoint joint distribution over fine tokens and latent supertokens is:
$$P(T=t,\, S=s) = \mathbf{m}_0(t)\,\mathbf{A}_{1:K}[t,s]$$
with marginals $\pi_0(t) = \mathbf{m}_0(t)$ and
$\mu_K(s) = \mathbf{m}_K(s)$.
Then the downsampling operator $\mathbf{D}_{1:K}$ and upsampling operator
$\mathbf{U}_{1:K}$, defined by:
$$\mathbf{D}_{1:K}[f] = \mathbf{A}_{\downarrow,1:K}\,f, \qquad
\mathbf{U}_{1:K}[g] = \mathbf{A}_{1:K}\,g$$
are the conditional expectations of $f$ and $g$ under $P$:
$$\mathbf{D}_{1:K}[f](s) = \mathbb{E}_P[f(T) \mid S=s] \qquad
\forall\, s \in \{1,\ldots,N_K\}$$
$$\mathbf{U}_{1:K}[g](t) = \mathbb{E}_P[g(S) \mid T=t] \qquad
\forall\, t \in \{1,\ldots,N_0\}$$
\end{lemma}

\begin{proof}
\textit{For $\mathbf{U}_{1:K}$.} The conditional distribution of $S$ given $T=t$
follows directly from the joint:
$$P(S=s \mid T=t) = \frac{\mathbf{m}_0(t)\,\mathbf{A}_{1:K}[t,s]}{\mathbf{m}_0(t)}
= \mathbf{A}_{1:K}[t,s]$$
Therefore:
$$\mathbb{E}_P[g(S) \mid T=t] = \sum_s g(s)\,\mathbf{A}_{1:K}[t,s] =
\mathbf{U}_{1:K}[g](t)$$

\textit{For $\mathbf{D}_{1:K}$.} The conditional distribution of $T$ given $S=s$
follows from the joint and the endpoint detailed balance identity established in
Lemma~\ref{app:lemma:full_chain}:
$$P(T=t \mid S=s) = \frac{\mathbf{m}_0(t)\,\mathbf{A}_{1:K}[t,s]}
{\sum_{t'}\mathbf{m}_0(t')\,\mathbf{A}_{1:K}[t',s]} =
\frac{\mathbf{m}_K(s)\,\mathbf{D}_{1:K}[s,t]}{\mathbf{m}_K(s)}
= \mathbf{A}_{\downarrow,1:K}[s,t]$$
Therefore:
$$\mathbb{E}_P[f(T) \mid S=s] = \sum_t f(t)\,\mathbf{A}_{\downarrow,1:K}[s,t] =
\mathbf{D}_{1:K}[f](s)$$
\end{proof}

\textbf{Note:}
When the last refinement weight in Algorithm~\ref{app:alg:spatial_supertoken_formation} satisfies $\alpha_L=1$, the final aggregation of any updated signal $\mathbf{Z}$ takes the form (Line 3, Algorithm \ref{app:alg:spatial_supertoken_formation})
$$\mathbf{Z}_k^{(L)} = \mathbf{A}_{\downarrow,k}^{(L)}\mathbf{Z}_{k-1}.$$
In particular in our setting $\mathbf{Z}_{k-1} = \mathbf{V} = \mathbf{F}_{k-1} W_V$
Under the final single-stage joint law
$$P^{(L)}(T=t,S=s)=\mathbf{m}_{k-1}(t)\mathbf{A}_k^{(L)}[t,s],$$
this is exactly the conditional expectation $\mathbb{E}[\mathbf{Z}_{k-1}(T)\mid S=s]$.

\textbf{Note:} The probabilistic interpretation is attached to the final assignment-induced transport operator, not to arbitrary encoder processing.

\subsection{MMSE and Decoder Optimality}

\begin{theorem}[MMSE Optimality of Assignment Upcasting]
\label{app:thm:optimality}
Retain the definitions and assumptions of Lemma~\ref{app:lemma:full_chain},
with finite index sets $\mathcal T=\{1,\ldots,N_0\}$ and $\mathcal S=\{1,\ldots,N_K\}$.
Define the endpoint joint distribution over fine tokens and latent
supertokens by the encoder-side downsampling path:
$$P(T=t, S=s) = \mathbf{m}_K(s)\,\mathbf{D}_{1:K}[s,t].$$
For any latent signal $Y_K\in\mathbb R^{N_K\times d}$, $Y_K(S)$ is its row at the sampled supertoken index $S$.
The array $\mathbf U_{1:K}Y_K$ is the unique minimiser over fine-token predictions
$\hat Y\in\mathbb R^{N_0\times d}$, equivalently over all $T$-measurable estimators $\hat Y(T)$, of
$$\min_{\hat Y\in\mathbb R^{N_0\times d}}\,\mathbb{E}_{(T,S) \sim P}\bigl[\|Y_K(S) - \hat{Y}(T)\|^2\bigr].$$

Any $T$-measurable function $\hat{Y}(t)$
satisfies the orthogonal decomposition:
$$\mathbb{E}_P\bigl[\|Y_K(S) - \hat{Y}(T)\|^2\bigr]
= \mathbb{E}_P\bigl[\|Y_K(S) - \mathbf{U}_{1:K}[Y_K](T)\|^2\bigr]
+ \mathbb{E}_P\bigl[\|\mathbf{U}_{1:K}[Y_K](T) - \hat{Y}(T)\|^2\bigr]$$
\end{theorem}

\textbf{Note: $T$-measurability.}
With the input and encoder realization fixed, $T$-measurability means one prediction $\hat Y(t)$ per fine token $t$. Every $N_0\times d$ prediction matrix has this property, even if computed from the entire input, latent signal, assignments, and feature skips. Allowing separate predictions $Y(t,s)$ would permit $Y(t,s)=Y_K(s)$ and zero loss; dependence on $s$ beyond $t$ would break $T$-measurability.

\begin{proof}
By Lemma~\ref{app:lemma:full_chain}, the endpoint detailed balance identity gives
$$P(T=t,S=s)=\mathbf{m}_K(s)\,\mathbf{D}_{1:K}[s,t]
=\mathbf{m}_0(t)\,\mathbf{A}_{1:K}[t,s].$$
Set $\widehat Y^\star=\mathbf U_{1:K}Y_K$. Since $\mathbf U_{1:K}=\mathbf A_{1:K}$ is row-stochastic,
\begin{align*}
\widehat Y^\star(t)&=\sum_s\mathbf U_{1:K}[t,s]Y_K(s)
=\mathbb E_P[Y_K(S)\mid T=t],\\
\sum_s\mathbf U_{1:K}[t,s]\bigl(Y_K(s)-\widehat Y^\star(t)\bigr)&=0.
\end{align*}
For any prediction array $\widehat Y$, the cross term in the squared-error expansion vanishes by finite summation:
\begin{align*}
&\sum_{t,s}P(t,s)\bigl(Y_K(s)-\widehat Y^\star(t)\bigr)^\top
\bigl(\widehat Y^\star(t)-\widehat Y(t)\bigr)\\
&\quad=\sum_t\mathbf m_0(t)
\left[\sum_s\mathbf U_{1:K}[t,s]\bigl(Y_K(s)-\widehat Y^\star(t)\bigr)\right]^\top
\bigl(\widehat Y^\star(t)-\widehat Y(t)\bigr)=0.
\end{align*}
Consequently,
\begin{align*}
\sum_{t,s}P(t,s)\|Y_K(s)-\widehat Y(t)\|^2
&=\sum_{t,s}P(t,s)\|Y_K(s)-\widehat Y^\star(t)\|^2\\
&\quad+\sum_t\mathbf m_0(t)\|\widehat Y^\star(t)-\widehat Y(t)\|^2.
\end{align*}
This is the stated decomposition. The final sum is nonnegative and, since every $\mathbf m_0(t)>0$, vanishes exactly when $\widehat Y=\widehat Y^\star$, proving uniqueness.
\end{proof}

\textbf{Note (Probabilistic interpretation).}
Fix an input point cloud and the resulting assignments, masses, and latent signal $Y_K$, which may include nonlinear processing of the encoder features. Sample a latent supertoken $S\sim\mathbf m_K$, then a fine token $T\sim\mathbf D_{1:K}[S,\cdot]$. This defines the joint distribution
\[
P(T=t,S=s)=\mathbf m_K(s)\mathbf D_{1:K}[s,t]
=\mathbf m_0(t)\mathbf U_{1:K}[t,s],
\]
so $P(S=s\mid T=t)=\mathbf U_{1:K}[t,s]$. Given the sampled fine-token index $T$, with the sampled supertoken $S$ unobserved, the target is the latent value $Y_K(S)$. The theorem states that assignment upcasting is its optimal squared-error prediction:
\[
\widehat Y(t)=\mathbb E_P[Y_K(S)\mid T=t]
=\sum_s\mathbf U_{1:K}[t,s]Y_K(s)
=(\mathbf U_{1:K}Y_K)(t).
\]
For example, if a fine token $t$ has memberships $0.3$ and $0.7$ in two latent supertokens $s_1$ and $s_2$, respectively, then $Y_K(S)$ equals $Y_K(s_1)$ with probability $0.3$ and $Y_K(s_2)$ with probability $0.7$, conditional on $T=t$. Its optimal prediction is therefore $0.3Y_K(s_1)+0.7Y_K(s_2)$. The expectation is over sampled token pairs within the fixed input cloud.

\textbf{Note: Equivalent optimization interpretation.}
For this fixed encoder realization, the full objective over fine-token predictions $\widehat Y\in\mathbb R^{N_0\times d}$ is
\begin{align*}
\mathcal J(\widehat Y)
&:=\sum_{s=1}^{N_K}\mathbf m_K(s)\sum_{t=1}^{N_0}\mathbf D_{1:K}[s,t]
\|Y_K(s)-\widehat Y(t)\|^2\\
&=\sum_{t=1}^{N_0}\mathbf m_0(t)\sum_{s=1}^{N_K}\mathbf U_{1:K}[t,s]
\|Y_K(s)-\widehat Y(t)\|^2.
\end{align*}
The theorem gives the unique minimizer
\[
\widehat Y^\star
=\underset{\widehat Y\in\mathbb R^{N_0\times d}}{\operatorname{arg\,min}}\mathcal J(\widehat Y)
=\mathbf U_{1:K}Y_K,
\]
with the exact excess objective
\[
\mathcal J(\widehat Y)-\mathcal J(\widehat Y^\star)
=\sum_{t=1}^{N_0}\mathbf m_0(t)\|\widehat Y(t)-\widehat Y^\star(t)\|^2\geq0.
\]

\begin{theorem}[Decoder Optimality for Encoder Parameter Choices]
\label{app:thm:decoder_optimality}
Fix an input $x$. Consider the parameterized encoder
\[
\mathrm{PCE}_{\mathbf w}
=\mathrm{Enc}_K\circ\mathrm{RAP}_K\circ\mathrm{Enc}_{K-1}
\circ\cdots\circ\mathrm{RAP}_1\circ\mathrm{Enc}_0,
\]
with any output head included in $\mathrm{Enc}_K$. It returns
\[
\mathrm{PCE}_{\mathbf w}(x)
=\bigl(Y_K,\{\mathbf A_k\}_{k=1}^K,
\{\mathbf m_k\}_{k=0}^K\bigr).
\]
We suppress dependence on $x$ and $\mathbf w$ in the outputs, token counts, operators, laws, and risks. The initial mass vector $\mathbf m_0$ is fixed by $x$. Assume the hypotheses of Lemma~\ref{app:lemma:full_chain} for each encoder realization under consideration. Write $N_K$ for its latent token count, $\mathbf U_{1:K}$ and $\mathbf D_{1:K}$ for its composed operators, and
\[
P(t,s)=\mathbf m_K(s)\mathbf D_{1:K}[s,t].
\]
Let
\[
q_{\mathbf w,\theta}(x,\cdot):\mathbb R^{N_K\times d}
\longrightarrow\mathbb R^{N_0\times d}
\]
be any decoder with additional parameters $\theta$. The index $\mathbf w$ makes its dependence on the realized encoder state explicit, including assignments and feature skips, alongside $x$; $\theta$ contains only the additional decoder weights. Define the PCE decoder on the same domain by $q_{\mathrm{PCE}}(x,Z):=\mathbf U_{1:K}Z$, with encoder dependence implicit and no additional parameters.
For $Q\in\mathbb R^{N_0\times d}$, define
\[
R_{\mathrm{sc}}(Q)
:=\sum_{t,s}P(t,s)\|Y_K(s)-Q(t)\|^2.
\]
Then, for every admissible $x,\mathbf w$ and every $\theta$,
\begin{align*}
&R_{\mathrm{sc}}\bigl(q_{\mathbf w,\theta}(x,Y_K)\bigr)
-R_{\mathrm{sc}}\bigl(q_{\mathrm{PCE}}(x,Y_K)\bigr)\\
&\quad=\sum_{t=1}^{N_0}\mathbf m_0(t)
\|q_{\mathbf w,\theta}(x,Y_K)(t)-q_{\mathrm{PCE}}(x,Y_K)(t)\|^2\geq0.
\end{align*}
Equal risks occur exactly when the fine predictions agree. Thus each encoder--decoder parameter pair is matched or improved by upcasting with the same encoder and no additional decoder parameters.

\emph{Population-risk corollary.} Fix encoder and decoder parameters shared across inputs. For a data distribution $\nu$, assume all displayed input-dependent quantities are measurable and the population risks are finite. Every quantity inside the following expectations is evaluated at the sampled input $x$. Define
\[
\mathcal R_{\mathrm{sc},\nu}(q)
:=\mathbb E_{x\sim\nu}\!\left[R_{\mathrm{sc}}\bigl(q(x,Y_K)\bigr)\right].
\]
The pointwise identity gives
\begin{align*}
&\mathcal R_{\mathrm{sc},\nu}(q_{\mathbf w,\theta})
-\mathcal R_{\mathrm{sc},\nu}(q_{\mathrm{PCE}})\\
&\quad=\mathbb E_{x\sim\nu}\!\left[
\sum_{t=1}^{N_0}\mathbf m_0(t)
\|q_{\mathbf w,\theta}(x,Y_K)(t)-q_{\mathrm{PCE}}(x,Y_K)(t)\|^2\right]\geq0.
\end{align*}
\end{theorem}

\begin{proof}
Fix $x,\mathbf w,\theta$. Lemma~\ref{app:lemma:full_chain} gives
$\mathbf m_K(s)\mathbf D_{1:K}[s,t]
=\mathbf m_0(t)\mathbf U_{1:K}[t,s]$,
so $\mathbf U_{1:K}[t,s]=P(S=s\mid T=t)$.
Both the encoder's actual latent signal $Y_K$ and the decoder's fine prediction $q_{\mathbf w,\theta}(x,Y_K)$ are fixed arrays. Apply Theorem~\ref{app:thm:optimality} to this signal and prediction, then integrate the resulting identity over $\nu$.
\end{proof}

\section{Error Decomposition Relative to True Targets}

Fix an input $x$ and its encoder realization. We characterize task optimality for the actual encoder output and give the risk difference for any alternative fine prediction. A decoder may use the input, assignments, and encoder feature skips; these are fixed throughout.

\subsection{General Task Optimality}
\label{app:sec:general_task_optimality}
Use the encoder family of Theorem~\ref{app:thm:decoder_optimality}. For each encoder realization, let $\Lambda_x(dy\mid s,t)$ be a conditional target law on $\mathbb R^d$. Sampling $S\sim\mathbf m_K$, then $T\mid S=s\sim\mathbf D_{1:K}[s,:]$, and finally $Y_{\mathrm{true}}\mid S=s,T=t\sim\Lambda_x(\cdot\mid s,t)$ defines
\[
\overline P(t,s,dy)
=\mathbf m_K(s)\mathbf D_{1:K}[s,t]\Lambda_x(dy\mid s,t)
=\mathbf m_0(t)\mathbf U_{1:K}[t,s]\Lambda_x(dy\mid s,t).
\]
The conditional kernel may depend on the encoder realization. Assuming finite second moments, define
\begin{align*}
R_{\mathrm{task}}(Q)
&:=\mathbb E_{\overline P}\!\left[\|Y_{\mathrm{true}}-Q(T)\|^2\right]\\
&=\sum_{t,s}\mathbf m_0(t)\mathbf U_{1:K}[t,s]\int\|y-Q(t)\|^2\Lambda_x(dy\mid s,t),
\end{align*}
for any fine prediction array $Q\in\mathbb R^{N_0\times d}$. Its optimal prediction is the fine conditional mean
\[
\mu_x(t):=\mathbb E_{\overline P}[Y_{\mathrm{true}}\mid T=t]
=\sum_s\mathbf U_{1:K}[t,s]\int y\,\Lambda_x(dy\mid s,t).
\]
Indeed, expanding the square about $\mu_x(t)$ gives
\[
R_{\mathrm{task}}(Q)
=R_{\mathrm{task}}(\mu_x)
+\sum_t\mathbf m_0(t)\|Q(t)-\mu_x(t)\|^2,
\]
since $\sum_s\mathbf U_{1:K}[t,s]\int(y-\mu_x(t))\Lambda_x(dy\mid s,t)=0$ eliminates the cross term. Because the initial masses are positive, PCE upcasting is optimal among all fine predictions if and only if
\[
\mathbb E_{\overline P}[Y_{\mathrm{true}}-Y_K(S)\mid T]=0.
\]
Equivalently, $\mathbf U_{1:K}Y_K=\mu_x$, since $\mathbb E_{\overline P}[Y_K(S)\mid T]=(\mathbf U_{1:K}Y_K)(T)$. This is a joint condition on the encoder's actual assignments and coarse predictions. It requires their weighted average to equal the fine conditional target mean, without requiring agreement at every pair $(t,s)$.

For every encoder parameter choice $\mathbf w$ satisfying this condition and every decoder parameter choice $\theta$, the same decomposition yields
\begin{align*}
&R_{\mathrm{task}}\bigl(q_{\mathbf w,\theta}(x,Y_K)\bigr)
-R_{\mathrm{task}}\bigl(q_{\mathrm{PCE}}(x,Y_K)\bigr)\\
&\quad=\sum_t\mathbf m_0(t)
\|q_{\mathbf w,\theta}(x,Y_K)(t)-q_{\mathrm{PCE}}(x,Y_K)(t)\|^2\geq0.
\end{align*}
This includes arbitrary deterministic encoder feature skips: fixing $x$ and $\mathbf w$ fixes those features, so the decoder still produces a fine-token prediction array. The condition is a property for the encoder parameters to realize.

\textbf{Note: Risk away from optimality.}
For any fine prediction $Q$, set $r(t):=\mu_x(t)-(\mathbf U_{1:K}Y_K)(t)$ and $\delta(t):=Q(t)-(\mathbf U_{1:K}Y_K)(t)$. Expanding the same squared-error decomposition gives
\[
R_{\mathrm{task}}(Q)-R_{\mathrm{task}}\bigl(q_{\mathrm{PCE}}(x,Y_K)\bigr)
=\sum_t\mathbf m_0(t)\bigl(\|\delta(t)\|^2-2r(t)^\top\delta(t)\bigr).
\]
An alternative decoder improves task risk exactly when the right-hand side is negative. Here $r$ measures the residual fine-prediction error, reflecting both the assignments and the actual coarse predictions.

\textbf{Note: Conditional mean independence.}
Suppose \mbox{$\mathbb E_{\overline P}[Y_{\mathrm{true}}\mid T,S]=\mathbb E_{\overline P}[Y_{\mathrm{true}}\mid S]$}, and define $Y_K^*(s):=\mathbb E_{\overline P}[Y_{\mathrm{true}}\mid S=s]$.
The tower property gives $\mathbb E_{\overline P}[Y_{\mathrm{true}}-Y_K^*(S)\mid T]=0$. Applying the same risk decomposition to this coarse target signal yields, for every $\theta$,
\[
R_{\mathrm{task}}\bigl(q_{\mathrm{PCE}}(x,Y_K^*)\bigr)
\leq R_{\mathrm{task}}\bigl(q_{\mathbf w,\theta}(x,Y_K^*)\bigr).
\]
Both decoders are evaluated at $Y_K^*$ here. An encoder producing $Y_K=Y_K^*$ therefore satisfies the general task condition. Neither conditional mean independence nor equality to the coarse conditional target means is individually necessary for the general condition.

\emph{Population task risk.} For one shared encoder parameter choice $\mathbf w$ satisfying the general task condition for $\nu$-almost every input, assume all displayed input-dependent quantities are measurable and the population risks are finite. Every quantity inside the following expectations is evaluated at the sampled input $x$. Define
\[
\mathcal R_{\mathrm{task},\nu}(q)
:=\mathbb E_{x\sim\nu}\!\left[R_{\mathrm{task}}\bigl(q(x,Y_K)\bigr)\right].
\]
For every shared decoder parameter choice $\theta$, averaging the pointwise identity yields
\begin{align*}
&\mathcal R_{\mathrm{task},\nu}(q_{\mathbf w,\theta})
-\mathcal R_{\mathrm{task},\nu}(q_{\mathrm{PCE}})\\
&\quad=\mathbb E_{x\sim\nu}\!\left[
\sum_{t=1}^{N_0}\mathbf m_0(t)
\|q_{\mathbf w,\theta}(x,Y_K)(t)-q_{\mathrm{PCE}}(x,Y_K)(t)\|^2\right]\geq0.
\end{align*}

\emph{Comparing encoders on a fixed task.} This additionally requires $\sum_s\mathbf U_{1:K}[t,s]\Lambda_x(dy\mid s,t)=\Lambda_x^{\mathrm{task}}(dy\mid t)$ for a target law $\Lambda_x^{\mathrm{task}}$ independent of $\mathbf w$. The fixed-encoder decoder comparison does not need this condition.

\textbf{Semantic interpretation of the special case.}
For one-hot class targets, $Y_K^*(s)$ is the supertoken's class-probability vector. When $\Lambda_x(dy\mid s,t)=\Lambda_x^{\mathrm{task}}(dy\mid t)$, conditional mean independence requires all fine tokens with positive membership in the same supertoken to share the same label distribution. In the deterministic case, a supertoken must group only tokens of the same semantic class. If a supertoken spans a class boundary, fine token identity carries additional label information and the condition fails. The sufficiency condition thus directly measures the task alignment of the supertoken grouping. The general result instead requires the assignment-weighted coarse predictions to reproduce the fine conditional mean.

\section{Geometric Properties}

\subsection{Cross-Neighborhood Constructions}
\label{app:sec:cross_neighborhoods}
Unlike images, point clouds do not live on a fixed dense grid. The grouping topology must therefore be constructed explicitly and efficiently. We restate the spatial and serialized constructions from \hyperref[par:cross_topology]{Section~\ref*{sec:rap}, \textit{Cross Topology in Unstructured 3D}} and discuss their generalization and coverage.

For one transition, let $\mathcal T=\{1,\ldots,N_{k-1}\}$ and $\mathcal S=\{1,\ldots,N_k\}$ index fine tokens and parent supertokens, with locations $\mathbf X_{k-1}$ and $\mathbf X_k$. We first consider the non-overlapping initialization described by an initial (surjective) parent map $p:\mathcal T\to\mathcal S$. A bipartite edge set $\mathcal E\subseteq\mathcal T\times\mathcal S$ defines the candidate parents $\mathcal N_{\mathcal T\rightarrow\mathcal S}(t)=\{s:(t,s)\in\mathcal E\}$; assignments outside this set are zero. Each construction is applied separately within a point cloud. We keep the cross-neighborhoods fixed during RAP iterations to avoid computational overhead.

\emph{Spatial RAP.} With grid radius $r$, voxel size $v$, grid map $\mathbf c(\mathbf x)=\lfloor\mathbf x/v\rfloor\in\mathbb Z^3$ in a common coordinate frame, and a chosen norm $\|\cdot\|$, define $\mathcal N^{\mathrm{spatial}}_{\mathcal T\rightarrow\mathcal S}(t)=\{s\in\mathcal S:\|\mathbf c(\mathbf X_k[s])-\mathbf c(\mathbf X_{k-1}[t])\|\le r\}$. This construction provides local candidate support for content-dependent aggregation. Its radius controls the support of the grouping operation and is chosen to be approximately equal to the total receptive field of the preceding encoder. The grouping topology and the encoder type remain separate architectural choices.

\emph{Serialized RAP.} Let $\sigma:\mathcal S\to\{1,\ldots,N_k\}$ rank the initialized parents in a spatial serialization, e.g. Z-order~\cite{wu2024ptv3}, with deterministic tie-breaking. For an integer window size $w\ge1$, partition the ordered parents into $W_j=\{s\in\mathcal S:(j-1)w<\sigma(s)\le\min(jw,N_k)\}$, for $j=1,\ldots,\lceil N_k/w\rceil$. Each fine token attends to all parents in the window containing its initial parent: $j(t)=1+\lfloor(\sigma(p(t))-1)/w\rfloor$ and $\mathcal N^{\mathrm{serialized}}_{\mathcal T\rightarrow\mathcal S}(t)=W_{j(t)}$. A window may contain multiple parent supertokens, so this construction expands candidate support across the initial pooling cells. It does not replace the following intra-level encoder: serialized self-attention, when used there, processes the coarser tokens after RAP.

\textbf{More general initialization.} A unique initial parent is not required by these constructions. The single-parent map describes the non-overlapping initialization commonly used in sparse U-Nets~\cite{choy2019minkowski,lee2025mosaic3d} and grid-pooling point transformers~\cite{wu2022ptv2,wu2024ptv3}. More generally, let $\mathcal P_0(t)\subseteq\mathcal S$ be a nonempty set of initial parents for each fine token. The spatial construction is unchanged, while the serialized construction takes the union of the windows containing these parents: $\mathcal N^{\mathrm{serialized}}_{\mathcal T\rightarrow\mathcal S}(t)=\bigcup_{s\in\mathcal P_0(t)}W_{1+\lfloor(\sigma(s)-1)/w\rfloor}$. This reduces to the preceding definition when $\mathcal P_0(t)=\{p(t)\}$.

\textbf{Graph-based cross-neighborhoods.} The initial parent relation also defines an undirected bipartite graph $\mathcal B_0=(\mathcal T\sqcup\mathcal S,\mathcal E_0)$, with $\mathcal E_0=\{(t,s):s\in\mathcal P_0(t)\}$. The fine tokens within two hops of $t$ are $\mathcal T_2(t)=\{u\in\mathcal T:\mathcal P_0(u)\cap\mathcal P_0(t)\ne\varnothing\}$, namely the children of its initial parents, including $t$ itself. Taking all their parents gives $\mathcal N^{\mathrm{graph},3}_{\mathcal T\rightarrow\mathcal S}(t)=\bigcup_{u\in\mathcal T_2(t)}\mathcal P_0(u)$, the parent nodes within three hops. More generally, for an integer hop budget $h\ge1$, define $\mathcal N^{\mathrm{graph},h}_{\mathcal T\rightarrow\mathcal S}(t)=\{s\in\mathcal S:\operatorname{dist}_{\mathcal B_0}(t,s)\le h\}$, where $\operatorname{dist}_{\mathcal B_0}$ is shortest-path distance. Only odd path lengths reach parent nodes in this bipartite graph. These neighborhoods retain all initial-parent edges before pruning. Overlapping initial groups can expand the candidate support; with a single-parent, non-overlapping initialization, the graph consists of disjoint stars and this construction reduces to the initial parent set.

\textbf{Coverage.} If every token retains its initial-parent edges, $\mathcal P_0(t)\subseteq\mathcal N_{\mathcal T\rightarrow\mathcal S}(t)$, and every retained supertoken has an initial child, $\bigcup_{t\in\mathcal T}\mathcal P_0(t)=\mathcal S$, then every token has an outgoing assignment edge and every supertoken has an incoming edge, satisfying the no-isolated-supertoken assumption. The unpruned serialized and graph-based constructions guarantee retention of these edges; for spatial neighborhoods it depends on the radius and neighbor selection.

\textbf{Efficient neighborhood construction.} For single-parent grid pooling with a common origin, aligned power-of-two strides, and matching Morton (Z-order) conventions, each parent key is a prefix of its children's keys. Thus parent ranks remain nondecreasing along the serialized fine-token order, and the children of each parent and each consecutive parent window form contiguous ranges. Non-overlapping parent windows can therefore be processed in parallel, with child-token ranges recovered by fast boundary queries or segmented prefix sums. Matching serialization permutations already available from the encoder can be reused; otherwise they must be constructed. Our implementation verifies monotone parent/window membership and builds range offsets before forming the candidate edges. With fixed cross-neighborhoods, these indices and edges are reused throughout RAP refinement. Other pooling or ordering choices, including overlapping initial-parent relations, may require explicit gathering or regrouping of the children. Positional encoding is defined alongside the assignment equation in Section~\ref{sec:rap} and at the start of Algorithm~\ref{app:alg:spatial_supertoken_formation}.

\subsection{Location Refinement and Convexity}
\label{app:sec:location_refinement}
\textbf{Location refinement and candidate topology.} We keep the candidate graph fixed during refinement unless explicitly recomputing it in an ablation. The lemma below establishes convex-hull containment under barycentric initialization and row-stochastic aggregation. Containment does not imply that quantized grid cells or radius-neighborhood edges remain unchanged: retaining the candidate graph is a separate design choice, evaluated in Table~\ref{tab:centroid_topology_ablation}. We focus on a single head to simplify notation, but the extension is straightforward.
\begin{lemma}[Convex Hull Preservation of Supertoken Locations]
\label{app:lemma:convex_hull}
Let $\mathbf{X}_{k-1} \in \mathbb{R}^{N_{k-1} \times d_x}$ be the fine-level token locations, and let $\mathbf{X}_k^{(0)} = \mathbf{C}^{(0)}\mathbf{X}_{k-1}$ for some row-stochastic matrix $\mathbf{C}^{(0)} \in \mathbb{R}^{N_k \times N_{k-1}}$ (Line 6). Let the supertoken locations be updated iteratively for $\ell = 1, \ldots, L$ according to (Line 19):
$$\mathbf{X}_k^{(\ell)} = (1-\alpha_\ell)\, \mathbf{X}_k^{(\ell-1)} + \alpha_\ell\, \mathbf{A}_{\downarrow}^{(\ell)}\mathbf{X}_{k-1}$$
where $\alpha_\ell \in [0,1]$ is a scalar mixing coefficient and $\mathbf{A}_{\downarrow}^{(\ell)} \in \mathbb{R}^{N_k \times N_{k-1}}$ is a row-stochastic assignment matrix at iteration $\ell$. Then for all $\ell \in \{0, \ldots, L\}$, there exists a row-stochastic matrix $\mathbf{C}^{(\ell)} \in \mathbb{R}^{N_k \times N_{k-1}}$ such that:
$$\mathbf{X}_k^{(\ell)} = \mathbf{C}^{(\ell)}\mathbf{X}_{k-1}$$
In particular, the supertoken locations remain within the convex hull of the fine-level token locations $\mathrm{conv}(\mathbf{X}_{k-1})$ throughout all iterations. Furthermore, with the linear mixing schedule $\alpha_\ell = \ell/L$ satisfying $\alpha_L = 1$, the final iterate satisfies exactly:
$$\mathbf{X}_k^{(L)} = \mathbf{A}_{\downarrow}^{(L)}\mathbf{X}_{k-1}$$
that is, $\mathbf{C}^{(L)} = \mathbf{A}_{\downarrow}^{(L)}$, recovering the conditional expectation of fine-level positions under the final joint distribution $P^{(L)}(T=t, S=s) = \mathbf{m}(t)\mathbf{A}_k^{(L)}[t,s]$.
\end{lemma}

\begin{proof}
We proceed by induction on $\ell$. The base case $\ell = 0$ holds by assumption, since $\mathbf{X}_k^{(0)} = \mathbf{C}^{(0)}\mathbf{X}_{k-1}$ with $\mathbf{C}^{(0)}$ row-stochastic.

For the inductive step, assume $\mathbf{X}_k^{(\ell-1)} = \mathbf{C}^{(\ell-1)}\mathbf{X}_{k-1}$ for some row-stochastic $\mathbf{C}^{(\ell-1)}$. Substituting into the update rule:
$$\mathbf{X}_k^{(\ell)} = (1-\alpha_\ell)\,\mathbf{C}^{(\ell-1)}\mathbf{X}_{k-1} + \alpha_\ell\,\mathbf{A}_{\downarrow}^{(\ell)}\mathbf{X}_{k-1} = \mathbf{C}^{(\ell)}\mathbf{X}_{k-1}$$
where $\mathbf{C}^{(\ell)} = (1-\alpha_\ell)\,\mathbf{C}^{(\ell-1)} + \alpha_\ell\,\mathbf{A}_{\downarrow}^{(\ell)}$. Since $\mathbf{C}^{(\ell-1)}$ and $\mathbf{A}_{\downarrow}^{(\ell)}$ are both row-stochastic and $\alpha_\ell \in [0,1]$, their convex combination $\mathbf{C}^{(\ell)}$ is row-stochastic, completing the induction. Since each row of $\mathbf{C}^{(\ell)}$ is a probability distribution over fine tokens, each supertoken location $\mathbf{X}_k^{(\ell)}[s, :]$ is a convex combination of the rows of $\mathbf{X}_{k-1}$, hence contained in $\mathrm{conv}(\mathbf{X}_{k-1})$.

Finally, at $\ell = L$ with $\alpha_L = 1$, the update reduces to $\mathbf{X}_k^{(L)} = \mathbf{A}_{\downarrow}^{(L)}\mathbf{X}_{k-1}$, so $\mathbf{C}^{(L)} = \mathbf{A}_{\downarrow}^{(L)}$ exactly and the joint probability is indeed a probability measure since $\mathbf{m}(t) \geq 0$ and $\mathbf{A}_k^{(L)}[t,s] \geq 0$ 
for all $t,s$. Normalisation follows from row-stochasticity of $\mathbf{A}_k^{(L)}$ and 
the fact that $\mathbf{m}$ is a probability vector:
$$\sum_{t,s} \mathbf{m}(t)\,\mathbf{A}_k^{(L)}[t,s] = \sum_t \mathbf{m}(t)\sum_s 
\mathbf{A}_k^{(L)}[t,s] = \sum_t \mathbf{m}(t) = 1 $$
Lastly,
$\mathbb{E}[X \mid S=s] = \sum_{t} P^{(L)}(T=t \mid S=s)\,\mathbf{X}_{k-1}[t,:] = \sum_t \mathbf{A}_{\downarrow}^{(L)}[s,t]\,\mathbf{X}_{k-1}[t,:] = \left(\mathbf{A}_{\downarrow}^{(L)}\mathbf{X}_{k-1}\right)[s,:]$
\end{proof}

\textbf{Geometric locations and discrete indexing.} A token's geometric location and its integer grid index serve different roles. Updating the location does not itself rebuild sparse-convolution connectivity or grid-based serialization. Retaining the grid indices preserves those structures while assignments, aggregation, and location refinement can remain differentiable. If the following encoder is to use connectivity derived from the final refined locations, its geometry can be refreshed once after all RAP iterations. Refreshing RAP's cross-neighborhoods between iterations is a separate choice that repeats index construction during both training and inference. If a variant rebuilds the lattice from moved locations, quantization and index construction are discrete operations. Colliding tokens can then be merged by averaging their locations and features, while composing the saved assignments with the hard map from old tokens to merged tokens. For serialization alone, stable sorting can resolve equal codes without merging tokens. These indexing choices are separate from the convex-hull guarantee.

\section{Limitations}
The decoder-free PCE variants reduce parameter count, but our current RAP implementation lacks fused GPU kernels and incurs additional memory and computational overhead. Parameter efficiency therefore does not imply lower inference latency, peak GPU memory, or training cost. Inference-time pruning mitigates the memory overhead, but its selection operations also have a cost, and aggressive supertoken pruning reduces accuracy, particularly when applied across multiple hierarchy levels (Sec.~\ref{subsec:self_adjusting}).

Performance gains are not uniform across scenes and classes. On Matterport3D-160, full-scene inference improves aggregate f-mIoU from $15.1$ to $15.5$, but reduces per-scene mIoU in $3$ of the $18$ test buildings and mAcc in $8$ (Tab.~\ref{tab:large_scene_mp3d160}). Individual classes can also degrade substantially, including piano and rug (Tab.~\ref{tab:per_class_mp3d160}); additional scene context therefore does not guarantee better predictions.

Our evaluation focuses on semantic segmentation under supervised, self-supervised, and open-vocabulary settings; instance and panoptic segmentation remain to be evaluated.

\newpage
\section*{NeurIPS Paper Checklist}

\begin{enumerate}

\item {\bf Claims}
    \item[] Question: Do the main claims made in the abstract and introduction accurately reflect the paper's contributions and scope?
    \item[] Answer: \answerYes{} 
    \item[] Justification: The abstract and introduction state the paper's main contributions: Point Clustering Encoders as a decoder-free hierarchical point-cloud architecture, RAP as a learned time-reversible pooling and upcasting mechanism, and empirical benefits for outdoor semantic segmentation, self-supervised representation learning, open-vocabulary segmentation, and scalable scene processing. These claims are supported by the theoretical analysis in the method and appendix, and by experiments across indoor and outdoor benchmarks; the scope is limited to point-cloud perception settings evaluated in the paper.

\item {\bf Limitations}
    \item[] Question: Does the paper discuss the limitations of the work performed by the authors?
    \item[] Answer: \answerYes{} 
    \item[] Justification: The paper discusses limitations in the experiments and a section in the supplemental material, including the computational tradeoffs introduced by dynamic grouping and assignment updates. The empirical claims are limited to the evaluated semantic segmentation, self-supervised learning, open-vocabulary segmentation, and large-scene processing settings. Lastly, we mention memory overhead issues from the lack of fused GPU kernels.

\item {\bf Theory assumptions and proofs}
    \item[] Question: For each theoretical result, does the paper provide the full set of assumptions and a complete (and correct) proof?
    \item[] Answer: \answerYes{} 
    \item[] Justification: We provide very rigorous proofs in the Supplementary material that connect our encoder design with the theory of Markov chains and the choice of our simple decoder. We make the assumptions explicit for the analysis and the proofs even though their violation is not always reflected in a performance drop. We add informal (but not too informal) statements in the main body of the paper and provide very detailed and rigorous statements and proofs in the supplemental material.

    \item {\bf Experimental result reproducibility}
    \item[] Question: Does the paper fully disclose all the information needed to reproduce the main experimental results of the paper to the extent that it affects the main claims and/or conclusions of the paper (regardless of whether the code and data are provided or not)?
    \item[] Answer: \answerYes{} 
    \item[] Justification: In the supplementary material, we describe explicitly the datasets used in each experiment, the sources and the splits, we add references when needed to the evaluation protocols and metrics and we report the training hyperparameters and any additional details on model design. We have also included a step-by-step algorithm in pseudocode to make our contributions clearer. Lastly, we report the hardware used for training and evaluation. 

\item {\bf Open access to data and code}
    \item[] Question: Does the paper provide open access to the data and code, with sufficient instructions to faithfully reproduce the main experimental results, as described in supplemental material?
    \item[] Answer: \answerNo{}
    \item[] Justification: The code will be released upon acceptance of the paper and subsequent approval. 

\item {\bf Experimental setting/details}
    \item[] Question: Does the paper specify all the training and test details (e.g., data splits, hyperparameters, how they were chosen, type of optimizer) necessary to understand the results?
    \item[] Answer: \answerYes{} 
    \item[] Justification: In the supplementary material, we describe explicitly the datasets used in each experiment, the sources and the splits, we add references when needed to the evaluation protocols and metrics and we report the training hyperparameters (including the optimizers and schedulers) and any additional details on model design. Separately for each experiment. 

\item {\bf Experiment statistical significance}
    \item[] Question: Does the paper report error bars suitably and correctly defined or other appropriate information about the statistical significance of the experiments?
    \item[] Answer: \answerNo{} 
    \item[] Justification: During inference, most sources of randomness, including DropPath layers, attention dropout, etc. are deactivated. Moreover, our test/val splits are fixed. Full evaluations under the same parameters give nearly identical results and variance is smaller than the numerical accuracy reported. Thus, following prior work, we do not report error bars for the experiments. 

\item {\bf Experiments compute resources}
    \item[] Question: For each experiment, does the paper provide sufficient information on the computer resources (type of compute workers, memory, time of execution) needed to reproduce the experiments?
    \item[] Answer: \answerYes{} 
    \item[] Justification: The supplementary material reports the compute resources for the main experimental settings, including the number and type of GPUs, GPU memory, CPU/RAM allocation, and wall-clock time. For inference-time compression and scalability experiments, the paper also reports peak GPU memory and relative latency, where these quantities are central to the claim.
    
\item {\bf Code of ethics}
    \item[] Question: Does the research conducted in the paper conform, in every respect, with the NeurIPS Code of Ethics \url{https://neurips.cc/public/EthicsGuidelines}?
    \item[] Answer: \answerYes{} 
    \item[] Justification: The work uses established public benchmarks and standard evaluation protocols, and does not involve new human-subject data collection, private personal data, deceptive practices, or deployment in a high-stakes setting. To the best of our knowledge, the research conforms to the NeurIPS Code of Ethics.

\item {\bf Broader impacts}
    \item[] Question: Does the paper discuss both potential positive societal impacts and negative societal impacts of the work performed?
    \item[] Answer: \answerNA{} 
    \item[] Justification: The research in this paper falls under foundational research as the paper mainly designs a point cloud encoder for representation learning. We do not foresee any direct negative societal impact. Instead, the work can positively impact efficient 3D perception by reducing parameter counts and improving scalability for point-cloud understanding, which may lower the cost of processing large indoor and outdoor scenes. 
    
\item {\bf Safeguards}
    \item[] Question: Does the paper describe safeguards that have been put in place for responsible release of data or models that have a high risk for misuse (e.g., pre-trained language models, image generators, or scraped datasets)?
    \item[] Answer: \answerNA{} 
    \item[] Justification: The paper does not introduce a high-risk generative model, scraped dataset, or model class requiring controlled release safeguards. The work focuses on 3D point-cloud segmentation architectures evaluated on established datasets, and any released code or checkpoints will be intended for research use.

\item {\bf Licenses for existing assets}
    \item[] Question: Are the creators or original owners of assets (e.g., code, data, models), used in the paper, properly credited and are the license and terms of use explicitly mentioned and properly respected?
    \item[] Answer: \answerYes{} 
    \item[] Justification: All datasets used in this work are public and we have included citations for their original publications.  

\item {\bf New assets}
    \item[] Question: Are new assets introduced in the paper well documented and is the documentation provided alongside the assets?
    \item[] Answer: \answerNA{} 
    \item[] Justification: The paper does not release new assets.

\item {\bf Crowdsourcing and research with human subjects}
    \item[] Question: For crowdsourcing experiments and research with human subjects, does the paper include the full text of instructions given to participants and screenshots, if applicable, as well as details about compensation (if any)? 
    \item[] Answer: \answerNA{} 
    \item[] Justification: The paper does not involve crowdsourcing nor research with human subjects

\item {\bf Institutional review board (IRB) approvals or equivalent for research with human subjects}
    \item[] Question: Does the paper describe potential risks incurred by study participants, whether such risks were disclosed to the subjects, and whether Institutional Review Board (IRB) approvals (or an equivalent approval/review based on the requirements of your country or institution) were obtained?
    \item[] Answer: \answerNA{} 
    \item[] Justification: The paper does not involve crowdsourcing nor research with human subjects

\item {\bf Declaration of LLM usage}
    \item[] Question: Does the paper describe the usage of LLMs if it is an important, original, or non-standard component of the core methods in this research? Note that if the LLM is used only for writing, editing, or formatting purposes and does \emph{not} impact the core methodology, scientific rigor, or originality of the research, declaration is not required.
    \item[] Answer: \answerNA{} 
    \item[] Justification: The core method development in this research does not involve LLMs as any important, original, or non-standard components.

\end{enumerate}

\end{document}